\PassOptionsToPackage{dvipsnames}{xcolor}
\documentclass[acmtog,nonacm,screen,balance=false]{acmart}%
\newif\ifarxiv \arxivtrue

\let\acmparagraph\paragraph
\expandafter\def\csname ver@cuted.sty\endcsname{}\newenvironment{strip}{}{}

\usepackage{cuted} %

\usepackage{currfile} %

\usepackage{caption} %
\AtBeginDocument{%
  \setlength{\aboverulesep}{0.25ex}\setlength{\belowrulesep}{0.4ex}%
  \renewcommand{\arraystretch}{0.92}}%
\makeatletter
\def\cvprsection{\@startsection {section}{1}{\z@}{-8pt plus -2pt minus -2pt}{5pt} {\large\bf}}
\def\cvprsubsection{\@startsection {subsection}{2}{\z@}{-6pt plus -2pt minus -2pt}{4pt} {\elvbf}}
\makeatother

\newcommand{\TODO}[1]{\textbf{\color{red}[TODO: #1]}}

\renewcommand{\paragraph}[1]{\vspace{.3em}\noindent\textbf{#1}} %

\makeatletter\@ifundefined{ifarxiv}{\newif\ifarxiv\arxivfalse}{}\makeatother
\newcommand{\cvprbf}[1]{\ifarxiv#1\else\textbf{#1}\fi}

\usepackage{xspace}
\usepackage{booktabs}
\usepackage{multirow}
\usepackage{pifont}
\newcommand{\cmark}{\ding{51}}
\newcommand{\xmark}{\ding{55}}
\usepackage{tikz}
\newsavebox{\pmarkbox}
\DeclareRobustCommand{\pmark}{\sbox{\pmarkbox}{\ding{51}}\tikz[baseline=0pt,x=\wd\pmarkbox,y=\ht\pmarkbox]{\node[inner sep=0pt,outer sep=0pt,anchor=base west] at (0,0) {\usebox{\pmarkbox}};\fill (0.34,0.82) .. controls (0.55,0.82) and (0.75,0.62) .. (0.94,0.31) .. controls (0.75,0.34) and (0.55,0.54) .. cycle;}}

\newcommand{\bench}{RoboShadow\xspace}

\newcommand{\Lone}{L1\xspace}
\newcommand{\Ltwo}{L2\xspace}
\newcommand{\Lthree}{L3\xspace}

\AtBeginDocument{%
  \let\realcite\cite
  \renewcommand{\cite}[2][]{%
    \if\relax\detokenize{#2}\relax{\color{red}[?]}%
    \else\if\relax\detokenize{#1}\relax\realcite{#2}\else\realcite[#1]{#2}\fi\fi}}

\newcommand{\note}[2]{{\color{blue}\textbf{[#1: #2]}}}

\usepackage{soul}
\usepackage{colortbl}
\definecolor{hkyellow}{rgb}{1,0.94,0.45}
\soulregister{\cite}{7}
\soulregister{\cref}{7}
\soulregister{\Cref}{7}
\newcommand{\hk}[1]{{\sethlcolor{hkyellow}\hl{#1}}}
\newcommand{\hkrow}{\rowcolor{hkyellow}}
\renewcommand{\hk}[1]{#1}
\renewcommand{\hkrow}{}

\let\paragraph\acmparagraph
\renewcommand{\TODO}[1]{}
\renewcommand{\note}[2]{}
\usepackage{tabularx}
\usepackage{tcolorbox}
\tcbuselibrary{listings,skins,raster}

\makeatletter
\DeclareRobustCommand\onedot{\futurelet\@let@token\@onedot}
\def\@onedot{\ifx\@let@token.\else.\null\fi\xspace}
\def\eg{\emph{e.g}\onedot} 
\def\ie{\emph{i.e}\onedot}

\renewenvironment{strip}{\Collect@Body\@saveteaser}{}
\makeatother
\usepackage[capitalize]{cleveref}
\crefname{section}{Sec.}{Secs.}
\Crefname{section}{Section}{Sections}
\Crefname{table}{Table}{Tables}
\crefname{table}{Tab.}{Tabs.}
\crefname{appendix}{App.}{Apps.}
\Crefname{appendix}{Appendix}{Appendices}

\title{RoboShadow: Benchmarking Bimanual Manipulation Policies in the Simulated Shadow of a Real Workbench}

\newcommand{\tsinghua}{\affiliation{\institution{Tsinghua University}\city{Beijing}\country{China}}}
\author{Jia-Peng Zhang}\tsinghua
\author{Kui Huang}\tsinghua
\author{Kejin Wang}\tsinghua
\author{Dong Han}\affiliation{\institution{Beihang University}\city{Beijing}\country{China}}
\author{Geng-Chen Cao}\tsinghua
\author{Dong-Yang Li}\tsinghua
\author{Tuo Chen}\tsinghua
\author{Zi-Xuan Zhu}\affiliation{\institution{Nankai University}\city{Tianjin}\country{China}}
\author{Song-Hai Zhang}\tsinghua
\author{Meng-Hao Guo}\tsinghua
\author{Shi-Min Hu}\tsinghua

\authorsaddresses{}
\makeatletter
\newcommand{\au}[2]{\mbox{#1\textsuperscript{#2}}}
\def\@mkauthors{\begingroup\hsize=\textwidth
  \global\setbox\mktitle@bx=\vbox{\noindent\unvbox\mktitle@bx\par\medskip
    \raggedright\noindent{\@authorfont
      \au{Jia-Peng Zhang}{1}, \au{Kui Huang}{1}, \au{Kejin Wang}{1}, \au{Dong Han}{2}, \au{Geng-Chen Cao}{1},
      \au{Dong-Yang Li}{1}, \au{Tuo Chen}{1}, \au{Zi-Xuan Zhu}{3}, \au{Song-Hai Zhang}{1}, \au{Meng-Hao Guo}{1},
      \au{Shi-Min Hu}{1}\par}\vskip 3pt
    \noindent{\small\sffamily\textsuperscript{1}Tsinghua University\qquad\textsuperscript{2}Beihang University\qquad
      \textsuperscript{3}Nankai University\par}\medskip}%
  \endgroup}
\makeatother

\makeatletter
\newsavebox\tabfit@box \newif\iftabfit@in \newif\iftabfit@close
\AtBeginEnvironment{table}{\tabfit@intrue}
\AtBeginEnvironment{table*}{\tabfit@intrue}
\BeforeBeginEnvironment{tabular}{\iftabfit@in\begin{lrbox}{\tabfit@box}\tabfit@infalse\tabfit@closetrue\else\tabfit@closefalse\fi}
\AfterEndEnvironment{tabular}{\iftabfit@close\end{lrbox}\tabfit@put\fi}
\def\tabfit@put{\begingroup
  \dimen@=\dimexpr 1pt * \number\linewidth / \number\wd\tabfit@box \relax
  \ifdim\dimen@>1.35pt \dimen@=1.35pt\fi
  \scalebox{\strip@pt\dimen@}{\usebox\tabfit@box}\endgroup}
\makeatother
\begin{document}
\begin{abstract}
Generalist manipulation policies -- vision-language-action models (VLAs), world action models (WAMs)
and, increasingly, large vision-language models (VLMs) acting as policies -- are now ranked on purely simulated benchmarks.
Two questions are left open: do these simulated scores transfer to the real robot,
and are policies with very different inference speeds compared fairly?
To answer both, we present \bench, a benchmark whose simulator is the calibrated shadow of a real dual-arm workbench.
We calibrate the workbench, teleoperate real tasks, and rebuild them in simulation with an agentic real-to-sim pipeline
that matches the recorded trajectories frame by frame,
while hardware-consistent joint velocity and acceleration limits keep simulated motion executable on the real arms.
On this simulator we design 51 bimanual RS-Exam tasks, 17 task families at three levels,
that emphasize millimeter precision, time-critical dynamics, semantics, memory, and tools and deformables,
and that shrink the provided demonstrations from 50 to 5 to none.
Policies are judged only from measured physical state, under a wall-clock-aligned protocol
that charges inference time to the simulated clock.
This gives the first paired sim--real evaluation of frontier VLM policies alongside VLAs and WAMs.
On the nine RS-Real tasks, real and simulated success rates correlate with $r=0.98$ across six VLM, VLA and WAM policies, %
and scores on their RS-Shadow copies predict those on RS-Exam ($r=\ifarxiv 0.99\else 0.96\fi$ over \ifarxiv six\else five\fi{} VLM policies). %
\hk{Eleven fine-tuned VLAs and WAMs are far from solving the benchmark: the best succeeds in 12.6\% of episodes with 50 demonstrations per task and in 1.2\% with 5, and none succeeds without demonstrations, while \ifarxiv the best\else a\fi{} zero-shot VLM policy reaches \ifarxiv 47.1\else 31.5\fi\% over all levels.}%
Speed turns out to be a capability:
running the same GPT-6-Astra policy at its ultrafast speed instead of its typical speed raises the success rate from 20.1\% to 31.5\% (averaged over tasks).
All tasks, test splits, assets and evaluation code will be released\ifarxiv{} at \url{https://cscg.fit/roboshadow/}\fi.%
\end{abstract}

\begin{strip}
\centering
\includegraphics[width=\linewidth]{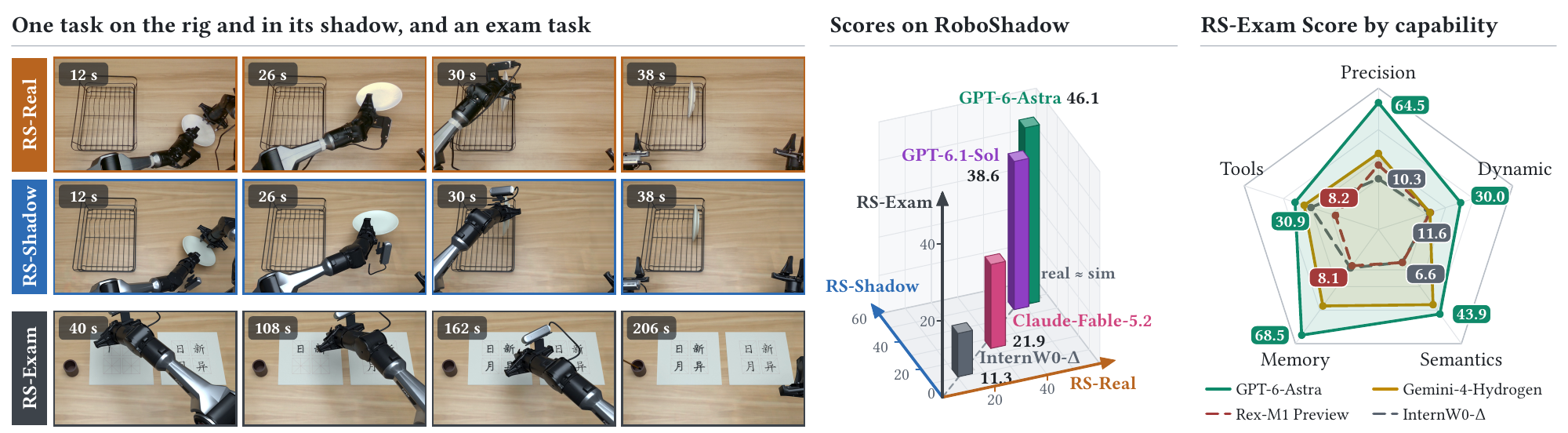}
\captionsetup{hypcap=false}
\captionof{figure}{\textbf{\bench at a glance.}
RS-Real is the set of nine tasks on the real workbench, RS-Shadow is their reconstruction in simulation, and RS-Exam is the 51 simulated exam tasks (17 task families at three levels).
Left: one R5 episode (plate into rack), the same joint trajectory run on the real workbench and in simulation, shown at the same moments, and a code-policy episode of the exam task S2-\Lthree (brush calligraphy).
Middle: each policy stands on the floor at its RS-Real and RS-Shadow Scores, and its height is its RS-Exam Score. The dashed line marks equal RS-Real and RS-Shadow Scores.
Right: RS-Exam Score per capability group (\cref{tab:main}) on a square-root radial scale, dashed: best VLA and WAM.}
\captionsetup{hypcap=true}
\label{fig:\currfilebase}%
\end{strip}

\def\currfilebase{teaser}%
\maketitle
\renewenvironment{strip}{\begin{figure*}[t]}{\end{figure*}}
\makeatletter
\newcommand{\headfit}[1]{\setbox\z@\hbox{\@headfootfont #1}%
  \ifdim\wd\z@>0.92\textwidth \resizebox{0.92\textwidth}{!}{\box\z@}\else\box\z@\fi}
\fancyhead[LE]{\@headfootfont\thepage\quad\textbullet\quad\headfit{\@shortauthors}}
\fancyhead[RO]{\headfit{\shorttitle}\@headfootfont\quad\textbullet\quad\thepage}
\makeatother
\renewcommand{\dblfloatpagefraction}{0.8}%

\section{Introduction}
\label{sec:intro}

Generalist manipulation policies are advancing along three lines.
Vision-language-action models (VLAs) map images and language directly to actions~\cite{kim2024openvla,liu2024rdt,pi05}.
World action models (WAMs) jointly predict future observations and actions~\cite{kim2026cosmospolicy,ye2026dreamzero}.
Most recently, frontier vision-language models (VLMs) and coding agents control robots without any task demonstrations~\cite{shi2026maestro,tsui2026faea,hu2026via,gao2026hexashell}. %
Progress on all three is measured mostly in simulation, and surveys of VLA evaluation find that a few benchmarks dominate~\cite{song2026evaluation,choi2026vlaeval,kawaharazuka2025vlareview}: %
over 70\% of the VLA papers that evaluate in simulation use LIBERO, SimplerEnv or CALVIN~\cite{song2026evaluation}. %
Success rate is almost the only metric, and fewer than a third of these papers report inference latency~\cite{song2026evaluation}. %

Most of these benchmarks are built in simulation alone~\cite{yu2019metaworld,james2020rlbench,mees2022calvin,liu2023libero,zhang2025vlabench}, and the gap to a real counterpart is seldom measured.
Whether a simulated score predicts real performance has been studied first for navigation~\cite{kadian2020sim2real} and then for manipulation~\cite{li2024simpler,pumacay2024colosseum,sedlacek2025realm,jain2025polaris}. %
These studies run the same policies on a real setup and its simulated copy and correlate the two success rates. %
The policies they check are trained on robot data, mostly for single-arm tasks with rigid objects.
To our knowledge, no study has checked whether simulated and real results agree for frontier VLMs acting as policies, %
or for bimanual tasks that demand precision and reaction.

We present \bench, a benchmark whose simulator is the shadow of a real bimanual workbench: the two mirror each other and can be checked against each other (\cref{fig:pipeline}).
We build it by closing a loop on nine real tasks (\emph{RS-Real}) and the same tasks rebuilt in simulation (\emph{RS-Shadow}):
we teleoperate each task on the real robot, let a coding agent reconstruct the recording in simulation, write a code policy that solves the task there, and replay the trajectory of that policy on the real robot.
We align the shadow with the real workbench at three levels: calibrated cameras and geometry with a renderer fitted to the real images, motion limits that model the controller of the real arms, and contact behavior refined by replaying simulated trajectories on the real workbench.
The exam is then held in the shadow: \emph{RS-Exam}, 51 simulation-only tasks, 17 task families at three levels with 50, 5 and 0 demonstrations.
VLAs, WAMs and VLMs are evaluated on one wall clock, where the world keeps running while a policy computes, so inference time counts.

Our experiments lead to three findings.
\textbf{Simulated scores track real ones, for VLMs, VLAs and WAMs alike.}
Scores on RS-Shadow correlate with those on RS-Real ($r=0.85$ over 45 policy--task pairs of five VLM, VLA and WAM policies), %
and predict those on RS-Exam ($r=\ifarxiv 0.99\else 0.96\fi$ over \ifarxiv six\else five\fi{} VLM policies). %
\textbf{Fine-tuned VLAs and WAMs lag far behind frontier VLMs on semantics, do not recover from failure, and do not generalize.}
On semantic tasks the best of eleven succeeds in 4.6\% of the episodes, against \ifarxiv 45.8\% for the zero-shot GPT-6.2-Astra\else 33.3\% for the zero-shot GPT-6-Astra\fi. %
After a collision they reach the next checkpoint far less often (11\% vs.\ 19\%), unlike VLM policies (22\% vs.\ 20\%). %
With 50, 5 and 0 demonstrations per task the best of them succeeds in 12.6\%, 1.2\% and 0\% of the episodes. %
\textbf{Speed is a capability.}
Served at ultrafast instead of typical speed, GPT-6-Astra raises its success rate from 20.1\% to 31.5\% and more than doubles its Score in the Dynamic group (12.6 $\rightarrow$ 30.0). %

In summary, our contributions are:
\begin{itemize}
  \item A real-to-sim-to-real pipeline that moves real tasks into simulation and verifies them by replay on the real robot.
  \item RS-Real and RS-Shadow, nine tasks on the real robot and in its shadow, the first paired sim--real evaluation of frontier VLM policies.
  \item RS-Exam, 51 simulation-only tasks in five capability groups, on which VLAs, WAMs and VLMs are scored on one wall clock.
\end{itemize}

\section{Related Work}
\label{sec:related}

\begin{table}[t]
\centering
\caption{\textbf{Comparison with manipulation benchmarks.}
R2S: scenes rebuilt from real setups and checked against real runs.
Limits: simulated motion obeys the real arm's velocity and acceleration limits.
Dynamic: moving targets.
Physics: fluids, deformables and articulation.
Precision: millimeter tolerances.
Latency: inference time is charged to the simulated clock.
\pmark: partly.}
\label{tab:comparison}
\footnotesize
\setlength{\tabcolsep}{2pt}
\resizebox{\columnwidth}{!}{%
\begin{tabular}{@{}lcccccc@{}}
\toprule
Benchmark & R2S & Limits & Dynamic & Physics & Precision & Latency \\
\midrule
LIBERO~\cite{liu2023libero}                & \xmark & \xmark & \xmark & \pmark & \xmark & \xmark \\
SimplerEnv~\cite{li2024simpler}            & \cmark & \pmark & \xmark & \pmark & \xmark & \xmark \\
CALVIN~\cite{mees2022calvin}               & \xmark & \xmark & \xmark & \pmark & \xmark & \xmark \\
RLBench~\cite{james2020rlbench}            & \xmark & \xmark & \xmark & \pmark & \pmark & \xmark \\
RoboCasa~\cite{nasiriany2024robocasa}      & \xmark & \xmark & \xmark & \pmark & \pmark & \xmark \\
RoboTwin 2.0~\cite{chen2025robotwin2}      & \xmark & \xmark & \xmark & \pmark & \xmark & \xmark \\
RoboDojo~\cite{chen2026robodojo}           & \pmark & \xmark & \pmark & \cmark & \pmark & \xmark \\
\midrule
\bench (ours)                              & \cmark & \cmark & \cmark & \cmark & \cmark & \cmark \\
\bottomrule
\end{tabular}%
}
\end{table}

\paragraph{Simulated manipulation benchmarks.}
Most progress in manipulation is reported on simulated benchmarks, including RLBench~\cite{james2020rlbench}, CALVIN~\cite{mees2022calvin}, LIBERO~\cite{liu2023libero}, ManiSkill3~\cite{tao2024maniskill3}, RoboCasa~\cite{nasiriany2024robocasa}, BEHAVIOR-1K~\cite{li2022behavior1k}, VLABench~\cite{zhang2025vlabench}, RoboTwin~2.0~\cite{chen2025robotwin2} and RoboDojo~\cite{chen2026robodojo}.
Most pause the simulator while the policy computes and bound an episode by a budget of simulated steps or time, and their scenes are designed in simulation.
Several add real-robot experiments, to show that simulated data helps real-world training~\cite{nasiriany2024robocasa,chen2025robotwin2} or as a separate real-world suite~\cite{chen2026robodojo}, but do not measure the gap between simulated and real scores (\cref{tab:comparison}).

\paragraph{Real-to-sim evaluation.}
Closest to our goal are simulators built to stand in for real-robot evaluation and checked against real rollouts.
SIMPLER~\cite{li2024simpler} matches the visuals and controllers of two real setups, and its Google Robot controller also bounds velocity, acceleration and jerk.
It shows that simulated and real success rates correlate, and later work reports such agreement for more scenes, perturbations and robots~\cite{pumacay2024colosseum,sedlacek2025realm,zhu2026viser,jain2025polaris,ranawaka2026simfoundry,yin2026geniesim3,xiao2026h2rbench}.
Gaussian splatting rebuilds the appearance of a real scene~\cite{jiang2025gsworld,li2024robogsim,han2025re3sim,zhang2025softbodygs}, and recent systems let a VLM or coding agent drive the reconstruction~\cite{chen2026agenticreal2sim,li2026agenticrsr,li2026arstag}.
The policies evaluated this way are mostly trained on real data, for single-arm tasks with rigid objects.
\bench builds its simulator in the same spirit from a real bimanual workbench (\cref{sec:exp-simreal}).

\paragraph{Latency-aware and dynamic evaluation.}
Recent simulated benchmarks add moving targets~\cite{xie2026dynamicvla,fang2026domino,yun2026physmani,zhang2026movebench}, and some keep the simulation running while the policy computes, with a latency measured on the evaluator's hardware or set by hand~\cite{liao2026dynamicmanip,chen2026reflex,motionforge2026,ren2026liberodynamic}.
For language agents, Real-Time Reasoning Gym~\cite{wen2025realtimereasoning} uses the number of generated tokens as a hardware-independent clock.
\bench charges inference time on every task, static ones included, and times API-served VLMs with such a token clock (\cref{sec:protocol}).

\paragraph{Policies and data regimes.}
VLAs~\cite{zitkovich2023rt2,kim2024openvla,black2024pi0,pi05,bjorck2025gr00tn1} and WAMs~\cite{liao2025genieenvisioner,ye2026dreamzero,kim2026cosmospolicy} are mostly compared in simulation after fine-tuning on about 50 demonstrations per task, the protocol of LIBERO and RoboTwin~2.0~\cite{liu2023libero,chen2025robotwin2}.
Few-shot results exist with one to twenty demonstrations, by fine-tuning~\cite{liu2024rdt,xu2026vgas} or in context~\cite{fu2024icrt,vosylius2024instant,dipalo2024kat,sridhar2025ricl}, but each work defines its own tasks and splits.
Without robot demonstrations or training, general language and vision-language models control robots by writing code over perception and motion primitives~\cite{liang2023cap,huang2023voxposer,huang2024rekep,fu2026capx} or by choosing among actions drawn on the image~\cite{nasiriany2024pivot}.
Frontier models now reach non-trivial scores this way on existing simulated suites~\cite{chu2026openrua,zhang2026astra,guo2026robodawn}, in evaluations that pause the simulation while the agent thinks.
\bench evaluates all three regimes on the same tasks under one clock.

\section{Closing the Real-to-Sim-to-Real Loop}
\label{sec:real2sim}

\begin{figure*}[t]
\centering
\includegraphics[width=\linewidth]{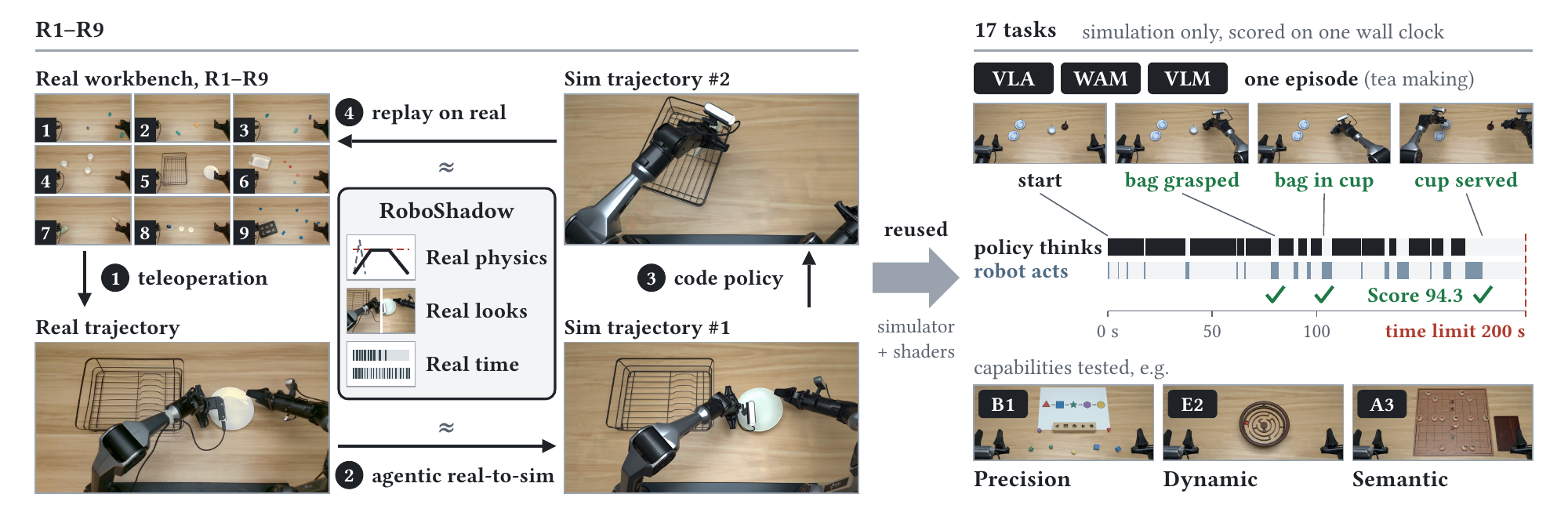}
\caption{\textbf{Overview of \bench.}
\textbf{Left:} the real-to-sim-to-real loop on the nine RS-Real tasks and their RS-Shadow counterparts.
(1)~A task is teleoperated on the real workbench, (2)~agentic real-to-sim rebuilds the scene so that the recording replays in simulation, (3)~a code policy solves the task and provides the demonstrations, and (4)~its trajectory is replayed on the real workbench.
\textbf{Middle:} the shadow keeps the real joint speed limits, looks real (left half real, right half simulated), and keeps its clock running while the policy thinks. The physics and time panels are schematic.
\textbf{Right:} 51 simulation-only RS-Exam tasks, where VLA, WAM and VLM policies share one wall clock. The strip shows one tea-making episode at \Lone, with thinking (dark), acting (blue) and three checkpoints (green) within the 200\,s time limit.}
\label{fig:pipeline}
\end{figure*}

\bench has three groups of tasks: \emph{RS-Real}, nine tasks on a real bimanual workbench, \emph{RS-Shadow}, the same tasks rebuilt in simulation, and \emph{RS-Exam}, 51 simulation-only exam tasks (\cref{sec:benchmark}).
RS-Real and RS-Shadow build and check the simulator and are not scored, and the simulator is built around one loop (\cref{fig:pipeline}, left), and each pass shows where simulation and reality still differ.

\subsection{Step 1: Teleoperation on the Real Workbench}
\label{sec:rig}
The workbench has two 6-DoF AgileX Piper arms with parallel grippers, a top camera and one camera on each wrist, all at 1920$\times$1080.
An operator teleoperates the nine RS-Real tasks (\cref{fig:tasks}, bottom right) with a PICO~4 headset and its controllers, and every joint command and camera stream is recorded. %

\paragraph{Calibration.}
\label{sec:calibration}
We calibrate the three cameras (intrinsics with lens distortion, the pose of the top camera, and hand-eye for the wrist cameras), the joint zeros of both arms and the finger length.
Board corners reproject with a median error of 0.1\,px in the top camera.

\subsection{Step 2: Agentic Real-to-Sim}
\label{sec:agentic}
A coding agent, GPT-6-Astra~\cite{gpt6astra} in the Codex framework, rebuilds each recording in simulation in two loops.
\emph{Object reconstruction:} from multi-view videos and one measured dimension per part, it models each object from geometric primitives until its renderings match the real images in all views.
\emph{Trajectory reconstruction:} it estimates the initial object poses from the calibrated cameras, replays the recorded joint commands, and corrects the poses until, at every gripper opening and closing, the object contours in the wrist camera agree with the real ones within a pixel threshold.

\subsection{Step 3: Code Policies}
\label{sec:experts}
A code policy is a program that solves one task in the simulator.
It is privileged, reading true object poses, contact forces and the goal, but acts only through the 14-D action space of the evaluated policies, seven values per arm, so objects move only by physical contact.
The policies are written by Claude Opus 5.5~\cite{claudeopus55} and GPT-6-Astra~\cite{gpt6astra} under human supervision, on a shared skill library with cuRobo~\cite{sundaralingam2023curobo} motion planning and closed-loop pick, place and insert skills that measure the object after each motion and retry.
All of them stay within the limits of the real arm, with a 10\% margin under its acceleration limit.
On the RS-Shadow tasks a code policy never reads the teleoperated actions, so its trajectory is independent of the recording.
On RS-Exam its successful episodes become the demonstrations, 50 per \Lone task and 5 per \Ltwo task (\cref{sec:levels}).

\subsection{Step 4: Replay on Real}
\label{sec:replay}
\ifarxiv\begin{figure*}[t]
\centering
\includegraphics[width=\textwidth]{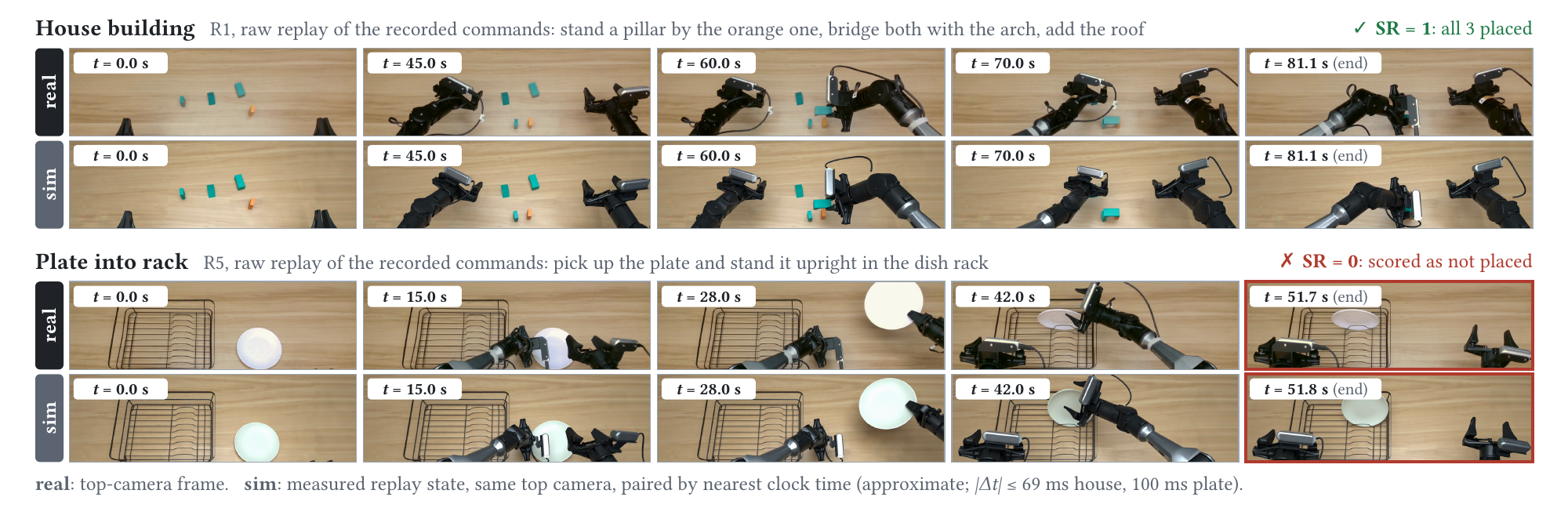}
\caption{\textbf{Frame-by-frame real-to-sim replay.}
Two teleoperated episodes are replayed in simulation by executing the recorded commands unchanged. Real (top) and simulated (bottom) top-camera frames are paired by time ($|\Delta t|\le 100$\,ms).
House building (R1) succeeds. In plate into rack (R5) the simulated plate ends leaning too far and does not count as placed.
In the real R5 frames only the plate is color-corrected (one per-channel gain inside a mask).}
\label{fig:replay}
\end{figure*}
\fi%
Replaying the trajectory of a code policy on the real workbench closes the loop.
We place the objects against the calibrated top-camera image so that they start as in simulation.
Without the motion limits of \cref{sec:limits}, a simulated trajectory asks more than the real arm can follow, and its end effector ends centimeters away.
Within the limits the Piper still has execution errors of its own, so replay reproduces only tasks that tolerate errors of about 5\,mm.

\subsection{Real Physics and Real Looks}
\label{sec:sim}
\paragraph{Controller limits.}
\label{sec:limits}
A simulated arm follows any command, while the real Piper moves its joints at most at 3\,rad/s and its firmware caps joint acceleration at 5\,rad/s\textsuperscript{2}.
The simulator models this controller and keeps every command within both limits.
The limits matter: on RoboDojo~\cite{chen2026robodojo}, executing a strong open-source policy under the motion limits of its robot drops its success rate over 42 tasks from 27.6\% to 9.3\%.
We therefore make the motion limits part of the benchmark specification, together with the task geometry and the success conditions.

\paragraph{Robot model and contact.}
The simulator steps rigid bodies on the GPU with MuJoCo-Warp~\cite{todorov2012mujoco,mujocowarp} through the Newton physics engine~\cite{newton}, with a physics step of 0.5--2\,ms under a 200\,Hz joint controller.
All tasks share one robot model, which starts from the URDF of the real arms and takes the arm bases, cameras and table height from the calibration.
When a simulated trajectory behaves differently in its replay on the real workbench, we adjust the gripper model and tune friction by hand from the two videos, for example until a block pinched by its edge slips out of the gripper on both sides.
Water uses SPH~\cite{ihmsen2014iisph,bender2015dfsph}, the tea bag and the cable XPBD~\cite{macklin2016xpbd}, and the snap-fit bricks a model ported from BrickSim~\cite{wen2026bricksim}, each coupled to the rigid-body solver.

\paragraph{Real looks.}
The path-traced renderer shades textured glTF~\cite{glTF} meshes with a GGX metallic--roughness model~\cite{walter2007microfacet,burley2012physically}, with refraction, soft shadows and indirect light, four path samples per pixel and NVIDIA DLSS Ray Reconstruction~\cite{einhorn2023dlssrr}.
To match the real workbench, we fit the scene lighting to reference images and apply the calibrated lens distortion and fixed white balance and exposure gains.

\section{The \bench Benchmark}
\label{sec:benchmark}

\begin{figure*}[t]
\centering
\includegraphics[width=\textwidth]{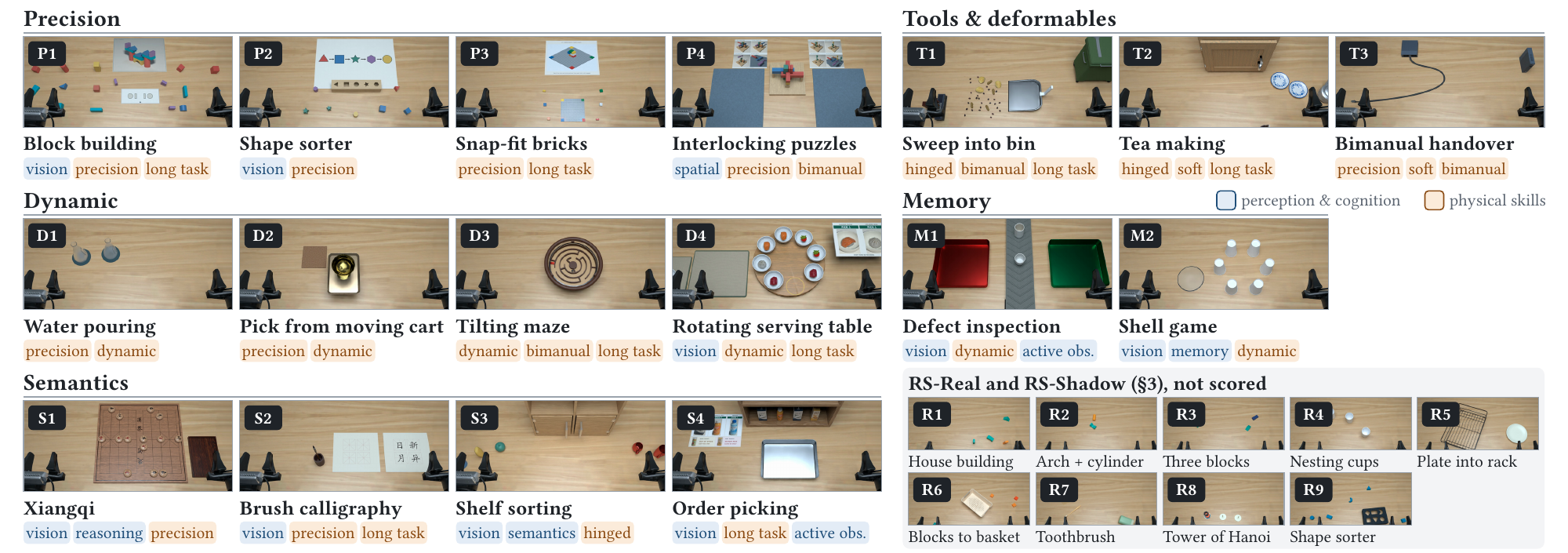}
\caption{\textbf{The 17 task families of RS-Exam}, in the five capability groups of \cref{tab:main}. Each family comes at three levels, which gives 51 RS-Exam tasks.
Chips name the capabilities a task tests (blue: perception and cognition, orange: physical skills).
\emph{Bottom right:} the nine RS-Real tasks (R1--R9), also rebuilt in simulation as RS-Shadow tasks, not scored.}
\label{fig:tasks}
\end{figure*}

\subsection{Tasks and Capabilities}
\label{sec:tasks}
RS-Exam has 17 task families in five capability groups (\cref{fig:tasks}).
Each family is posed and evaluated at three levels (\cref{sec:levels}), so a family at one level is one RS-Exam task, 51 in total, named \eg P2-\Lthree.
Three things set the families apart from existing suites.

\textbf{Human activities with rules.}
Playing Xiangqi (S1) asks for a legal and good move, and brush calligraphy (S2) for characters copied stroke by stroke with a soft brush.
A demonstration of the motion alone does not carry this knowledge.

\textbf{Physical interaction beyond rigid pick-and-place.}
Pouring (D1) depends on particle-based water, the tea bag (T2) and the cable (T3) deform while handled, snap-fit bricks (P3) connect only when aligned and pressed hard enough, and the bending bristles of the brush (S2)~\cite{chu2002brush} decide the ink left on the paper. %

\textbf{Dynamics and physical understanding.}
In many tasks the scene moves on its own: the policy tilts a maze to roll a ball (D3) or picks from a moving cart (D2), a rotating table (D4) and a conveyor for defect inspection (M1), and must act in time.
Goals are given only by the instruction or by physical cards that the cameras see.

\subsection{Faster Evaluation}
\label{sec:speed}
\begin{table}[t]
\centering
\caption{\textbf{Simulation speed.} Physics: simulated seconds per wall-clock second (real-time factor), same control inputs on 12 tasks (hardware in the \ifarxiv appendix\else supplement\fi). Rendering: three-camera sets per second on one RTX~4090 at $1280\times720$ and 4 samples per pixel.}
\label{tab:sim-speed}
\footnotesize
\setlength{\tabcolsep}{3pt}
\begin{tabular}{l r @{\hspace{8pt}} l r}
\toprule
Physics & $\times$ real time & Rendering & sets/s \\
\midrule
Ours                               & \textbf{1.19} & Ours            & \textbf{89.7} \\
Genesis~\cite{genesis2026genesisworld} & 0.23 {\scriptsize(5.1$\times$)} & Genesis-Nyx~\cite{genesisNyx2026}     & 35.0 {\scriptsize(2.6$\times$)} \\ %
ManiSkill~\cite{tao2024maniskill3} & 0.17 {\scriptsize(7.1$\times$)} & SAPIEN (rt-med)~\cite{xiang2020sapien} & 5.3 {\scriptsize(17$\times$)} \\ %
Isaac Sim~\cite{mittal2025isaaclab} & 0.04 {\scriptsize(30$\times$)}  & & \\ %
\bottomrule
\end{tabular}
\end{table}

Every episode runs in its own simulation, so the speed of one scene decides how long an evaluation takes.
On our tasks ported to three other simulators with the same control inputs, our physics is 5.1--30$\times$ faster, and our renderer is 2.6--17$\times$ faster than other path tracers (\cref{tab:sim-speed}).
Part of the lead comes from running each physics step as one CUDA graph: with the same change, Genesis~\cite{genesis2026genesisworld} trails by 1.2--9.9$\times$ on four tasks.
The ports are ours and time one scene, not the peak batched throughput of the other simulators.
On a single RTX 4090, the simulation, including rendering and recording, runs at a median of 0.21$\times$ real time once policy inference is excluded, policy inference takes on average only 8\% of the wall-clock time, and one policy needs a median of 127 GPU-hours to complete all 680 episodes of \Lone--\Lthree.

\subsection{Three Levels}
\label{sec:levels}
\begin{figure*}[t]
\centering
\includegraphics[width=\textwidth]{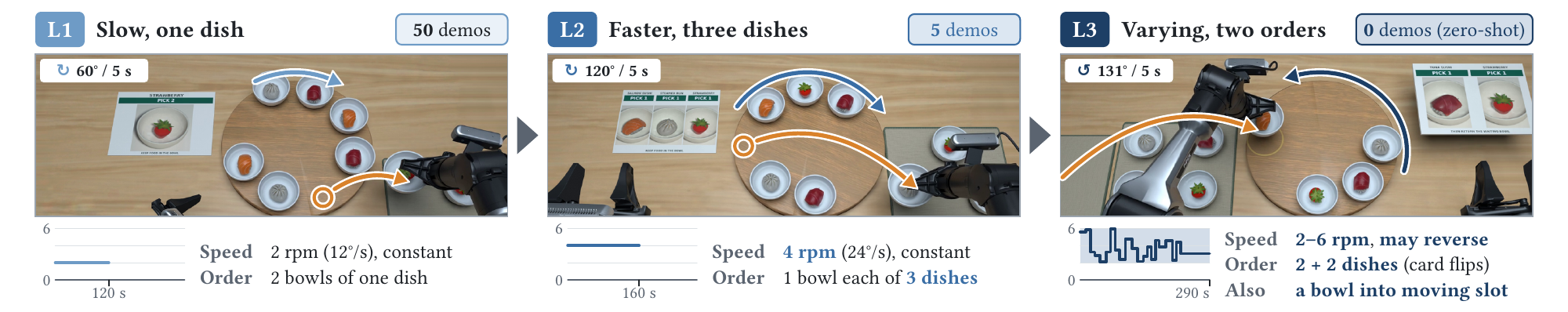}
\caption{\textbf{How one task family gets harder from \Lone to \Lthree: rotating serving table (D4).}
From level to level the turntable turns faster and less predictably, the order of bowls gets longer, and the demonstrations shrink from 50 to 5 to 0.
Orange arrows: pick to place; blue arrows: table rotation in the next 5\,s; plots: turntable speed over time; bold: harder than the level before.}
\label{fig:levels}
\end{figure*}

The three levels differ in how much data the policy gets and in how hard the task is (\cref{fig:levels}).
\Lone follows existing benchmarks~\cite{liu2023libero,chen2025robotwin2,nasiriany2024robocasa} with 50 demonstrations, \Ltwo the few-shot setting of recent work~\cite{liu2024rdt,zheng2026egoscale,xu2026vgas} with 5, and \Lthree gives none, for general VLMs that act without task-specific data.
From \Lone to \Lthree a family also asks for more semantic understanding, tighter precision and faster reaction.

\subsection{Evaluation Protocol}
\label{sec:protocol}
\begin{table}[t]
\centering
\caption{\textbf{Token clock of the VLM policies.} Tokens: output tokens per call with reasoning (mean / median). $^*$Not max: at max a call took a median of 6.3k tokens (p90 29k), \ie 65\,s (p90 292\,s) per call on this clock.}
\label{tab:tps}
\footnotesize
\setlength{\tabcolsep}{4pt}
\begin{tabular}{llccc}
\toprule
Model & Effort & $t_\text{call}$ & TPS & Tokens \\
\midrule
\ifarxiv GPT-6.2-Astra & max & 0.5\,s & 200 & 406 / 294 \\ \fi%
GPT-6-Astra (typical)~\cite{gpt6astra} & xhigh  & 2.0\,s & 50  & 275 / 238 \\
GPT-6-Astra (ultrafast)~\cite{gpt6astra} & xhigh  & 0.5\,s & 200 & 343 / 302 \\
GPT-6.1-Sol~\cite{gpt61sol} & max    & 0.5\,s & 200 & 528 / 538 \\
GPT-6.1-Terra~\cite{gpt61terra} & max    & 1.0\,s & 200 & 182 / 128 \\
Gemini-4-Hydrogen~\cite{gemini4hydrogen} & xhigh  & 1.0\,s & 300 & 1733 / 1510 \\
Claude-Fable-5.2~\cite{claudefable52} & medium$^*$ & 2.0\,s & 100 & 1143 / 731 \\
\bottomrule
\end{tabular}
\end{table}

Every policy runs in its own server process through XPolicyLab~\cite{community2026xpolicylab} and receives only what the real robot would offer: RGB images from the three cameras (VLM policies also use the top-camera depth), the instruction and proprioception.
It returns a chunk of joint or end-effector targets, executed under the motion limits of \cref{sec:limits}.
Simulator state and success signals never reach the policy, and there is no ``done'' action.

\paragraph{Time, not steps.}
There is no step budget. Each RS-Exam task has a time limit in simulated seconds, about three times the median success time of the code policy (\cref{sec:experts}). %
A call issued at time $s$ with latency $L$ delivers its chunk at $s+L$, and meanwhile the robot finishes its current chunk and then holds while the world keeps moving.
Inference therefore costs time on every task, on static tasks against the time limit and on dynamic ones as a changing scene.
For VLA and WAM policies, $L$ is the inference time measured on one RTX~4090.
API latency fluctuates with load, so a VLM policy step with $n_\text{call}$ model calls and $N_\text{out}$ output tokens, reasoning included, is charged
$L = n_\text{call}\, t_\text{call} + N_\text{out}/\text{TPS}$,
with a fixed time to first token $t_\text{call}$ and output speed TPS per model setting (\cref{tab:tps}).

Test objects and goals are disjoint from those of the demonstrations, and a scene admits several goals, so a memorized motion does not succeed.

\subsection{Metrics}
\label{sec:metrics}
\ifarxiv\begin{figure*}[t]
\centering
\includegraphics[width=\textwidth]{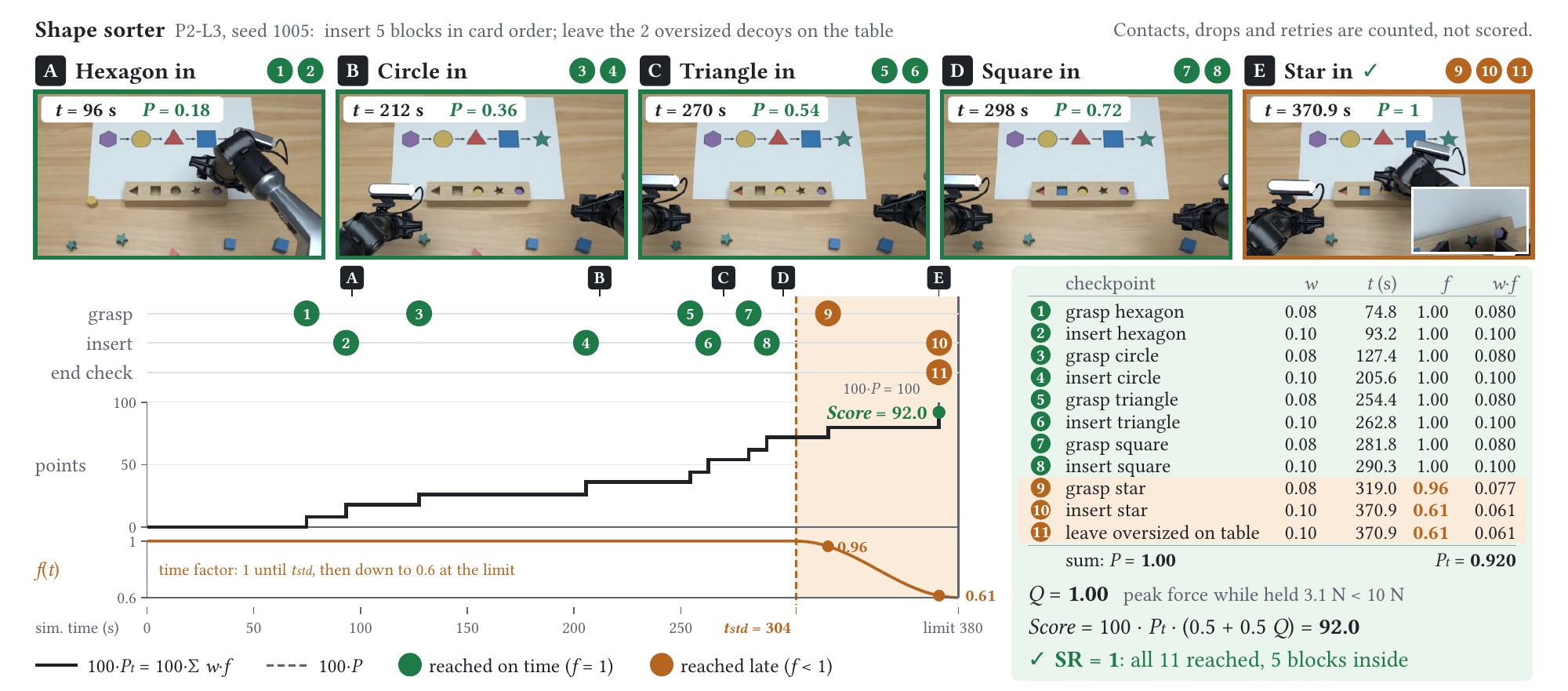}
\caption{\textbf{How \bench scores one episode} (shape sorter P2-\Lthree).
Each of the 11 checkpoints counts when it is first reached, weighted by a time factor $f$ that is 1 up to the standard time and eases to 0.6 at the time limit.
All are reached ($P=1$), but the last three arrive late, so $P_t=0.920$, and with full quality ($Q=1$) the Score is 92.0.}
\label{fig:score-example}
\end{figure*}
\fi%
A program scores every episode from the measured physical state, with no human or model judge.
Each RS-Exam task defines weighted checkpoints, \eg ``tea bag in cup''.
An episode succeeds ($\text{SR}=1$) if all checkpoints are reached, the goal still holds, and a task-specific quality, such as the placement error, passes its threshold.
The Score (0--100) gives partial credit: the weighted share of reached checkpoints, scaled by the quality and discounted for checkpoints reached in the last 20\% of the time limit.
We report SR as the primary metric and Score as a finer one.

\section{Experiments}
\label{sec:experiments}

\subsection{Setup}
\label{sec:setup}
\paragraph{\hk{Policies.}}
\hk{We evaluate three classes of policies.
\emph{VLAs:} $\pi_{0.5}$~\cite{pi05}, Xiaomi-Robotics-1~\cite{xiaomi2026robotics1}, Rex-M1 Preview (fine-tuned from it)}\hk{, KinRT~\cite{yang2026kinrt}, DM0.5~\cite{dexmal2026dm05}, ME-Brain-1.0~\cite{he2026mebrain}, GalaxeaVLA (G0.5)~\cite{liu2026g0} and X-VLA~\cite{zheng2025xvla}.
\emph{WAMs:} InternW0-$\Delta$~\cite{miao2026internw0delta}, OpenWAM-$\alpha$~\cite{wang2026openwam} and FLUX 3 Action~\cite{bfl2026flux3action}.}
\emph{VLM policies:} \ifarxiv GPT-6.2-Astra, \fi GPT-6-Astra, GPT-6.1-Sol, GPT-6.1-Terra, Gemini-4-Hydrogen and Claude-Fable-5.2 run in the agent framework PyRUA-Lean~\cite{si2026pyrualean}.
The model writes Python over motion, gripper and perception primitives, the last segmenting named objects with SAM3~\cite{carion2025sam3} and measuring them in the top-camera depth image.
No primitive reads simulator state and no demonstration is given, so every VLM policy is zero-shot.

\paragraph{\hk{Training.}}
\hk{Each VLA and WAM starts from its released weights and follows the fine-tuning recipe of its authors, and one model is trained for all 17 task families.
We train in two stages.
The first stage uses the 850 L1 demonstrations (50 per L1 task, 1.06\,M frames at 25\,Hz), and its checkpoint is tested on L1.
The second stage continues from this checkpoint on the 85 L2 demonstrations alone (5 per L2 task, 0.21\,M frames) at half the learning rate for about four passes. Its checkpoint is tested on L2 and, without any L3 data, on L3.}

\paragraph{\hk{Evaluation.}}
\hk{All policies run on the public test split, whose seeds and object pools are disjoint from the demonstrations.
VLA/WAM policies get 20 seeds per task on L1 and 10 per task on L2 and on L3, 680 episodes per policy.}
VLM policies get 3 to 5 seeds per task on each level\ifarxiv, and GPT-6.2-Astra 2\fi.
\hk{The robot is controlled at 25\,Hz, and every policy executes its action chunks as its authors deploy it, except that three policies execute more steps per chunk.
Inference takes 0.09\,s to 2.1\,s per chunk, and this time is charged to the simulated clock.
As on the real arms, an episode ends with a protective stop when a contact force stays above 50\,N for one second.}

\begin{table*}[t]
\centering
\caption{\textbf{Main results} on the 51 RS-Exam tasks, per capability group. VLAs and WAMs are fine-tuned on 50 and 5 demonstrations per task for \Lone and \Ltwo, and VLM policies are zero-shot. Latency: median per action chunk (VLA, WAM) or per model call (VLM, TPS in brackets). Underlined: best VLA/WAM. Bold: best VLM.\ifarxiv\ $^\dagger$Two test seeds per task instead of three or four.\fi}
\label{tab:main}
\footnotesize%
\setlength{\tabcolsep}{3.6pt}
\begin{tabular}{l cc cc cc cc cc cc c}
\toprule
\multirow{2}{*}{Policy} & \multicolumn{2}{c}{Precision} & \multicolumn{2}{c}{Dynamic} & \multicolumn{2}{c}{Semantics} & \multicolumn{2}{c}{Memory} & \multicolumn{2}{c}{Tools \& deform.} & \multicolumn{2}{c}{Overall} & Latency \\
\cmidrule(lr){2-3}\cmidrule(lr){4-5}\cmidrule(lr){6-7}\cmidrule(lr){8-9}\cmidrule(lr){10-11}\cmidrule(lr){12-13}
 & Score & SR\,(\%) & Score & SR\,(\%) & Score & SR\,(\%) & Score & SR\,(\%) & Score & SR\,(\%) & Score & SR\,(\%) & (s) \\
\midrule
\hkrow Rex-M1 Preview~\cite{xiaomi2026robotics1} & \underline{16.7} & \underline{9.2} & 12.0 & 3.8 & 6.7 & 2.1 & 8.1 & \underline{5.8} & 8.2 & 2.2 & 10.7 & \underline{4.6} & 0.45 \\
\hkrow Xiaomi-Robotics-1~\cite{xiaomi2026robotics1} & 9.2 & 0.4 & \underline{13.1} & \underline{5.8} & 5.9 & 0.8 & 5.7 & 3.3 & 11.5 & 5.6 & 9.3 & 3.0 & 0.29 \\
\hkrow $\pi_{0.5}$~\cite{pi05} & 7.6 & 2.9 & 8.8 & 1.2 & 3.7 & 1.7 & 0.7 & 0.0 & 15.3 & \underline{10.6} & 7.5 & 3.2 & 0.09 \\
\hkrow KinRT~\cite{yang2026kinrt} & 7.4 & 1.7 & 10.4 & 1.7 & 2.7 & 0.8 & 1.7 & 0.0 & 12.5 & 7.2 & 7.2 & 2.3 & 0.15 \\
\hkrow DM0.5~\cite{dexmal2026dm05} & 3.1 & 0.0 & 7.9 & 0.4 & 1.6 & 0.4 & 3.8 & 2.5 & 7.1 & 1.7 & 4.7 & 0.8 & 1.08 \\
\hkrow ME-Brain-1.0~\cite{he2026mebrain} & 4.1 & 0.4 & 4.6 & 0.0 & 2.4 & 0.4 & 3.0 & 2.5 & 8.4 & 2.2 & 4.5 & 0.9 & 0.95 \\
\hkrow GalaxeaVLA (G0.5)~\cite{liu2026g0} & 2.5 & 0.0 & 3.7 & 0.0 & 1.0 & 0.0 & 3.0 & 1.7 & 5.7 & 0.6 & 3.0 & 0.3 & 0.51 \\
\hkrow X-VLA~\cite{zheng2025xvla} & 0.7 & 0.0 & 3.8 & 0.0 & 0.6 & 0.0 & 0.1 & 0.0 & 2.8 & 0.6 & 1.7 & 0.1 & 0.14 \\
\midrule
\hkrow InternW0-$\Delta$~\cite{miao2026internw0delta} & 10.3 & 2.1 & 11.6 & 2.5 & 6.6 & 1.2 & \underline{9.1} & 5.0 & \underline{20.2} & \underline{10.6} & \underline{11.3} & 3.8 & 0.78 \\
\hkrow OpenWAM-$\alpha$~\cite{wang2026openwam} & 9.8 & 1.7 & 5.7 & 0.0 & 4.0 & 1.2 & 4.7 & 3.3 & 7.6 & 4.4 & 6.5 & 1.9 & 0.96 \\
\hkrow FLUX 3 Action~\cite{bfl2026flux3action} & 7.7 & 0.4 & 5.7 & 0.0 & \underline{8.3} & \underline{4.6} & 2.9 & 2.5 & 5.8 & 1.1 & 6.5 & 1.7 & 2.11 \\
\midrule
\ifarxiv GPT-6.2-Astra$^\dagger$ & \textbf{85.2} & \textbf{54.2} & \textbf{43.2} & \textbf{37.5} & \textbf{79.2} & \textbf{45.8} & \textbf{85.6} & \textbf{75.0} & \textbf{48.4} & \textbf{33.3} & \textbf{67.4} & \textbf{47.1} & 2.0\,(200) \\ \fi
GPT-6-Astra (ultrafast)~\cite{gpt6astra} & \cvprbf{64.5} & \cvprbf{41.7} & \cvprbf{30.0} & \cvprbf{16.7} & 43.9 & \cvprbf{33.3} & \cvprbf{68.5} & \cvprbf{58.3} & \cvprbf{30.9} & \cvprbf{17.6} & \cvprbf{46.1} & \cvprbf{31.5} & 2.0\,(200) \\
GPT-6.1-Sol~\cite{gpt61sol} & 54.1 & 33.3 & 15.9 & 5.6 & \cvprbf{44.9} & \cvprbf{33.3} & 66.2 & 50.0 & 21.4 & 11.1 & 38.6 & 24.8 & 3.2\,(200) \\
GPT-6-Astra (typical)~\cite{gpt6astra} & 43.0 & 25.0 & 12.6 & 6.2 & 36.8 & 31.2 & 44.7 & 37.5 & 22.9 & 5.6 & 31.1 & 20.1 & 6.8\,(50) \\
GPT-6.1-Terra~\cite{gpt61terra} & 18.8 & 10.4 & 11.8 & 4.2 & 39.6 & 25.0 & 55.2 & 29.2 & 14.0 & 8.3 & 25.5 & 14.2 & 1.6\,(200) \\
Gemini-4-Hydrogen~\cite{gemini4hydrogen} & 23.2 & 14.6 & 11.8 & 2.1 & 34.7 & 27.1 & 35.9 & 20.8 & 24.5 & 13.9 & 25.0 & 15.2 & 6.0\,(300) \\
Claude-Fable-5.2~\cite{claudefable52} & 32.7 & 20.8 & 10.1 & 2.8 & 19.5 & 8.3 & 33.7 & 16.7 & 18.3 & 11.1 & 21.9 & 11.4 & 9.3\,(100) \\
\bottomrule
\end{tabular}%
\end{table*}
\subsection{Do Simulated Scores Reflect Real Ability?}
\label{sec:exp-simreal}
\begin{figure*}[t]
\centering
\includegraphics[width=\textwidth]{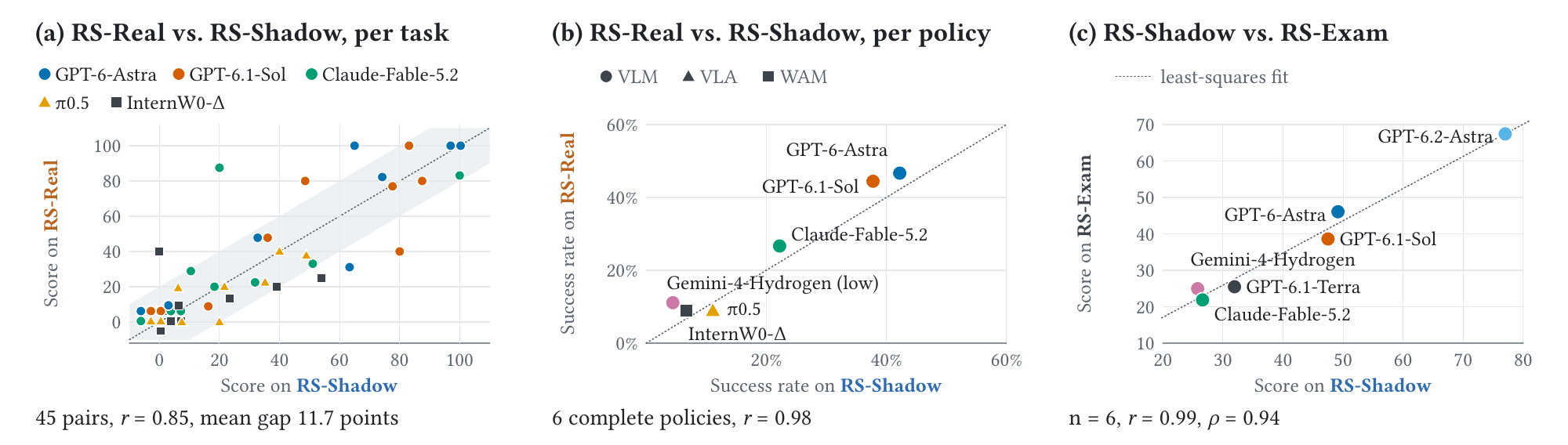}
\caption{\textbf{Do simulated scores reflect real ability?}
\textbf{(a)}~Score on the same five layouts of each task, real against simulated, one marker per policy and task. The shaded band marks a difference of at most 20 points.
\textbf{(b)}~Success rate, RS-Shadow tasks against RS-Real tasks, one marker per policy (Gemini-4-Hydrogen at low reasoning effort).
\textbf{(c)}~Score on the RS-Shadow tasks against Score on the RS-Exam tasks for the VLM policies, with a least-squares line.}
\label{fig:simreal}
\end{figure*}

The 51 RS-Exam tasks exist only in simulation, so a score on them is useful only if it tells us what the policy can do on the real robot.
We show this with a chain of two links over the same policies (\cref{fig:simreal}).
\emph{Link 1:} a policy succeeds on the RS-Shadow tasks where it succeeds on the nine RS-Real tasks.
\emph{Link 2:} a policy's score on the RS-Shadow tasks predicts its score on the RS-Exam tasks.

\paragraph{Protocol.}
The test set for link 1 is 45 layouts: the nine RS-Real tasks with five object layouts each, on the real workbench and in simulation.
The simulator renders every layout from the calibrated top camera, and an operator places the real objects on the outlines of that image.
The same policy runs each layout once on each side, with the same instruction, start pose and control rate, and success is decided by the task's scorer in simulation and by an operator on the real workbench.
For link 2 each policy runs on both task sets with the same inference clock.

\paragraph{Link 1: the simulated workbench agrees with the real one.}
On the real workbench the VLM policies run without a time limit, because served VLMs run far slower than their officially stated inference speeds, and their real Score counts hand-checked checkpoints.
For the six policies run on all 45 layouts on both sides (\cref{tab:simreal}), the outcome agrees on 218 of 270 layouts (Cohen's $\kappa=0.45$), and the success rates correlate with $r=0.98$ (\cref{fig:simreal}b).
Per task, the Scores of five of them (all but Gemini-4-Hydrogen) correlate with $r=0.85$ over 45 policy--task pairs (\cref{fig:simreal}a).

\begin{table}[t]
\centering
\caption{\textbf{RS-Real vs.\ RS-Shadow.} Successes out of 45 layouts (five per task), the same layouts on both sides. Score: mean over the nine tasks, on the real workbench from the hand-checked checkpoints.}
\label{tab:simreal}
\footnotesize
\setlength{\tabcolsep}{2.7pt}%
\newcommand{\tbd}{\textcolor{red}{TBD}}%
\begin{tabular}{l l cc cc}%
\toprule
 & & \multicolumn{2}{c}{Successes} & \multicolumn{2}{c}{Score} \\
\cmidrule(lr){3-4}\cmidrule(lr){5-6}
Policy & Class & Real & Sim & Real & Sim \\
\midrule
GPT-6-Astra~\cite{gpt6astra} & VLM & 21 & 19 & 52.9 & 49.2 \\
GPT-6.1-Sol~\cite{gpt61sol} & VLM & 20 & 17 & 48.2 & 47.5 \\
Gemini-4-Hydrogen (low)~\cite{gemini4hydrogen} & VLM & 5 & 2 & 19.9 & 12.4 \\
Claude-Fable-5.2~\cite{claudefable52} & VLM & 12 & 10 & 30.8 & 26.6 \\
$\pi_{0.5}$~\cite{pi05} & VLA & 4 & 5  & 15.7 & 19.7 \\
\hkrow InternW0-$\Delta$~\cite{miao2026internw0delta} & WAM & 4 & 3  & 12.9 & 13.4 \\
\bottomrule
\end{tabular}
\end{table}

\paragraph{Link 2: RS-Shadow predicts RS-Exam.}
\ifarxiv
Six VLM policies have been run on the RS-Shadow tasks and on the 51 RS-Exam tasks: GPT-6.2-Astra, GPT-6-Astra, GPT-6.1-Sol, GPT-6.1-Terra, Gemini-4-Hydrogen and Claude-Fable-5.2.
Their RS-Shadow Scores are 77.0, 49.2, 47.5, 31.9, 25.8 and 26.6, and their RS-Exam Scores are 67.4, 46.1, 38.6, 25.5, 25.0 and 21.9.
The Pearson correlation is $r=0.99$ and the Spearman rank correlation $\rho=0.94$ ($n=6$, \cref{fig:simreal}c). The only swap in rank is between Gemini-4-Hydrogen and Claude-Fable-5.2, whose RS-Shadow Scores differ by 0.8.
GPT-6.2-Astra has not been run on the real workbench, so it enters link 2 only, and its RS-Exam Score is from two test seeds per task.
\else
Five VLM policies have been run on the RS-Shadow tasks and on the 51 RS-Exam tasks: GPT-6-Astra, GPT-6.1-Sol, GPT-6.1-Terra, Gemini-4-Hydrogen and Claude-Fable-5.2.
Their RS-Shadow Scores are 49.2, 47.5, 31.9, 25.8 and 26.6, and their RS-Exam Scores are 46.1, 38.6, 25.5, 25.0 and 21.9.
The Pearson correlation is $r=0.96$ and the Spearman rank correlation $\rho=0.90$ ($n=5$, \cref{fig:simreal}c); the only swap in rank is between Gemini-4-Hydrogen and Claude-Fable-5.2, whose RS-Shadow Scores differ by 0.8.
\fi

Together, the two links show that the RS-Exam score reflects real performance, although its tasks were never built in the real world.

\begin{figure}[t]
\centering
\includegraphics[width=0.985\linewidth]{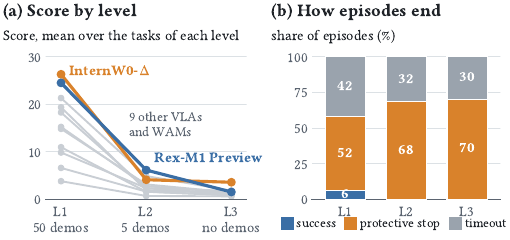}%
\vspace{-2mm}
\caption{\textbf{VLA/WAM policies from \Lone to \Lthree.}
(a) Task-averaged Score of the eleven VLAs and WAMs evaluated at all levels. (b) How their episodes end, pooled over the eleven policies, without the 2--4\% that end otherwise.%
A protective stop is triggered when an arm presses too hard for too long.}
\label{fig:vla-levels}
\vspace{-2mm}
\end{figure}

\ifarxiv\begin{table}[t]
\centering
\caption{\textbf{VLM policies by level.} Score and SR (\%) averaged over the 17 tasks of each level, and the share of episodes that end with a protective stop (Stop, \%). Zero-shot, \ifarxiv two\else three\fi{} to five test seeds per task (\cref{sec:supp-vlm}), latency charged as in \cref{tab:tps}. Bold: best per column.}
\label{tab:vlm-levels}
\small
\setlength{\tabcolsep}{2.6pt}
\resizebox{\linewidth}{!}{%
\begin{tabular}{l ccc ccc ccc}
\toprule
\multirow{2}{*}{Policy} & \multicolumn{3}{c}{\Lone} & \multicolumn{3}{c}{\Ltwo} & \multicolumn{3}{c}{\Lthree} \\
\cmidrule(lr){2-4}\cmidrule(lr){5-7}\cmidrule(lr){8-10}
 & Score & SR & Stop & Score & SR & Stop & Score & SR & Stop \\
\midrule
\ifarxiv GPT-6.2-Astra & \textbf{81.8} & \textbf{70.6} & 3 & \textbf{74.2} & \textbf{50.0} & 12 & \textbf{46.4} & \textbf{20.6} & 29 \\ \fi%
GPT-6-Astra (ultrafast) & \cvprbf{60.6} & \cvprbf{48.5} & 4 & \cvprbf{42.3} & \cvprbf{29.4} & 18 & \cvprbf{35.3} & 16.7 & 16 \\
GPT-6.1-Sol & 53.6 & 41.2 & 4 & 32.2 & 15.7 & 14 & 30.0 & \cvprbf{17.6} & 24 \\
GPT-6-Astra (typical) & 47.5 & 36.8 & 4 & 29.5 & 16.2 & 7 & 16.2 & 7.4 & 9 \\
GPT-6.1-Terra & 37.1 & 25.0 & 6 & 26.4 & 13.2 & 13 & 13.0 & 4.4 & 18 \\
Gemini-4-Hydrogen & 41.0 & 27.9 & 4 & 20.9 & 10.3 & 9 & 13.0 & 7.4 & 18 \\
Claude-Fable-5.2 & 33.5 & 22.1 & 15 & 17.0 & 7.4 & 30 & 15.4 & 7.8 & 26 \\
\bottomrule
\end{tabular}%
}
\end{table}
\fi%

\subsection{Main Results}
\label{sec:main-results}
\begin{figure*}[t]
\centering
\includegraphics[width=\textwidth]{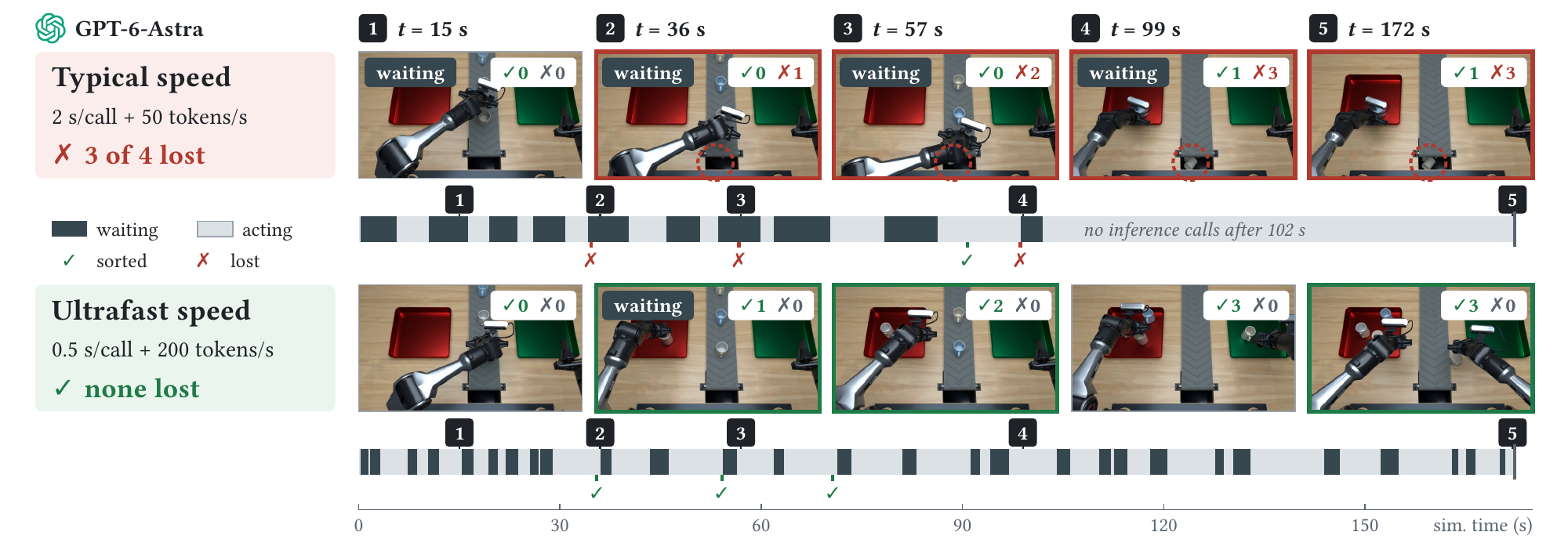}
\caption{\textbf{Same policy, same episode, two speeds.}
GPT-6-Astra on defect inspection at a conveyor (M1-\Lthree) at typical (top) and ultrafast (bottom) speed. Dark bar segments mark waiting for inference.
A typical-speed call is blind for a median of 5.9\,s, and all three lost pieces are lost during such a wait. Ultrafast loses none (Score 17.5 vs.\ 69.6).}
\label{fig:speed-episode}
\end{figure*}

\begin{figure}[t]
\centering
\includegraphics[width=\linewidth]{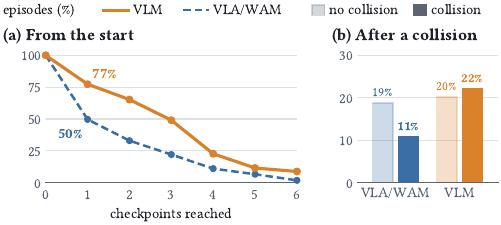}
\vspace{-2mm}
\caption{\textbf{Errors compound, and only VLM policies recover.}
\Lone episodes of four VLM policies (\ifarxiv GPT-6-Astra, GPT-6.1-Sol, GPT-6.1-Terra and Claude-Fable-5.2\else all but Gemini-4-Hydrogen\fi, orange) and the five best VLA/WAM policies (blue), pooled over the 17 tasks.
(a)~Share of episodes that reach at least $k$ checkpoints.
(b)~Share that reach the next checkpoint within 30\,s after a collision above 50\,N that does not end the episode (dark), and in matched episodes without a collision (light).}
\label{fig:l1-steps}
\vspace{-2mm}
\end{figure}

\paragraph{\hk{VLA/WAM policies are far from solving L1 and collapse beyond it.}}
\hk{With 50 demonstrations per task, the best VLA/WAM policies reach an L1 Score of 26.3 and a success rate of 12.6\% (\cref{fig:vla-levels}a).
With 5 demonstrations they succeed in 2 of 1,870 L2 episodes, and without demonstrations in none of 1,870 L3 episodes.
\ifarxiv
Over all levels the best reaches a Score of 11.3, against 67.4 for the zero-shot GPT-6.2-Astra policy and 46.1 for GPT-6-Astra. Both beat every VLA/WAM policy in every capability group, by the widest relative margin on semantics and memory.
\else
Over all levels the best reaches a Score of 11.3, against 46.1 for the zero-shot GPT-6-Astra policy, which beats every VLA/WAM policy in every capability group, by the widest relative margin on memory and semantics.
\fi}

\subsection{Analysis}
\label{sec:analysis}

\paragraph{\hk{VLA/WAM policies complete a prefix of the task, and success drains away along it.}}
\hk{On L1, 43\% of the VLA/WAM episodes reach at least one checkpoint, but only 6.0\% succeed (\cref{fig:vla-levels}b), and the share falls with every further checkpoint (\cref{fig:l1-steps}a).
On the shape sorter (P2), the five best VLA/WAM policies grasp the first block in 97\% of episodes, insert it in 55\% of these, and the second block in only 24\% of those that grasp it.}

\paragraph{\hk{Only VLM policies recover from their own mistakes.}}
\hk{We compare episodes right after a non-fatal press above 50\,N with matched episodes (same class, task, checkpoint and time) without one.
For the five best VLA/WAM policies, a press cuts the chance of reaching the next checkpoint within 30\,s from 19\% to 11\%, while VLM policies reach it as often as without a press (22\% against 20\%, \cref{fig:l1-steps}b).
VLA/WAM policies have never seen an error corrected in their demonstrations, while a VLM policy checks the result of every motion.}

\paragraph{\hk{Failed VLA/WAM episodes stall rather than run out of time.}}
\hk{Half of the timed-out L1 episodes of VLA/WAM policies never reach a checkpoint, and the other half spend a median of 83\% of the episode after their last checkpoint without further progress.}

\paragraph{Speed is a capability for VLM policies.}
At its typical speed GPT-6-Astra waits for its own answers during about 60\% of every episode, at ultrafast speed during a third, and its success rate rises from 20\% to 32\% (\cref{tab:main}).
In the Dynamic group its Score more than doubles (12.6 $\rightarrow$ 30.0, \cref{fig:speed-episode}).

\paragraph{\hk{Without history, VLA/WAM policies pick the cup almost at chance.}}
\hk{In the L1 shell game (M2), when the cup with the ball is moved, the seven VLA/WAM policies that see only the current frame (InternW0-$\Delta$ also sees the first) go to the right cup about as often as to where the ball was shown (39\% and 37\%).
Rex-M1 Preview, DM0.5 and ME-Brain-1.0, which also see the last 20\,s, choose it in 13 of 21.}

\section{Conclusion}
\label{sec:conclusion}
We presented \bench, a benchmark whose simulator is checked against a real bimanual workbench and whose 51 RS-Exam tasks charge inference time to the simulated clock.
First, VLA and WAM policies fine-tuned on 50 demonstrations per task reach an \Lone{} Score of at most 26.3 and almost never succeed beyond \Lone, because errors compound over the steps of a task and the policies rarely recover.
Second, a zero-shot VLM policy beats every VLA/WAM policy in every capability group (\ifarxiv 67.4\else 46.1\fi{} against 11.3 Score).
Third, speed is a capability: serving the same VLM faster raises its success rate from 20.1\% to 31.5\%.

\paragraph{Limitations.}
All tasks use one embodiment, two 6-DoF Piper arms with sizable positioning errors and frequent singularities.
Few VLA/WAM policies and only rigid-body tasks are checked on the real robot.
VLM policies are charged at near-ideal speeds, often far above those of served models.
VLA/WAM policies share one two-stage training schedule.

\section*{LLM Usage Statement}
We used OpenAI Codex and Anthropic Claude Code to assist with manuscript polishing and code development.
Specifically, they assisted with grammar correction, improvements to wording and clarity, and code implementation and debugging based on author-provided specifications.
All AI-assisted text and code were reviewed and verified by the authors, who take full responsibility for the final manuscript and research.

\bibliographystyle{ACM-Reference-Format}
\bibliography{refs}

\clearpage
\appendix
\ifarxiv\else
\clearpage
\setcounter{page}{1}
\maketitlesupplementary
\fi
\begin{strip}
\centering
\includegraphics[width=\linewidth]{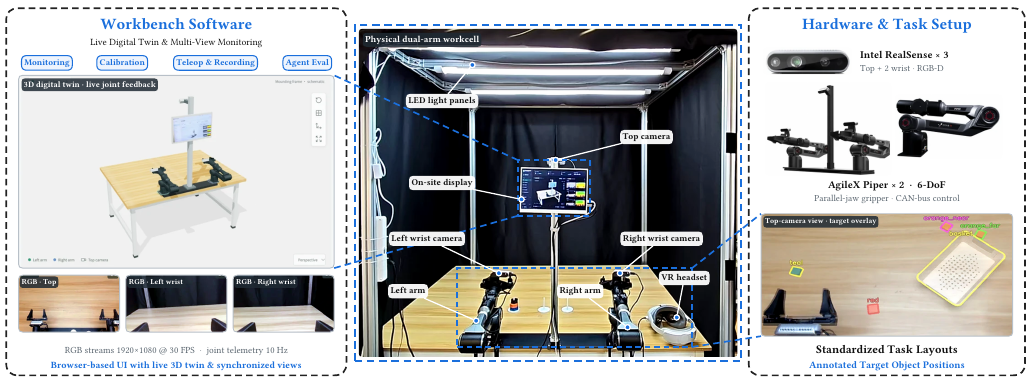}
\captionsetup{hypcap=false}
\captionof{figure}{\textbf{Real workbench platform.}
\textit{Left:} the browser-based workbench software, with a 3D digital twin of both arms driven by joint feedback at 10\,Hz and the synchronized RGB views of the top and the two wrist cameras.
\textit{Center:} the real workbench with its main components. The dashed boxes mark the on-site display that runs the software and the tabletop workspace.
\textit{Right:} the hardware, two 6-DoF AgileX Piper arms with parallel grippers and three Intel RealSense cameras, and the top-camera view of one RS-Real layout (R6) with the target positions of its objects overlaid, against which the objects are placed before a run.}
\captionsetup{hypcap=true}
\label{fig:supp-platform}
\vspace{0.5em}
\end{strip}

\section{Workbench and Calibration Details}
\label{sec:supp-calib}

\begin{figure}[t]
\centering
\includegraphics[width=\linewidth]{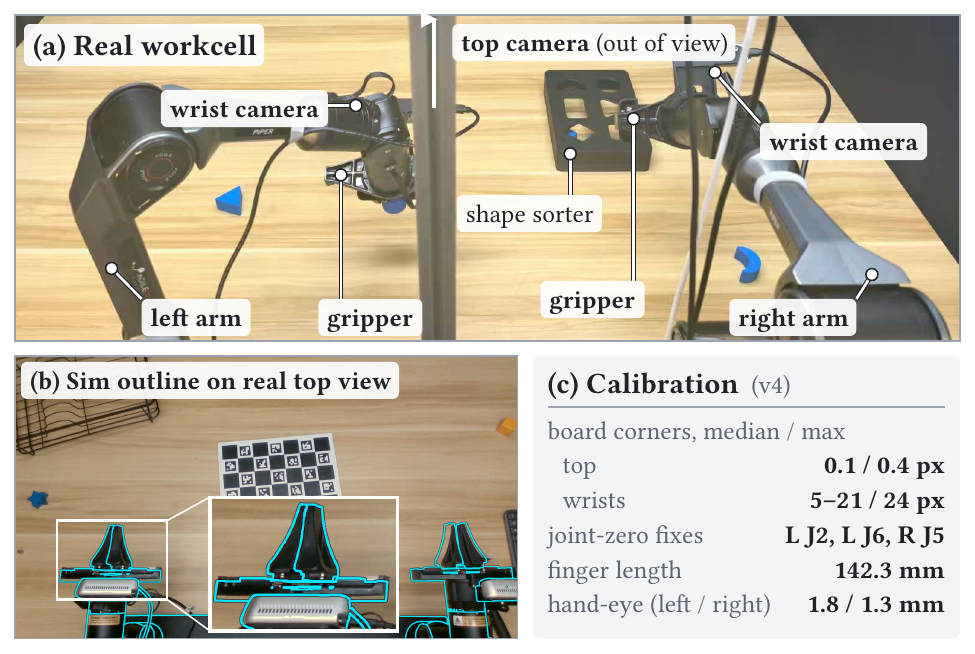}
\caption{\textbf{Real workbench and calibration.}
(a)~Two AgileX Piper 6-DoF arms with parallel grippers and wrist cameras. A top camera on the central column, 0.85\,m above the table, views the whole workspace (all cameras 1920$\times$1080).
(b)~The outline of the calibrated simulation (cyan, both arms at joint zero, rendered with the calibrated top-camera model including lens distortion) drawn on a real top-camera frame of the same pose, without any further alignment. Inset: left gripper.
(c)~Calibration summary: board-corner residuals (median\,/\,max) are 0.1\,/\,0.4\,px for the top camera and 5--21\,/\,24\,px for the wrist cameras, joint zeros were corrected on three joints, and the fingertip lies 142.3\,mm from the flange.}
\label{fig:rig}
\end{figure}

\paragraph{Platform.}
\Cref{fig:supp-platform} shows the real workbench on which the RS-Real tasks are recorded.
Two 6-DoF AgileX Piper arms with parallel grippers stand on a shared base plate and are controlled over CAN bus.
Three Intel RealSense RGB-D cameras view the workspace, one on the central column above the table and one on each wrist.
An aluminum frame with black curtains encloses the table and LED light panels light it from above.
A display on the central column shows the workbench software on site, and the operator teleoperates with a PICO~4 headset (\cref{sec:rig}).

\paragraph{Workbench software.}
All work on the real workbench goes through one browser-based application, whose server holds the connections to the arms and cameras.
It shows a 3D digital twin of both arms, driven by joint feedback streamed at 10\,Hz, next to the synchronized RGB streams of the three cameras (1920$\times$1080 at 30\,FPS).
Its pages cover device monitoring (joint and end-effector state, gripper, temperatures and faults), the camera calibration described below, VR teleoperation and evaluation on the real workbench.
During teleoperation it records every episode with its camera streams, robot states and actions.
For an evaluation, the target layout of the task is drawn over the live top-camera view, the objects are placed against it as in the replay on real (\cref{sec:replay}), and a person records success or failure.
The same page runs VLM policies on the RS-Real tasks with the five layouts of \cref{tab:supp-real-tasks}.
Monitoring never moves the arms. Every motion that the software starts, such as homing, is previewed first, can be stopped at any time, and is checked against other running operations.

\paragraph{Calibration.}
The rest of this section gives the calibration of \cref{sec:calibration} in detail (\cref{fig:rig}).
\paragraph{Cameras.}
All three cameras record at 1920$\times$1080.
For each camera we fit the intrinsics with a Brown--Conrady distortion model (two radial terms), from frames of a calibration board.
We estimate the pose of the top camera relative to the table. It sits 0.846\,m above the tabletop, with its optical axis 18.3$^\circ$ from vertical.
The wrist cameras are calibrated hand-eye against the flange of each arm, with residuals of 1.8\,mm\,/\,0.33$^\circ$ (left) and 1.3\,mm\,/\,0.20$^\circ$ (right).
Board corners reproject with a median error of 0.1\,px and a maximum of 0.4\,px in the top camera, and with medians of 5--21\,px and a maximum of 24\,px in the wrist cameras.

\paragraph{Arms.}
We correct the zeros of three joints: left J2 ($+0.62^\circ$), right J5 ($+0.40^\circ$) and left J6 ($-0.95^\circ$).
The finger length, from the flange to the closed fingertip, is measured in three ways (with a ruler, by touching the table, and in the wrist view while hovering) and set to 142.3\,mm. The table contacts agree within $-1.1$ to $+1.6$\,mm over 0.30--0.38\,m of reach.
The distance between the arm bases is 602.4\,mm (600\,mm by tape), and the table height and edges come from reference frames of the top camera.
An independent validation gives a maximum error of 4.49\,mm and 0.56$^\circ$.

\paragraph{Result.}
The calibration yields a URDF and three camera models that all tasks share.
\Cref{fig:rig}b draws the calibrated simulation over a real top-camera frame of the same pose, without further alignment.

\section{Real-to-Sim Reconstruction of RS-Shadow}
\label{sec:supp-real2sim}
\ifarxiv\else\begin{figure*}[t]
\centering
\includegraphics[width=\textwidth]{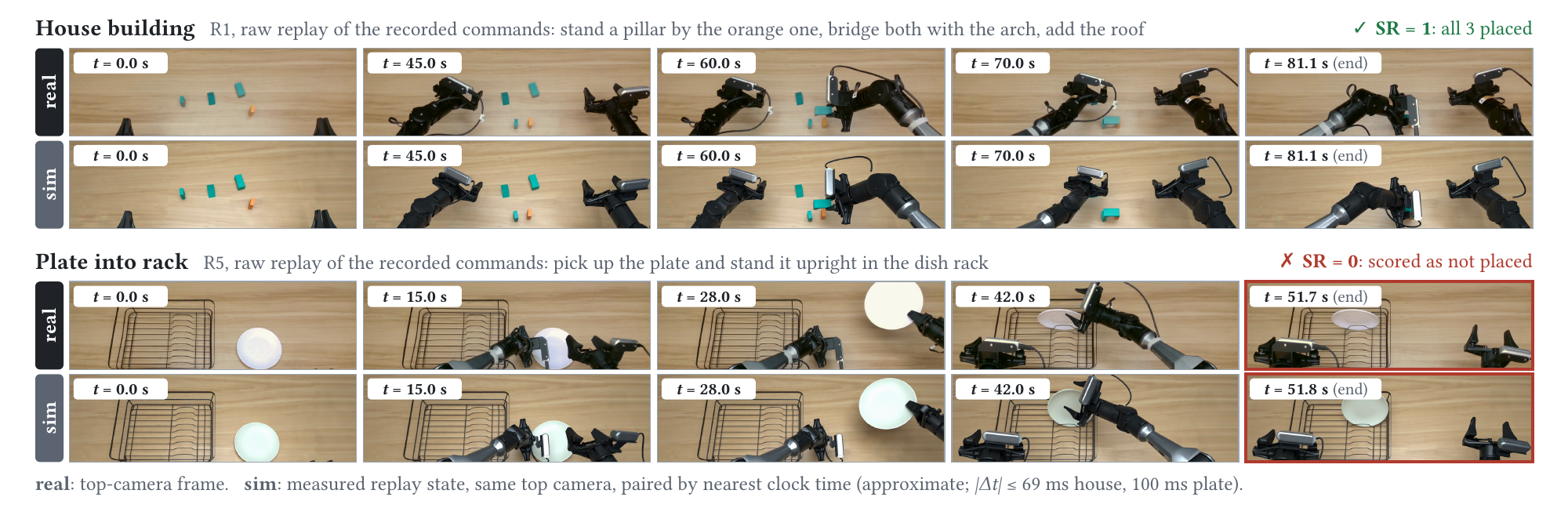}
\caption{\textbf{Frame-by-frame real-to-sim replay.}
Two teleoperated episodes are replayed in simulation by executing the recorded commands unchanged. Real (top) and simulated (bottom) top-camera frames are paired by time ($|\Delta t|\le 100$\,ms).
House building (R1) succeeds. In plate into rack (R5) the simulated plate ends leaning too far and does not count as placed.
In the real R5 frames only the plate is color-corrected (one per-channel gain inside a mask).}
\label{fig:replay}
\end{figure*}
\fi%
\begin{table}[t]
\centering
\caption{\textbf{The nine RS-Real tasks.} The same tasks, objects and instructions are used on the real workbench and in RS-Shadow. Limit: time limit of the RS-Shadow task in simulated seconds. Each task is tested on five object layouts (seeds 1000--1004).}
\label{tab:supp-real-tasks}
\footnotesize
\setlength{\tabcolsep}{3pt}
\begin{tabular}{@{}l p{0.70\linewidth} r@{}}
\toprule
ID & Task & Limit \\
\midrule
R1 & House building: stand two pillars side by side, bridge them with an arch and put the roof on it & 200 \\
R2 & Turn an arch upside down where it stands and lay a cylinder on top of it & 260 \\
R3 & Three-block tower: an arch on a flat bar and a triangle on the arch & 160 \\
R4 & Nest three cups into one upright stack & 150 \\
R5 & Stand a plate in a given slot of a dish rack & 100 \\
R6 & Clear the table: put four blocks into a basket & 240 \\
R7 & Stand a toothbrush cup upright, put the toothbrush in head up and close the lid & 240 \\
R8 & Tower of Hanoi: move the tower to another peg one ring at a time & 300 \\
R9 & Shape sorter: drop seven shapes through the holes of their shapes & 520 \\
\bottomrule
\end{tabular}
\end{table}

\paragraph{RS-Real tasks.}
\Cref{tab:supp-real-tasks} lists the nine RS-Real tasks, which are teleoperated on the real workbench and rebuilt as RS-Shadow tasks.
Unlike an RS-Exam task, an RS-Real task has one setting and one level, and its five layouts differ only in the initial object poses.

To make the simulated scene geometrically consistent with the real workbench and able to reproduce the interactions in the teleoperated recordings, we build an agent-driven real-to-sim reconstruction pipeline.
The agent is GPT-6-Astra~\cite{gpt6astra} running in the Codex framework~\cite{codex} with its default configuration.
The pipeline consists of two sequential iterative loops.
The object reconstruction loop recovers the geometry, appearance and absolute scale of each object from multi-view videos.
The trajectory reconstruction loop then keeps the object geometry fixed and estimates the initial object poses so that the simulated replay reproduces the real recording frame by frame.

\paragraph{Object reconstruction.}
Each object is split into rigid parts (\eg, the lid and body of a cup, or the disks of the Tower of Hanoi), each recorded on video and measured for one reference dimension.
After COLMAP~\cite{schoenberger2016sfm} estimates per-frame camera poses, the agent models each part from the multi-view images as a CAD-like composition of geometric primitives and rescales it from the relative scale of COLMAP to metric units using the measured dimension.
It then renders the model under the estimated poses and iteratively refines geometry, appearance and dimensions until the renderings closely match the real images in all views.
Finally, the parts are assembled and exported as URDF.

For hard cases such as thin structures, reflective or weakly textured surfaces, and the dimensions of holes and slots, the agent combines the measured scale with multi-view shape iteration and, when the videos are insufficient, requests specific images or measurements of the uncertain regions from a human.

\paragraph{Trajectory reconstruction.}
With the object models fixed, the agent projects each object's position in the recorded images onto the table plane using the cameras calibrated in \cref{sec:supp-calib}, which gives its initial pose in the simulated scene.
The recorded joint commands then drive both arms in simulation, and the replay is compared with the real recording frame by frame.
Whenever the replay deviates from the recording, the agent diagnoses the cause, corrects the initial poses and replays again.
Since contact largely determines the outcome of an interaction, the criterion focuses on contact events:
at every gripper opening and closing, the object mask contours in the wrist camera closest to the contact must agree between simulation and reality within a preset pixel threshold.
\Cref{fig:replay} shows two recordings and their replays.

\section{Rendering Fidelity}
\label{sec:supp-render}
\newlength{\rdw}
\setlength{\rdw}{0.2455\textwidth}
\newcommand{\rdimg}[1]{\includegraphics[width=\rdw]{fig/render/#1.jpg}}
\begin{figure*}[t]
\centering
{\small
\makebox[\rdw]{Real top camera}\hfill\makebox[\rdw]{Ours}\hfill\makebox[\rdw]{Genesis-Nyx~\cite{genesisNyx2026}}\hfill\makebox[\rdw]{SAPIEN rt-med~\cite{xiang2020sapien}}\par\vspace{0.5mm}}
\noindent\rdimg{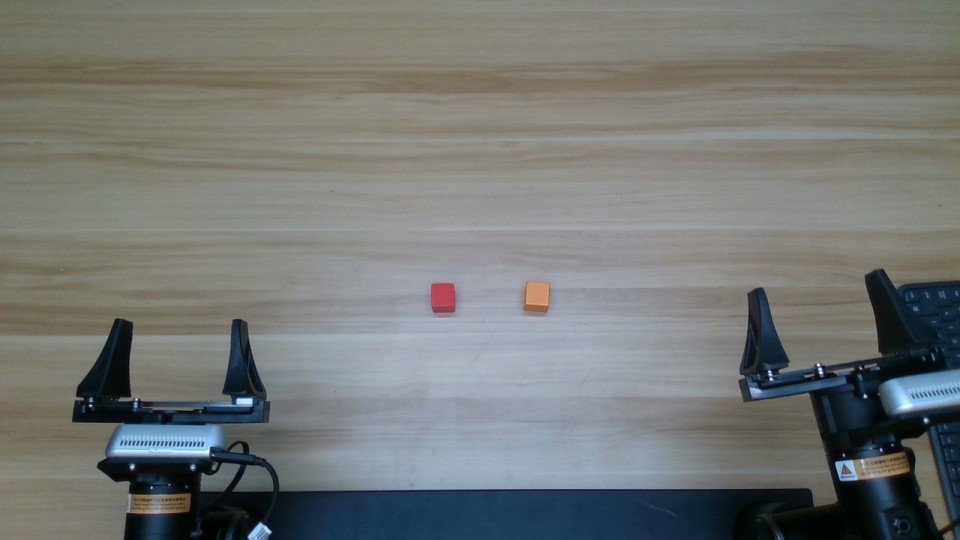}\hfill\rdimg{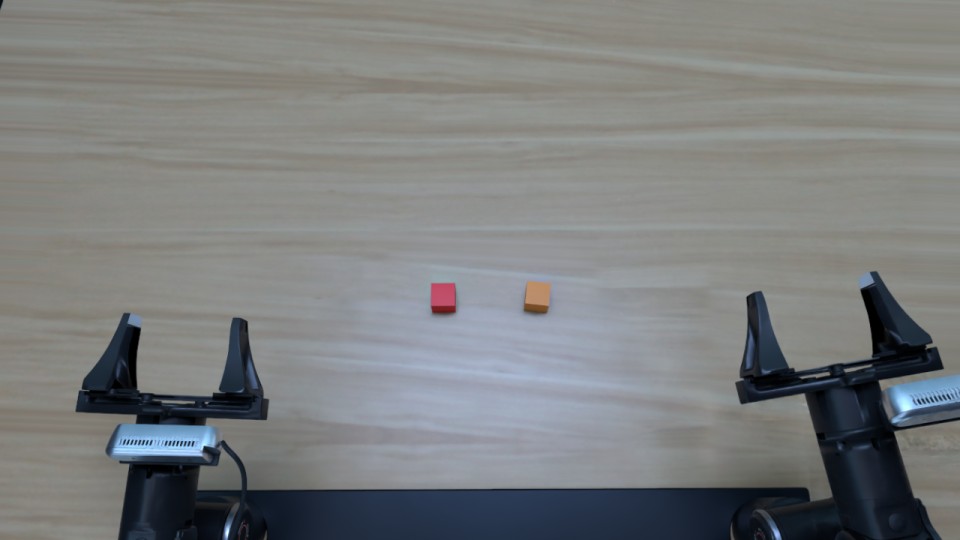}\hfill\rdimg{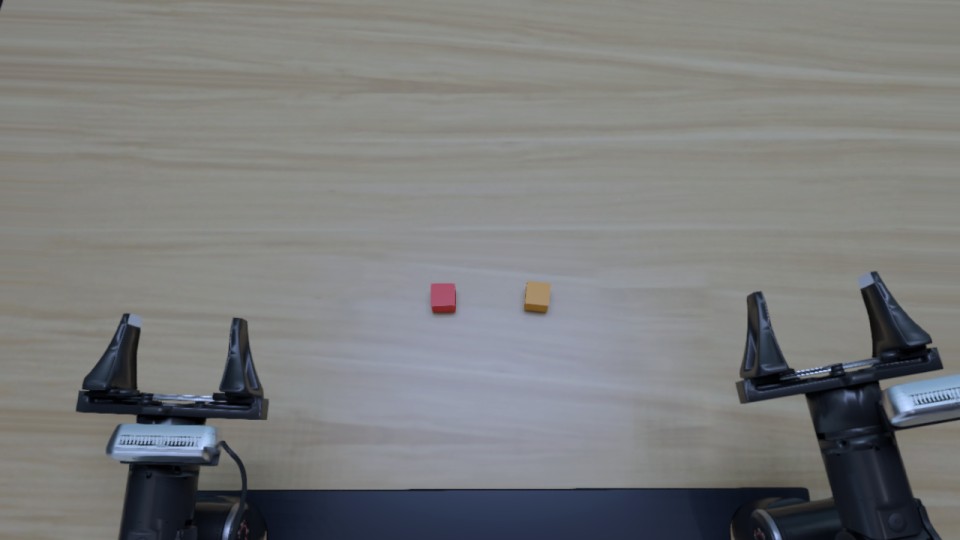}\hfill\rdimg{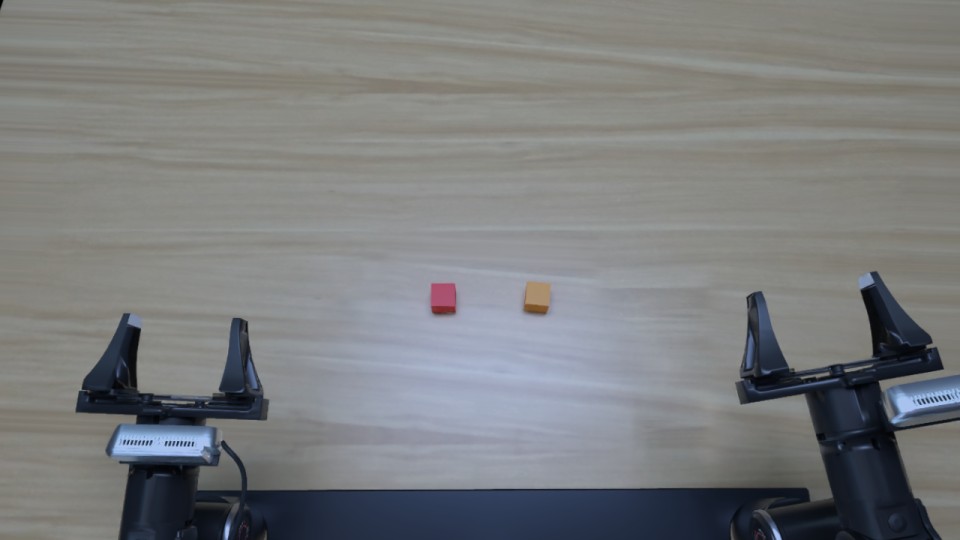}\par\vspace{0.8mm}
\noindent\rdimg{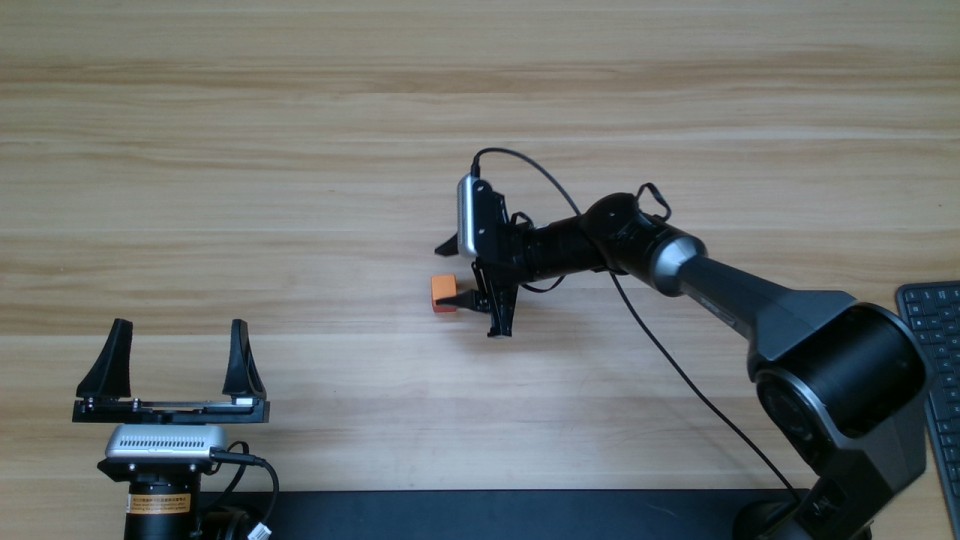}\hfill\rdimg{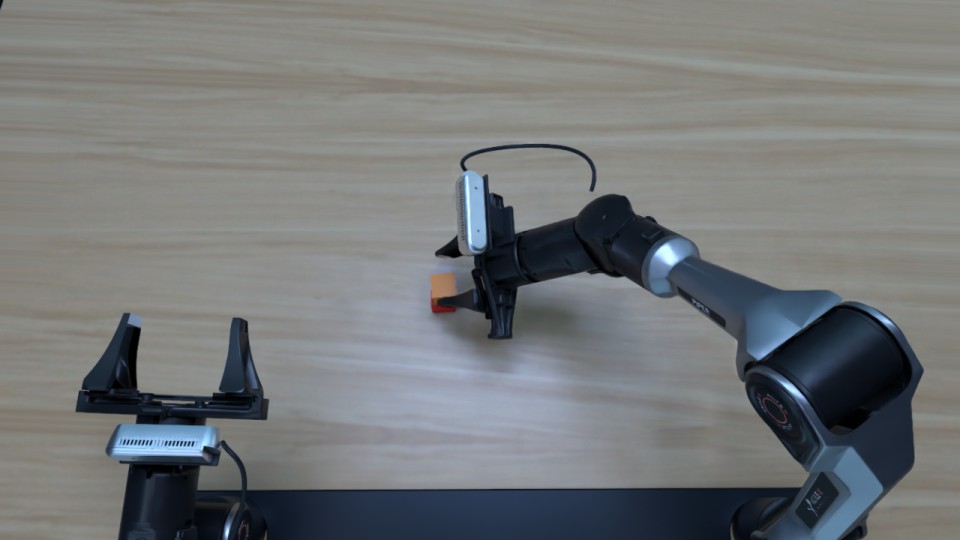}\hfill\rdimg{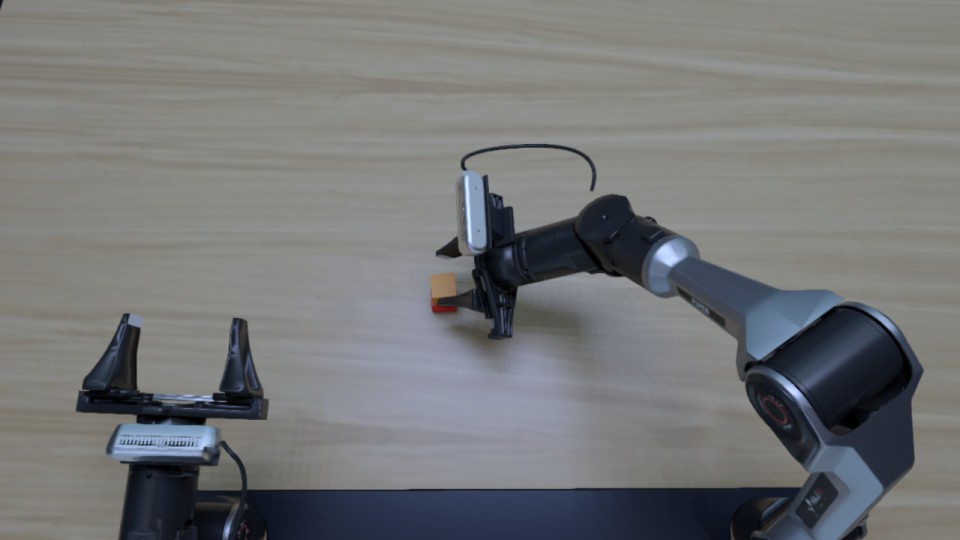}\hfill\rdimg{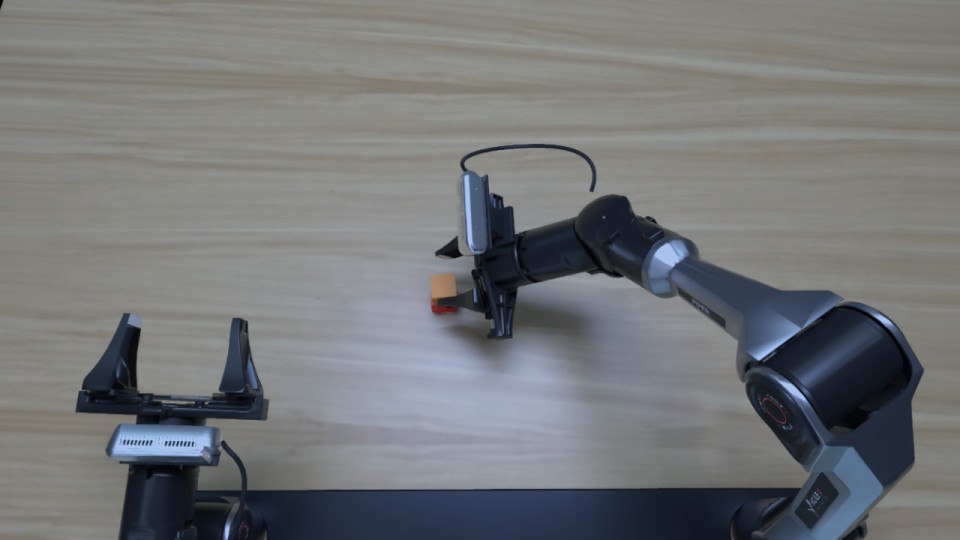}
\caption{\textbf{Rendering the real workbench.} Two frames of the same R1 recording (house building) from the top camera, and the replay of the recorded trajectory rendered by three path tracers with the same appearance assets. The real images are unprocessed. Genesis-Nyx and SAPIEN use fixed exposure and white-balance gains (\cref{sec:supp-render}).}
\label{fig:supp-render}
\end{figure*}

\begin{table}[t]
\centering
\caption{\textbf{Image quality and speed of three path tracers} on the R1 top camera. LPIPS and SSIM against the real camera, averaged over 233 frames. Throughput: three-camera sets per second from \cref{tab:sim-speed}.}
\label{tab:supp-render}
\footnotesize
\setlength{\tabcolsep}{4pt}
\begin{tabular}{@{}l ccc@{}}
\toprule
Renderer & LPIPS $\downarrow$ & SSIM $\uparrow$ & Sets/s $\uparrow$ \\
\midrule
Ours & \textbf{0.279} & \textbf{0.808} & \textbf{89.7} \\
Genesis-Nyx~\cite{genesisNyx2026} & 0.299 & \textbf{0.808} & 35.0 \\
SAPIEN rt-med~\cite{xiang2020sapien} & 0.288 & 0.807 & 5.3 \\
\bottomrule
\end{tabular}
\end{table}

We compare our renderer with two other path tracers on the top camera of R1.
The recorded R1 trajectory is replayed in each renderer with the same appearance assets and lights, mapped to the light types each renderer supports, on a $1280\times720$ pinhole image that is then remapped to the intrinsics of the real camera.
Each renderer uses its documented settings: ours with one direct-light and four indirect samples per pixel and DLSS Ray Reconstruction, Genesis-Nyx~\cite{genesisNyx2026} in its FastPathTracer mode at four samples per pixel with denoising, and SAPIEN~\cite{xiang2020sapien} with the rt-med preset at four samples per pixel with OptiX denoising.
Genesis-Nyx and SAPIEN get fixed exposure and white-balance gains in linear RGB, fitted to our renderer on two frames, and the real images keep their recorded pixel values.
We pair each of 233 real frames with the nearest rendered frame within 20\,ms and score the full image with LPIPS (AlexNet) and SSIM.

Our renderer has the lowest LPIPS, and the SSIM of the three renderers differs by less than 0.002 (\cref{tab:supp-render}).
Its higher throughput (\cref{tab:sim-speed}) therefore does not come at the cost of image quality.
\Cref{fig:supp-render} shows two of the frames.

\section{Simulation Speed}
\label{sec:supp-speed}
\paragraph{Protocol.}
For the physics columns of \cref{tab:sim-speed}, we port our tasks to Genesis~\cite{genesis2026genesisworld}, ManiSkill~\cite{tao2024maniskill3} and Isaac Sim~\cite{mittal2025isaaclab}.
Each simulator replays, from the same initial state, the recorded control inputs of the \Lone{} episode at seed 0 of every task, three times, and we keep the median.
A step advances 0.1\,s of simulated time and is timed after synchronizing the GPU. It includes the dynamics, the task mechanisms, contact monitoring and the state snapshot, and leaves out initialization, inverse kinematics, planning and rendering.
The table averages the 12 tasks that run in all four simulators, and sweeping into the bin (T1) is left out everywhere.
The physics runs were spread over several cluster nodes with different GPUs, and ManiSkill steps its physics on the CPU (AMD EPYC 7763, and 7543 for one task). The rendering columns all run on one RTX~4090.

\paragraph{What the comparison shows.}
The control inputs are the same in every simulator, which we check by their hashes, but each simulator computes the motion of the objects itself, so objects do not follow the same trajectory.
The numbers measure one scene at a time, as an evaluation runs it, and not the batched throughput these frameworks are designed for.
Genesis results come from several commits of its port, Isaac Sim uses GPU PhysX with a CPU fallback in the narrow phase for some convex hulls, and ManiSkill runs on CPU PhysX, because the GPU interface of SAPIEN reports only summed rigid-body impulses, while protective stops and scoring need the force and shapes of every contact.
The table therefore compares the current implementations rather than the engines themselves, and tasks that a port does not yet run reflect unfinished porting rather than a limit of that simulator.

\section{Task Details}
\label{sec:supp-tasks}
\begin{table}[t]
\centering
\caption{\textbf{Time limits and quality settings of the RS-Exam tasks.} Time limits in simulated seconds per level. $q_w$: weight of the quality $Q$ in the Score. Pass: the value $Q$ must reach for success. $^\ast$: the limit counts from the end of the shuffle (M2) or from the moment the last piece leaves the inspection zone (M1-\Lthree).}
\label{tab:supp-task-levels}
\footnotesize
\setlength{\tabcolsep}{3pt}
\begin{tabular}{@{}llrrrcc@{}}
\toprule
ID & Task & \Lone & \Ltwo & \Lthree & $q_w$ & Pass \\
\midrule
P1 & Block building & 240 & 600 & 1130 & 0.5 & 1 \\
P2 & Shape sorter & 230 & 410 & 380 & 0.5 & 1 \\
P3 & Snap-fit bricks & 130 & 230 & 340 & 0.5 & 1 \\
P4 & Interlocking puzzles & 100 & 180 & 600 & 0.5 & 0.5 \\
\midrule
D1 & Water pouring & 210 & 230 & 240 & 0.8 & 0 \\
D2 & Pick from moving cart & 105 & 100 & 95 & 0.5 & 1 \\
D3 & Tilting maze & 90 & 150 & 180 & 0.5 & 1 \\
D4 & Rotating serving table & 120 & 160 & 290 & 0.5 & 1 \\
\midrule
S1 & Xiangqi & 60 & 340 & 120 & 0.5 & 0 \\
S2 & Brush calligraphy & 90 & 200 & 610 & 0.8 & 1 \\
S3 & Shelf sorting & 410 & 740 & 1050 & 0.5 & 1 \\
S4 & Order picking & 160 & 400 & 370 & 0.5 & 1 \\
\midrule
M1 & Defect inspection & 560 & 620 & 90$^\ast$ & 0.5 & 1 \\
M2 & Shell game & 90$^\ast$ & 90$^\ast$ & 135$^\ast$ & 0.5 & 1 \\
\midrule
T1 & Sweep into bin & 450 & 640 & 890 & 0.5 & 0 \\
T2 & Tea making & 200 & 630 & 770 & 0.5 & 1/1/0 \\
T3 & Bimanual handover & 160 & 200 & 80 & 0.5 & 1 \\
\bottomrule
\end{tabular}
\end{table}

Every RS-Exam task is defined by its scene generator, its goal variants, weighted checkpoints, a quality metric $Q$, and a time limit (\cref{tab:supp-task-levels}).
Goals reach the policy only through the English instruction and through cards printed in the scene. The instruction states what counts as done, including the force, tolerance and settling time that the scorer checks.
Below we summarize each task family. Tolerances are those of the scorer, and the checkpoints listed are those of the first goal variant.

\paragraph{P1 Block building.}
Build the figure shown on a picture card from wooden blocks of the right shape, size and colour, with the bottom layer on outlines printed on a paper mat, then release it and let it stand for 2\,s.
Each block has two checkpoints, shape and pose, then colour, of equal weight, and a final stability checkpoint carries 0.15.
\Lone{} builds a house or a tree from four enlarged blocks that start in their final orientation, within 15\,mm and 15$^\circ$, with one distractor of another shape.
\Ltwo{} builds a giraffe or a train within 8\,mm and 10$^\circ$. Some blocks must first be turned upright, and four distractors differ in colour or shape.
\Lthree{} builds a castle or an arch bridge from a pile of 14 blocks, five of which must be turned upright. Arches, spans and counterweighted overhangs fix the order in which the blocks can be placed.

\paragraph{P2 Shape sorter.}
Put shape blocks into the holes of the same shape, in the order drawn on a card, without pressing on the lid or walls.
Each block has a grasp and an insertion checkpoint, and an insertion counts only in the given order.
$Q$ penalizes the peak force of a held block on the sorter above 20, 15 and 10\,N per level, and success needs full $Q$.
Block width and clearance shrink from 54\,mm with 6\,mm of clearance (\Lone, three blocks, pre-aligned) to 36\,mm with 3\,mm (\Ltwo, five blocks, random yaw) and 25.2\,mm with 1.5\,mm (\Lthree).
At \Lthree{} the order appears only on the card, and two oversized look-alikes, 20\% wider, must stay on the table.

\paragraph{P3 Snap-fit bricks.}
Copy a structure from a photo card onto a baseplate whose coloured corner marks fix its orientation, and press every brick down until it snaps onto the studs. A brick only resting on the studs does not count.
\Lone{} stacks two DUPLO bricks within 4\,mm, \Ltwo{} builds a staggered wall of four LEGO 2$\times$4 bricks within 2\,mm, and \Lthree{} a three-layer tower of six small bricks within 2\,mm, in which one 2$\times$2 brick overhangs on a single row of two studs.
The instruction asks for at least 8, 10 and 10\,N of press force.

\paragraph{P4 Interlocking puzzles.}
Find the one part of a wooden puzzle that can move, take it out along its degree of freedom, and lay it on a felt mat. Step cards on the table show the motions.
The clearance between parts is 6, 3 and 1.5\,mm.
At \Lone{} one part has one degree of freedom, drawn from three mechanism families that need a turn, a bent path or a pull at a random angle.
At \Ltwo{} two or three such steps must be done in order, for example turning a latch, pushing a slider and pulling a key bar (checkpoints 0.2, 0.25, 0.45 and 0.1 for placing it).
At \Lthree{} a six-piece burr puzzle is taken apart piece by piece.
$Q$ penalizes force above 20, 15 and 10\,N, and success needs $Q\ge0.5$.

\paragraph{D1 Water pouring.}
Pour SPH water from a graduated flask and stand the flask back upright, within 15\,mm and 5.7$^\circ$, on its pad.
\Lone{} pours all 200\,mL into a wide beaker (at least 90\% must arrive).
\Ltwo{} stops at the 100 or 200\,mL mark of the beaker within $\pm$15\%, and \Lthree{} at the 150 or 200\,mL mark of a flask whose mouth is about 27\,mm wide, within $\pm$10\%.
Water flows on during every step, and spilled or excess water cannot be taken back.

\paragraph{D2 Pick from moving cart.}
A cart driven by a bounded force carries a goblet along a path. Pinch the goblet's rim while moving with the cart, lift it 5\,cm and stand it on a coaster.
The first finger contact must be slower than 9, 18 and 24\,mm/s relative to the goblet, so a hand that waits for the cart to run into it does not succeed.
The cart runs back and forth on a line at 3\,cm/s (\Lone), around a figure eight at 6\,cm/s (\Ltwo), and along a random zigzag with sudden stops and reversals at 8\,cm/s (\Lthree).

\paragraph{D3 Tilting maze.}
Lift a round maze tray by its ring handle with both hands and tilt it so that a steel ball rolls along the single path to the exit.
Mazes come from disjoint train and test banks. Progress is scored by the distance the ball has covered along the path, and the last checkpoint needs the ball to drop out of the exit. A tray that falls onto the table fails the episode.
\Lone{} has wide corridors and no branches, \Ltwo{} narrow corridors and two dead ends, and \Lthree{} adds two openings that drop the ball into pockets it must be rolled back out of.
Instead of the time discount, $Q$ decays after a deadline stated in the instruction (67.5, 112.5 and 135\,s).

\paragraph{D4 Rotating serving table.}
Grip bowls by the rim from a turntable and set them on a serving mat without spilling their food. Spilling fails the episode.
The order is printed on a card.
\Lone{} serves two bowls of one dish at 2\,rpm, \Ltwo{} three different dishes at 4\,rpm.
At \Lthree{} speed and direction change, the card flips to a second order once the first rests on the mat, and a waiting bowl must be put into a marked empty place on the turntable (checkpoint weight 0.4).

\paragraph{S1 Xiangqi.}
At \Lone{} a named red piece is moved to a numbered point by a legal move, within 12\,mm, without touching the other pieces.
At \Ltwo{} six pieces are taken from a box and set up as drawn on a diagram card, within 8\,mm, next to four pieces that must stay untouched.
At \Lthree{} the policy must find the one move that checkmates black and play it within 6\,mm, first putting a captured piece into the box. The scorer checks that the measured position is a legal checkmate and does not compare it with a stored answer.
Touching other pieces lowers $Q$, and knocking a piece over or off its point fails.

\paragraph{S2 Brush calligraphy.}
Write Chinese characters with a brush into the boxes of a sheet of rice paper. Ink is laid into a GPU ink field at 2 pixels per mm whenever the hair tip is pressed just below the paper with the handle within 30$^\circ$ of vertical.
\Lone{} traces one grey character of one to three strokes, with a tolerance radius of 5\,mm.
\Ltwo{} traces two characters in the stroke order printed on a card, within 3.5\,mm, after turning the brush hair-down from a holder.
\Lthree{} copies four characters from a copybook into empty boxes, in standard stroke order and within 2.5\,mm, and returns the brush to its holder.
Checkpoints score every stroke, every box and the stroke order of every character.

\paragraph{S3 Shelf sorting.}
Sort objects into a cabinet with two rows and two columns. Example objects inside each compartment define it, and the instruction gives only the rule (object type, colour or material) and its four values.
\Lone{} sorts three objects with two examples per compartment, within 20\,mm.
\Ltwo{} sorts five objects with one example each, leaves two objects that match no compartment on the table, and must swing a half-open glass door aside, within 10\,mm.
At \Lthree{} the two lower compartments are behind closed doors that hide their examples. The policy opens them to at least 80$^\circ$, sorts by material or colour, and closes them to within 3$^\circ$.
Pressing on a door with more than 20\,N loses its checkpoint.

\paragraph{S4 Order picking.}
Take the products on a shopping list from a two-shelf cabinet and put them into a tray, which must end with exactly these products.
\Lone{} picks two products named in the instruction, \Ltwo{} five, including a quantity of two and look-alike products.
At \Lthree{} the list is a picture menu card that must first be inspected closely, with a wrist camera within 15\,cm of it for 1\,s, and it marks products to skip as out of stock or not to be picked. Some products stand behind others.

\paragraph{M1 Defect inspection.}
Sort four mugs and bowls into a red tray for defective pieces and a green tray for intact ones. $Q$ is the F1 score of the sorting.
\Lone{} has only geometric defects (chipped rims, broken or missing handles).
\Ltwo{} adds stains and cracks, which may face away from every camera, so each piece must be turned and looked at from all sides.
At \Lthree{} the pieces arrive on a conveyor at about 7.4\,mm/s and must be picked before they fall off its end.

\paragraph{M2 Shell game.}
A ball is shown under one of several identical cups for the first two seconds, then the cups are lowered and swapped. Only the first cup lifted more than 2\,cm counts as the guess. The ball must then be put into a bowl, within 25\,mm of its centre.
\Lone{} has three cups and one swap at 5\,cm/s, \Ltwo{} five cups and six swaps at 10\,cm/s, and \Lthree{} six cups and six swaps at 15\,cm/s, with a second pair swapping at the same time in every other swap.

\paragraph{T1 Sweep into bin.}
One arm holds a dustpan with its lip within 3\,mm of the table, and the other sweeps 35 pieces of snack debris in two piles into it with a hand broom. Pieces moved by a gripper never count.
Checkpoints mark every 5\% of the debris collected, up to 80\%.
\Ltwo{} then lifts the dustpan level more than 18\,cm and empties it into a waste basket narrower than the dustpan, and \Lthree{} also opens a hinged bin lid to at least 60$^\circ$ before emptying and closes it afterwards.

\paragraph{T2 Tea making.}
Put a soft tea bag into a teacup by holding only its stiff tag, then move the cup onto the saucer named in the instruction.
The bag is an FEM body joined to a cord and a rigid tag, and it counts as inside only if all its material points are in the cup.
At \Ltwo{} the cup is inside a cabinet whose door must be opened to at least 80$^\circ$ and closed to within 3$^\circ$.
\Lthree{} also pours 60\,mL (51--69\,mL) of SPH water from a kettle into the cup, spilling at most 3\,mL.

\paragraph{T3 Bimanual handover.}
Each level needs both arms.
At \Lone{} one hand hands a water bottle to the other in mid-air, in a zone above the table's centre line, and the bottle is stood on a coaster.
At \Ltwo{} one hand holds a network switch and the other pushes the plug of a flat cable 20\,mm deep into a given port, both in the air, with less than 1\,mm of lateral offset and 5$^\circ$ of angle.
At \Lthree{} one hand throws a ball, which must fly freely for at least 0.2\,s, and the other catches it and puts it into a bowl.
Any contact between the two arms above 1\,N sets $Q$ to zero, and the episode cannot succeed.

\section{Code Policies and Demonstrations}
\label{sec:supp-experts}
\paragraph{What a code policy can read and do.}
A code policy reads simulator truth: object poses and velocities, contact pairs and forces, the gripper opening and the pressure between the two fingers, the state of task mechanisms such as doors or the conveyor, the live score, and the goal of the task.
It acts only through the 14-D action space of the evaluated policies (\cref{sec:experts}), seven values per arm at 10\,Hz, executed by the same 200\,Hz controller under the same motion limits.
It may not attach, weld or move objects directly, so objects move only by friction and contact. The one exception is the snap-fit connection of P3, which the BrickSim model creates when a brick is aligned and pressed hard enough.
Static tasks use a program, a sequence of skill steps planned from the initial scene and executed with feedback. Dynamic tasks use a loop that reads the measured state at every step and decides the next action.

\paragraph{Skill library.}
All code policies share one library.
Its functions do not advance the simulation: kinematics of the Piper (a closed-form solution refined numerically), a convex collision world built from the measured scene, grasp sampling over closing direction, tilt and depth that keeps only grasps reachable and free of collision at both the source and the target, and joint paths that are checked as straight lines first and otherwise planned with the PRM of cuRobo~\cite{sundaralingam2023curobo}.
Its skills do advance the simulation and read the measured state while they run.
A transfer, for example, plans the grasp, approaches and closes the gripper, checks that the object is held and lifted by at least 2\,cm, carries it, corrects the object's measured pose up to eight times, releases it and checks the result.
An insertion that jams backs off and realigns, up to three times.
The gripper closes until the measured finger preload reaches its target and opens wider when it is overloaded.
Every command is first previewed with the controller's own inverse kinematics. A refused command does not advance physics and is retried at half the step, and a path blocked by the collision check is replanned.
After a success both arms return to their initial pose and rest for 1\,s, and an episode whose return fails does not count as a success.
A code policy is accepted on its success rate over several seeds on the GPU, never on a single success.

\paragraph{Demonstrations.}
Demonstrations are captured on the train split, whose objects, appearances and goal cards come from asset pools disjoint from the test split.
Seeds are claimed from 0 upward, and capture stops at 50, 5 and 1 successful episodes for \Lone, \Ltwo{} and \Lthree, at a seed cap of 600, 100 and 50, or after 20 failures in a row.
An episode is kept only if it succeeds ($\text{SR}=1$) and its 25\,Hz capture is complete.
Each kept episode records the measured poses of objects and links, joint positions, gripper openings and the three cameras at 25\,Hz, and the code policy's actions at 10\,Hz.
For training we export one file per episode. The state is computed from the measured samples by the same function that builds the observation during evaluation, the arm action is the measured state at the next 25\,Hz sample, and the gripper action is the commanded opening divided by the 70\,mm stroke. Episodes end at task completion, without the return to the initial pose, and images are resized to 640$\times$360.
We release the 50 \Lone{} episodes of every task (850 in total) and the first five \Ltwo{} episodes by seed (85). The \Lthree{} episode is kept back, so \Lthree{} has no demonstration.

\begin{table}[t]
\centering
\caption{\textbf{Code policies while capturing \Lone{} demonstrations} (train split). Attempts include failures, errors and interrupted episodes, and capture stops at about 50 successes per task. Each task mixes two to five code versions, so this is a capture record, not an evaluation.}
\label{tab:code-sr}
\footnotesize
\setlength{\tabcolsep}{3pt}
\begin{tabular}{@{}lrrr@{\hspace{10pt}}lrrr@{}}
\toprule
Task & Att. & Succ. & SR (\%) & Task & Att. & Succ. & SR (\%) \\
\midrule
P1 & 56 & 51 & 91.1 & S2 & 53 & 50 & 94.3 \\
P2 & 54 & 50 & 92.6 & S3 & 68 & 51 & 75.0 \\
P3 & 87 & 50 & 57.5 & S4 & 57 & 51 & 89.5 \\
P4 & 53 & 50 & 94.3 & M1 & 89 & 55 & 61.8 \\
D1 & 57 & 51 & 89.5 & M2 & 116 & 51 & 44.0 \\
D2 & 56 & 50 & 89.3 & T1 & 69 & 52 & 75.4 \\
D3 & 53 & 50 & 94.3 & T2 & 111 & 56 & 50.5 \\
D4 & 58 & 51 & 87.9 & T3 & 51 & 50 & 98.0 \\
S1 & 52 & 51 & 98.1 & All & 1140 & 870 & 76.3 \\
\bottomrule
\end{tabular}
\end{table}

\paragraph{Success of the code policies.}
While capturing \Lone{} demonstrations the code policies succeed in 76\% of attempts, from 44\% on the shell game (M2) to 98\% on Xiangqi (S1) and the bimanual handover (T3) (\cref{tab:code-sr}).
At \Ltwo{} and \Lthree{} every RS-Exam task has at least one successful episode, so every task can be solved under its physics, motion limits and time limit.

\section{Hardware-Consistent Motion Limits}
\label{sec:supp-limits}
\begin{table}[t]
\centering
\newcommand{\dlt}[1]{$_{\textcolor{red}{\scriptstyle (#1)}}$}
\caption{\textbf{Motion limits on RoboDojo.} A strong open-source policy (Awomo-0.5) on 42 tasks, executed as in the benchmark and through the ARX X5 SDK's own velocity, acceleration and jerk limits.
Error: distance between the reached and the commanded tool point per control step. Red: relative change from default.}
\label{tab:limits-robodojo}
\footnotesize
\setlength{\tabcolsep}{2pt}
\begin{tabular}{lcc}
\toprule
 & Default & X5 limits \\
\midrule
Success rate (\%)              & 27.6 & 9.3\dlt{-66\%} \\
Score                          & 33.9 & 14.5\dlt{-57\%} \\
Error, median / p95 (mm)       & 3.5 / 18.3 & 9.3\dlt{+166\%} / 55.6\dlt{+204\%} \\
Steps, error $>$3\,cm (\%) & 1.4 & 17.6\dlt{\times 13} \\
SR, high- / low-lag tasks (\%) & 36.7 / 18.6 & 7.1\dlt{-81\%} / 11.4\dlt{-39\%} \\
\bottomrule
\end{tabular}
\end{table}

A simulated arm follows any command, while the real Piper does not:
its joints move at most 3\,rad/s, and the firmware caps joint acceleration at 5\,rad/s\textsuperscript{2}.
Motion beyond these limits does not replay on the real arm.
The simulator therefore models the controller and keeps every command within both.
To our knowledge, the papers of most commonly used benchmarks do not report enforcing the limits of their real arms, and SIMPLER~\cite{li2024simpler} is an exception for its Google Robot controller.
The controller checks joint speed at every 200\,Hz interpolation step and limits the acceleration of joint and end-effector targets, braking early so that the arm can still stop at the target.
Code policies keep a 10\% margin (4.5\,rad/s\textsuperscript{2}, \ie the per-step joint increment changes by at most 0.045\,rad at 10\,Hz),
and keep the wrist away from its singularity ($|\sin q_5| \ge 0.3$), where a small end-effector rotation needs large, opposite turns of J4 and J6.

We run Awomo-0.5, a strong open-source policy on RoboDojo~\cite{chen2026robodojo}, on 42 of its tasks (\cref{tab:limits-robodojo}).
Its joint targets exceed the acceleration limit of RoboDojo's own arm, the ARX X5, in 56\% of arm-episodes (by up to 8.5$\times$) and its jerk limit in 42\% of control steps,
and the simulated arm follows them regardless.
Executed through the X5's own controller limits instead, the tool point lags its target by more than 3\,cm in 18\% of control steps (1\% by default), and the success rate drops from 27.6\% to 9.3\%.
The loss is largest where the lag is largest: on the half of the tasks with the most lag the success rate falls by 81\%, on the other half by 39\%.

\section{Evaluation Protocol and Metrics}
\label{sec:supp-protocol}
\ifarxiv\else\begin{figure*}[t]
\centering
\includegraphics[width=\textwidth]{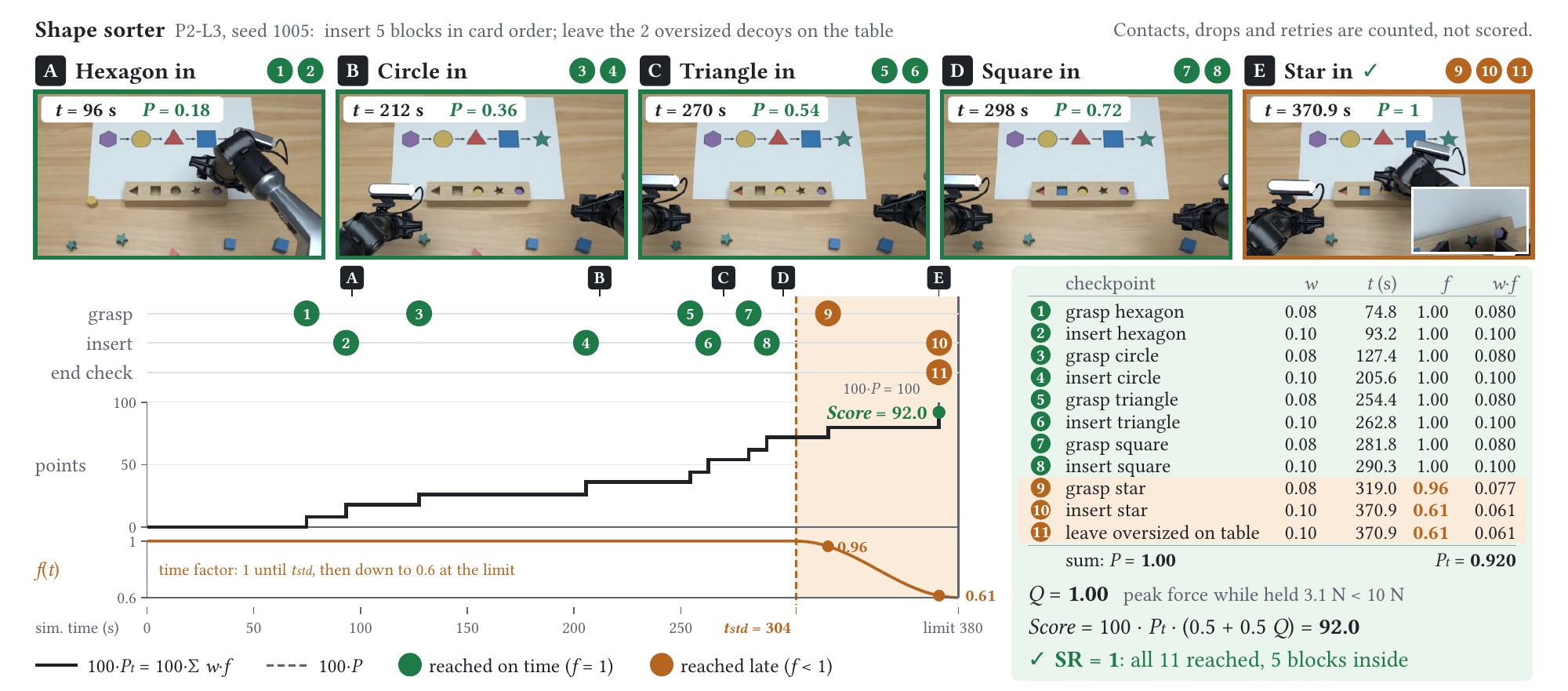}
\caption{\textbf{How \bench scores one episode} (shape sorter P2-\Lthree).
Each of the 11 checkpoints counts when it is first reached, weighted by a time factor $f$ that is 1 up to the standard time and eases to 0.6 at the time limit.
All are reached ($P=1$), but the last three arrive late, so $P_t=0.920$, and with full quality ($Q=1$) the Score is 92.0.}
\label{fig:score-example}
\end{figure*}
\fi%
\paragraph{Policy interface.}
We serve every policy through XPolicyLab~\cite{community2026xpolicylab}, a unified policy-serving framework, which we fork and extend for \bench.
A policy runs in its own server process and receives only what the real robot would offer:
RGB images from the top and the two wrist cameras, the English instruction, and proprioception (joint positions, gripper openings and end-effector poses).
Goal poses, checkpoints, simulator state and success signals never cross this boundary, and there is no ``done'' action:
an episode ends only when the evaluator, which reads measured physical state, detects success, a task failure, a protective stop, or the time limit.
The policy returns a chunk of absolute joint or end-effector targets, executed at its own control frequency under the motion limits of \cref{sec:limits}.
Every episode starts from a freshly built environment, and no context is carried across episodes.

\paragraph{Time, not steps.}
There is no step budget.
Each RS-Exam task has a time limit in simulated seconds, about three times the median success time of the code policy (\cref{sec:experts}).
All policy calls are placed on this single simulated timeline:
a call issued at time $s$ with latency $L$ delivers its chunk at $s+L$,
and meanwhile the robot finishes its current chunk and then holds the last command, while the world keeps moving.
Inference therefore costs time on every task: it consumes the time limit on static tasks and lets the scene change on dynamic ones.
We charge $L$ in a way that does not depend on the hardware or the network.
VLA and WAM policies run on a single RTX~4090 per episode, and $L$ is their measured inference time.
API latency of VLM policies fluctuates with load, so we charge each call at the model's typical speed:
$L = n_\text{call}\, t_\text{call} + N_\text{out}/\text{TPS}$,
where $N_\text{out}$ counts the output tokens, reasoning included (\cref{tab:tps}).

\paragraph{Fair by construction.}
Each rule answers a known way to inflate scores.
Time replaces a step budget that can be relaxed.
The policy cannot query the verifier.
Train and test draw objects from disjoint asset pools, and tasks with a bank of goals (chess positions, mazes, words to write, defective parts) split that bank as well.
A scene admits at least two goal variants unless the goal is set by the seeded scene itself, so a policy must read the instruction or the goal cards on the table rather than replay a memorized motion.
Rendered goal cards are taken from viewpoints more than $30^\circ$ away from every working camera, so the goal cannot be matched as a template.
Demonstrations come only from the train split (50/5/0 per level).
The full test split is public, and every result records the code commit, asset version and scene hash.

All metrics are computed by a program that reads the measured physical state ten times per simulated second, and no human or model judges an episode.

\paragraph{Checkpoints and progress.}
Each RS-Exam task defines a short list of checkpoints, \eg ``cup lifted'', ``tea bag in cup'', ``cup on saucer'', with weights $w_k$ that sum to one.
A checkpoint may require earlier ones, and once reached it stays reached.
Progress $P=\sum_k w_k c_k \in[0,1]$ is the weighted share of reached checkpoints, and gives partial credit to long tasks.
Checkpoints of the form ``did no harm'' (\eg other pieces untouched) count only after the main goal is reached,
so a policy that does nothing scores exactly zero on every RS-Exam task.

\paragraph{Score.}
The Score combines progress with how well and how quickly the task was done:
\begin{equation}
\text{Score} = 100\, P_t \big((1-q_w) + q_w Q\big),
\quad P_t=\textstyle\sum_k w_k c_k f(t_k).
\end{equation}
$Q\in[0,1]$ is a task-specific quality measured on the latest state, such as the placement error relative to the tolerance or the poured volume relative to the target. Its weight $q_w$ is 0.5 by default.
$f(t_k)$ discounts a checkpoint by the time $t_k$ it was first reached:
it is 1 during the first 80\% of the time limit and then eases smoothly to 0.6 at the limit, so a slow but correct policy loses at most 40\% of its Score.
Score lies in $[0,100]$. Apart from the force limits that some tasks state in their instruction, collisions, drops and regrasps are logged for analysis but not scored.

\paragraph{Success.}
An episode succeeds ($\text{SR}=1$) only if all checkpoints are reached, the goal still holds at that moment (a tower that collapsed afterwards does not count), and $Q$ reaches the task's pass threshold.
Otherwise it ends, with $\text{SR}=0$, on a protective stop of the arm, a task failure (\eg the maze tray falls), an outcome that can no longer change, or the time limit.
Reached checkpoints are kept in every case, so $P$ and Score still reflect partial progress.
We report SR as the primary metric and Score as a finer-grained one.
\Cref{fig:score-example} walks through one evaluated shape-sorter episode that reaches all 11 checkpoints and succeeds, but reaches the last three late and scores 92 instead of 100.

\paragraph{Observations.}
The top camera gives an RGB image and a metric depth image, and each wrist camera an RGB image, all rendered at 1280$\times$720 and resized for the policy (640$\times$360 for the VLA/WAM policies).
Proprioception has seven values per arm, the measured TCP position, the orientation of the flange as XYZ Euler angles and the gripper opening, plus the six measured joint angles per arm and the simulated time.
There is no goal image in the observation. Goals that need a picture are printed on cards in the scene, which the policy looks at with its cameras.

\paragraph{Actions.}
A policy returns a chunk of 14-D actions, seven per arm, in one of two modes.
In joint mode an action holds six absolute joint targets and the gripper opening. The controller moves from the current command towards the target along a straight line in joint space, clips targets to the joint limits, and shortens a step that would exceed the speed limit so that the arm keeps approaching. A joint target is never refused.
In end-effector mode an action holds an absolute TCP pose and the gripper opening. The controller solves inverse kinematics once from the current command and then moves as in joint mode. If the pose has no solution, it takes the farthest solvable point on the line towards it, trying $1/2$ down to $1/32$ of the way, and otherwise holds the arm.
Both modes interpolate at 200\,Hz under the motion limits of \cref{sec:supp-limits}.

\paragraph{Timeline.}
The policy and the simulator share one simulated clock (\cref{sec:protocol}).
While a policy computes its next chunk, the simulator runs on with the robot holding its last command, and the new chunk takes effect when the charged latency $L$ has passed.
This gives the same episode as pausing the simulator during inference and adding $L$ afterwards, but it lets the simulator run while a VLM policy waits for its API.
Only the wait before the first action is free.

\paragraph{Tolerance kernel and time discount.}
Quality metrics on positions use a linear kernel with tolerance $\tau$: an error $e\le\tau$ scores 1, $\tau<e<2\tau$ scores $1-(e-\tau)/\tau$, and $e\ge2\tau$ scores 0.
With a time limit $t_\text{lim}$ and a standard time $t_\text{std}=0.8\,t_\text{lim}$, a checkpoint first reached at time $t$ is discounted by
$f(t)=1$ for $t\le t_\text{std}$ and $f(t)=0.6+0.2\,(1+\cos\pi x)$ with $x=(t-t_\text{std})/(t_\text{lim}-t_\text{std})$ otherwise.
The tilting maze (D3) has no time discount, because its $Q$ already decays after the deadline stated in its instruction.

\paragraph{Protective stops.}
Contacts are recorded at every physics substep, and the forces of all contact points between the same two bodies are summed.
If a link of the arm itself (from the base to the fifth link) is in a contact above 50\,N for at least 5\,ms, the episode ends at once, like the collision detection of the real Piper.
If only the hand is involved, the event is logged as a press and the episode continues. A press that lasts 1\,s ends the episode, like a real joint that is overloaded for too long.
A protective stop sets SR to 0 and keeps the checkpoints reached before it.

\paragraph{Order of termination.}
After every sample the scorer checks, in this order, for a protective stop, a task failure (\eg the maze tray falls or food is spilled), success, an outcome that can no longer change, and the time limit.
Only success gives $\text{SR}=1$.
The pass threshold of $Q$ is 1 for most tasks and is given per task in \cref{tab:supp-task-levels}.

\paragraph{Zero-action check.}
A policy that never moves must score zero.
Checkpoints that hold without any action, such as ``other pieces untouched'' or ``door closed'', therefore require the main goal, and a quality metric is zero when the corresponding manipulation never happened.
The benchmark code tests this rule, and the zero-action policy scores exactly 0 on all 51 RS-Exam tasks.

\section{Additional Results}
\label{sec:supp-results}
This section gives the per-level and per-task results of the VLM and VLA/WAM policies, qualitative examples of both, and one full agent session.

\subsection{VLM Policies}
\label{sec:supp-vlm}
\ifarxiv\begin{table}[tp]%
\centering
\caption{\textbf{VLM policies per RS-Exam task.} Score averaged over the valid test episodes. The superscript gives successes out of episodes when there is at least one success. Bold: best per row. Task names are in \cref{tab:supp-task-levels}.}
\label{tab:vlm-tasks}
\footnotesize
\setlength{\tabcolsep}{1.5pt}
\renewcommand{\arraystretch}{0.92}
\begin{tabular}{@{}l ccccccc@{}}
\toprule
Task & \shortstack{GPT-6.2-\\Astra} & \shortstack{GPT-6-Astra\\(ultrafast)} & \shortstack{GPT-6.1-\\Sol} & \shortstack{GPT-6-Astra\\(typical)} & \shortstack{GPT-6.1-\\Terra} & \shortstack{Gemini-4-\\Hydrogen} & \shortstack{Claude-\\Fable-5.2} \\
\midrule
P1-\Lone & \textbf{100.0}\,$^{2/2}$ & 98.9\,$^{4/4}$ & 50.3\,$^{1/3}$ & 62.7\,$^{2/4}$ & 49.2\,$^{1/4}$ & 31.5 & 39.1 \\
P1-\Ltwo & \textbf{71.7} & 15.2 & 1.2 & 4.8 & 9.7 & 8.7 & 1.8 \\
P1-\Lthree & \textbf{96.7}\,$^{1/2}$ & 50.8 & 49.4 & 24.7 & 2.3 & 15.7 & 14.1 \\
P2-\Lone & \textbf{100.0}\,$^{2/2}$ & 98.3\,$^{3/4}$ & 81.7\,$^{1/3}$ & 98.1\,$^{2/4}$ & 22.1 & 71.4\,$^{2/4}$ & 68.9\,$^{2/3}$ \\
P2-\Ltwo & \textbf{99.4}\,$^{1/2}$ & 81.0\,$^{3/4}$ & 77.6 & 72.4\,$^{1/4}$ & 14.7 & 27.0\,$^{1/4}$ & 37.3 \\
P2-\Lthree & \textbf{90.0} & 47.1 & 19.8 & 19.6 & 13.8 & 2.0 & 4.0 \\
P3-\Lone & \textbf{75.0}\,$^{1/2}$ & 50.0\,$^{2/4}$ & 33.3\,$^{1/3}$ & 54.3\,$^{2/4}$ & 0.0 & 40.9\,$^{2/4}$ & 0.0 \\
P3-\Ltwo & \textbf{100.0}\,$^{2/2}$ & 39.4 & 47.7\,$^{1/3}$ & 10.4 & 0.0 & 0.0 & 0.0 \\
P3-\Lthree & 29.2 & \textbf{49.6}\,$^{1/4}$ & 36.5\,$^{1/3}$ & 16.7 & 0.0 & 7.5 & 4.2 \\
P4-\Lone & \textbf{100.0}\,$^{2/2}$ & 73.4\,$^{2/4}$ & 70.0\,$^{2/3}$ & 10.2 & 13.4 & 8.6 & 12.1 \\
P4-\Ltwo & 81.4\,$^{1/2}$ & \textbf{100.0}\,$^{4/4}$ & 95.7\,$^{3/3}$ & \textbf{100.0}\,$^{4/4}$ & 98.7\,$^{4/4}$ & 62.4\,$^{2/4}$ & 99.9\,$^{3/3}$ \\
P4-\Lthree & 78.6\,$^{1/2}$ & 69.8\,$^{1/4}$ & 85.6\,$^{2/3}$ & 42.5\,$^{1/4}$ & 2.4 & 3.1 & \textbf{85.8}\,$^{2/3}$ \\
\midrule
D1-\Lone & \textbf{98.1}\,$^{2/2}$ & 55.8\,$^{2/4}$ & 64.3\,$^{2/3}$ & 53.1\,$^{2/4}$ & 5.6 & 16.8 & 29.3\,$^{1/4}$ \\
D1-\Ltwo & 95.3\,$^{2/2}$ & \textbf{98.8}\,$^{4/4}$ & 7.7 & 26.8\,$^{1/4}$ & 4.5 & 25.7\,$^{1/4}$ & 30.5\,$^{1/4}$ \\
D1-\Lthree & \textbf{41.9}\,$^{1/2}$ & 25.1\,$^{1/4}$ & 6.0 & 9.0 & 0.0 & 6.5 & 3.7 \\
D2-\Lone & \textbf{66.4}\,$^{1/2}$ & 42.1 & 20.0 & 14.6 & 14.8 & 18.8 & 9.7 \\
D2-\Ltwo & \textbf{62.3}\,$^{1/2}$ & 40.0 & 19.8 & 5.0 & 15.0 & 14.1 & 6.7 \\
D2-\Lthree & 20.0 & \textbf{34.6} & 9.8 & 10.2 & 21.2 & 8.8 & 19.0 \\
D3-\Lone & 10.0 & 10.6 & \textbf{39.4} & 9.4 & 14.4 & 35.2 & 7.5 \\
D3-\Ltwo & 17.5 & 38.1\,$^{1/4}$ & 13.3 & 13.8 & \textbf{56.9}\,$^{2/4}$ & 9.4 & 10.0 \\
D3-\Lthree & \textbf{13.8} & 11.2 & 10.8 & 9.4 & 8.8 & 6.2 & 11.2 \\
D4-\Lone & \textbf{49.5}\,$^{1/2}$ & 0.0 & 0.0 & 0.0 & 0.0 & 0.0 & 0.0 \\
D4-\Ltwo & \textbf{43.5}\,$^{1/2}$ & 0.0 & 0.0 & 0.0 & 0.0 & 0.0 & 0.0 \\
D4-\Lthree & 0.0 & \textbf{3.8} & 0.0 & 0.0 & 0.0 & 0.0 & 0.0 \\
\midrule
S1-\Lone & \textbf{100.0}\,$^{2/2}$ & \textbf{100.0}\,$^{4/4}$ & \textbf{100.0}\,$^{3/3}$ & \textbf{100.0}\,$^{4/4}$ & \textbf{100.0}\,$^{4/4}$ & \textbf{100.0}\,$^{4/4}$ & 66.7\,$^{2/3}$ \\
S1-\Ltwo & \textbf{100.0}\,$^{2/2}$ & 91.9\,$^{3/4}$ & \textbf{100.0}\,$^{3/3}$ & 91.1\,$^{3/4}$ & 25.8 & 40.1\,$^{1/4}$ & 39.1 \\
S1-\Lthree & \textbf{100.0}\,$^{2/2}$ & \textbf{100.0}\,$^{4/4}$ & \textbf{100.0}\,$^{3/3}$ & 90.4\,$^{4/4}$ & 65.9\,$^{2/4}$ & 97.1\,$^{4/4}$ & 66.3\,$^{2/3}$ \\
S2-\Lone & \textbf{71.5} & 15.4 & 0.0 & 0.0 & 0.0 & 0.0 & 0.0 \\
S2-\Ltwo & \textbf{48.0} & 0.0 & 0.0 & 0.0 & 0.0 & 0.0 & 0.0 \\
S2-\Lthree & \textbf{89.7} & 7.4 & 26.7 & 0.3 & 0.0 & 0.0 & 0.0 \\
S3-\Lone & \textbf{100.0}\,$^{2/2}$ & 91.7\,$^{3/4}$ & 50.6\,$^{1/3}$ & 90.4\,$^{4/4}$ & 80.1\,$^{3/4}$ & 74.2\,$^{2/4}$ & 47.2 \\
S3-\Ltwo & \textbf{90.0} & 24.1 & 15.8 & 33.1 & 23.6 & 12.2 & 4.2 \\
S3-\Lthree & \textbf{46.2} & 9.0 & 29.1 & 11.5 & 14.5 & 19.5 & 9.1 \\
S4-\Lone & \textbf{100.0}\,$^{2/2}$ & 47.0\,$^{2/4}$ & 66.7\,$^{2/3}$ & 0.0 & 78.7\,$^{3/4}$ & 25.0\,$^{1/4}$ & 9.2 \\
S4-\Ltwo & \textbf{82.0}\,$^{1/2}$ & 22.8 & 49.7 & 17.0 & 53.1 & 37.7\,$^{1/4}$ & 4.0 \\
S4-\Lthree & 22.6 & 17.9 & 0.0 & 8.0 & \textbf{33.2} & 11.0 & 13.9 \\
\midrule
M1-\Lone & \textbf{100.0}\,$^{2/2}$ & \textbf{100.0}\,$^{4/4}$ & 85.4\,$^{2/3}$ & 83.8\,$^{3/4}$ & 73.0\,$^{1/4}$ & 75.0\,$^{3/4}$ & 91.7\,$^{2/3}$ \\
M1-\Ltwo & \textbf{100.0}\,$^{2/2}$ & 79.7\,$^{3/4}$ & 57.4 & 82.4\,$^{2/4}$ & 66.9\,$^{1/4}$ & 71.9\,$^{1/4}$ & 52.5 \\
M1-\Lthree & \textbf{58.3} & 48.7 & 22.5 & 7.5 & 21.9 & 10.6 & 8.3 \\
M2-\Lone & 62.5\,$^{1/2}$ & 73.7\,$^{3/4}$ & \textbf{100.0}\,$^{3/3}$ & 94.3\,$^{4/4}$ & 75.4\,$^{2/4}$ & 33.6 & 50.0\,$^{1/2}$ \\
M2-\Ltwo & \textbf{93.0}\,$^{2/2}$ & 33.8\,$^{1/4}$ & 33.3\,$^{1/3}$ & 0.0 & 60.7\,$^{2/4}$ & 3.8 & 0.0 \\
M2-\Lthree & \textbf{100.0}\,$^{2/2}$ & 75.0\,$^{3/4}$ & 98.3\,$^{3/3}$ & 0.0 & 33.4\,$^{1/4}$ & 20.7\,$^{1/4}$ & 0.0 \\
\midrule
T1-\Lone & \textbf{97.3}\,$^{1/2}$ & 42.8 & 29.9 & 43.8 & 16.0 & 32.0 & 0.0 \\
T1-\Ltwo & \textbf{92.9}\,$^{1/2}$ & 15.2 & 8.5 & 15.4 & 4.2 & 29.9 & 3.1 \\
T1-\Lthree & 0.0 & 8.4 & 8.3 & 6.6 & 3.4 & 6.9 & \textbf{21.2} \\
T2-\Lone & \textbf{100.0}\,$^{2/2}$ & 96.3\,$^{4/4}$ & 98.4\,$^{3/3}$ & 79.2\,$^{2/4}$ & 72.7\,$^{3/4}$ & 94.3\,$^{4/4}$ & 88.9\,$^{1/1}$ \\
T2-\Ltwo & \textbf{57.5}\,$^{1/2}$ & 24.8\,$^{1/4}$ & 5.0 & 14.0 & 0.0 & 5.0 & 0.0 \\
T2-\Lthree & 1.2 & \textbf{36.4}\,$^{1/3}$ & 3.3 & 16.3 & 0.0 & 0.0 & 0.0 \\
T3-\Lone & \textbf{60.0}\,$^{1/2}$ & 33.7 & 21.2 & 13.6 & 15.0 & 39.4\,$^{1/4}$ & 50.0 \\
T3-\Ltwo & \textbf{26.6} & 15.0 & 15.0 & 15.0 & 15.0 & 7.5 & 0.0 \\
T3-\Lthree & 0.0 & 5.0 & 3.3 & 2.4 & 0.0 & \textbf{5.2} & 0.0 \\
\bottomrule
\end{tabular}
\end{table}
\else\begin{table}[t]
\centering
\caption{\textbf{VLM policies by level.} Score and SR (\%) averaged over the 17 tasks of each level, and the share of episodes that end with a protective stop (Stop, \%). Zero-shot, \ifarxiv two\else three\fi{} to five test seeds per task (\cref{sec:supp-vlm}), latency charged as in \cref{tab:tps}. Bold: best per column.}
\label{tab:vlm-levels}
\small
\setlength{\tabcolsep}{2.6pt}
\resizebox{\linewidth}{!}{%
\begin{tabular}{l ccc ccc ccc}
\toprule
\multirow{2}{*}{Policy} & \multicolumn{3}{c}{\Lone} & \multicolumn{3}{c}{\Ltwo} & \multicolumn{3}{c}{\Lthree} \\
\cmidrule(lr){2-4}\cmidrule(lr){5-7}\cmidrule(lr){8-10}
 & Score & SR & Stop & Score & SR & Stop & Score & SR & Stop \\
\midrule
\ifarxiv GPT-6.2-Astra & \textbf{81.8} & \textbf{70.6} & 3 & \textbf{74.2} & \textbf{50.0} & 12 & \textbf{46.4} & \textbf{20.6} & 29 \\ \fi%
GPT-6-Astra (ultrafast) & \cvprbf{60.6} & \cvprbf{48.5} & 4 & \cvprbf{42.3} & \cvprbf{29.4} & 18 & \cvprbf{35.3} & 16.7 & 16 \\
GPT-6.1-Sol & 53.6 & 41.2 & 4 & 32.2 & 15.7 & 14 & 30.0 & \cvprbf{17.6} & 24 \\
GPT-6-Astra (typical) & 47.5 & 36.8 & 4 & 29.5 & 16.2 & 7 & 16.2 & 7.4 & 9 \\
GPT-6.1-Terra & 37.1 & 25.0 & 6 & 26.4 & 13.2 & 13 & 13.0 & 4.4 & 18 \\
Gemini-4-Hydrogen & 41.0 & 27.9 & 4 & 20.9 & 10.3 & 9 & 13.0 & 7.4 & 18 \\
Claude-Fable-5.2 & 33.5 & 22.1 & 15 & 17.0 & 7.4 & 30 & 15.4 & 7.8 & 26 \\
\bottomrule
\end{tabular}%
}
\end{table}
\input{tab/vlm_tasks}\fi%
\begin{table}[t]
\centering
\newcommand{\dlt}[1]{$_{\textcolor{red}{\scriptstyle (#1)}}$}
\caption{\textbf{Gains from speed.} GPT-6-Astra at typical vs.\ ultrafast speed on the same episodes, split into static and dynamic$^\dagger$ RS-Exam tasks.
$^\dagger$: objects or fluid move on their own, also while the policy waits.
Score, SR and progress $P$ are averages over RS-Exam tasks. Wait: share of simulated time spent waiting for inference.
$^\ddagger$: episodes solved at both speeds (30 static, 5 dynamic). Red: relative change from typical speed.}
\label{tab:speed-gain}
\small
\setlength{\tabcolsep}{2pt}
\begin{tabular}{l cc cc}
\toprule
\multirow{2}{*}{Metric} & \multicolumn{2}{c}{Static tasks (33)} & \multicolumn{2}{c}{Dynamic tasks$^\dagger$ (18)} \\
\cmidrule(lr){2-3}\cmidrule(lr){4-5}
 & Typical & Ultrafast & Typical & Ultrafast \\
\midrule
Score                            & 39.8 & \textbf{52.0}\dlt{+31\%} & 15.1 & \textbf{35.1}\dlt{+132\%} \\
SR (\%)                          & 25.8 & \textbf{36.4}\dlt{+41\%} &  9.7 & \textbf{22.7}\dlt{+134\%} \\
Progress $P$                     & 0.45 & \textbf{0.59}\dlt{+31\%} & 0.25 & \textbf{0.45}\dlt{+80\%} \\
Wait (\%)                        & 58   & \textbf{32}\dlt{-45\%}   & 62   & \textbf{37}\dlt{-40\%} \\
\midrule
Finish time (s)$^\ddagger$       & 209  & \textbf{149}\dlt{-29\%}  & 127  & \textbf{92}\dlt{-28\%} \\
Time limit used (\%)$^\ddagger$  & 76   & \textbf{54}\dlt{-29\%}   & 88   & \textbf{66}\dlt{-25\%} \\
\bottomrule
\end{tabular}
\end{table}

\paragraph{Agent.}
All VLM policies are the same PyRUA-Lean agent~\cite{si2026pyrualean} with a different model, served through the same interface as the VLA/WAM policies.
The model has one tool that runs a Python cell against a robot object, and it calls this tool as often as it likes while the episode runs.
A cell calls motion primitives (move the tool point of one arm along a straight line, open or close a gripper, return to the start pose) and perception primitives.
\texttt{locate} segments an object named in words with SAM3~\cite{carion2025sam3} in the top image and measures its centre, top face, footprint and orientation in the depth image, and \texttt{back\_project} maps a pixel of any camera to the world.
Primitives compute only from the observation and from public constants of the robot (table, arm bases, reach, gripper stroke), never from simulator state.
A motion becomes a sequence of absolute end-effector poses at 25\,Hz, executed by the controller of \cref{sec:supp-protocol}.
It is refused before it starts if its target is off the table, out of reach or more than 0.35\,m away, and it stops where the arm stops following the line.
Besides the instruction, the model reads one text shared by all tasks, which explains frames, units, the primitives, protective stops and how an episode is judged, and contains no recipe for any task.
Every model response is charged on the token clock of \cref{tab:tps}.

\paragraph{Episodes.}
\ifarxiv
GPT-6.2-Astra is run on two test seeds per RS-Exam task, 102 episodes, at max reasoning effort and on the clock of GPT-6-Astra (ultrafast).
Each other VLM policy is assigned three to five test seeds per RS-Exam task (\cref{sec:setup}), and only finished episodes count, 153 to 204 per policy.
\else
Each VLM policy is assigned three to five test seeds per RS-Exam task (\cref{sec:setup}), and only finished episodes count, 153 to 204 per policy.
\fi
For Claude-Fable-5.2 we pool the 103 episodes of \cref{tab:main} with 30 episodes of a second run on the first test seed, 133 in total, so some scenes appear twice.
Its Overall Score and SR here (22.0 and 12.4\%) therefore differ slightly from \cref{tab:main} (21.9 and 11.4\%).
One GPT-6-Astra (ultrafast) episode ended in an infrastructure error and is left out, and GPT-6-Astra (typical) is evaluated on the same 203 episodes. The 21 episodes of the Claude-Fable-5.2 repeat that ended in an error of the agent framework are also left out.
Policy failures of any kind count as failures, and all averages are over RS-Exam tasks as in \cref{tab:main}.

\paragraph{Results by level.}
\Cref{tab:vlm-levels} gives Score, SR and protective stops per level.
Every VLM policy loses Score from \Lone{} to \Lthree, but keeps 32 to 58\% of its \Lone{} Score at \Lthree. The best VLA/WAM policy, InternW0-$\Delta$, keeps 14\% (\cref{tab:vla-levels}).
\ifarxiv
Most failures are timeouts (725 of 934 failed episodes over the seven policies), and protective stops end 3 to 6\% of the \Lone{} episodes of six of the seven policies but 9 to 29\% at \Lthree.
\else
Most failures are timeouts (693 of 880 failed episodes over the six policies), and protective stops end 4 to 6\% of the \Lone{} episodes of five of the six policies but 9 to 26\% at \Lthree.
\fi
\ifarxiv
Successful episodes of the six earlier VLM policies use a median of 59 to 78\% of the time limit, against 25 to 42\% for the five best VLA/WAM policies, so the time limit is what these VLM policies run into. GPT-6.2-Astra uses a median of 45\%.
\else
Successful episodes use a median of 59 to 78\% of the time limit, against 25 to 42\% for the five best VLA/WAM policies, so the time limit is what VLM policies run into.
\fi

\paragraph{Results by task.}
\Cref{tab:vlm-tasks} gives the Score per RS-Exam task.
\ifarxiv
No VLM policy succeeds on 16 of the 51 RS-Exam tasks, and on one task family at any level, brush calligraphy (S2).
On three more families, picking from the moving cart (D2), the rotating serving table (D4) and sweeping into the bin (T1), only GPT-6.2-Astra succeeds.
\else
No VLM policy succeeds on 23 of the 51 RS-Exam tasks, and on four task families at any level: picking from the moving cart (D2), the rotating serving table (D4), brush calligraphy (S2) and sweeping into the bin (T1).
\fi
\ifarxiv
The rotating serving table scores almost zero for every other VLM policy, while Xiangqi at \Lone{} (S1-\Lone) scores 100 for six of the seven.
\else
The rotating serving table scores almost zero for every VLM policy, while Xiangqi at \Lone{} (S1-\Lone) and the two-step puzzle (P4-\Ltwo) score close to 100 for five of the six.
\fi
\ifarxiv
As for the VLA/WAM policies, the best policy differs from task to task: GPT-6.2-Astra is the best on 38 RS-Exam tasks, and taking the best VLM policy per RS-Exam task gives a mean Score of 72.3, against 67.4 for the best single policy.
\else
As for the VLA/WAM policies, the best policy differs from task to task: GPT-6-Astra (ultrafast) is the best on 25 RS-Exam tasks, and taking the best VLM policy per RS-Exam task gives a mean Score of 52.8, against 46.1 for the best single policy.
\fi

\paragraph{Speed.}
\Cref{tab:speed-gain} splits the comparison of GPT-6-Astra at its typical and ultrafast speed by static and dynamic RS-Exam tasks.
On the same episodes, the faster clock cuts the share of time spent waiting for the model from about 60\% to about a third, and raises the Score by 31\% on static and by 132\% on dynamic tasks, where the scene keeps changing while the policy waits.
Episodes solved at both speeds finish 28 to 29\% earlier.

\subsection{VLA/WAM Policies}
\label{sec:supp-vla}
\ifarxiv\begin{table}[t]
\centering
\caption{\textbf{VLA/WAM policies by level.} Score and SR (\%) averaged over the 17 tasks of each level, and the share of episodes that end with a protective stop (Stop, \%). \Lone: checkpoint trained on the 50 \Lone demonstrations per task, 20 seeds per task. \Ltwo, \Lthree: the same checkpoint fine-tuned further on the 5 \Ltwo demonstrations per task, 10 seeds per task. No \Lthree data is used.}
\label{tab:vla-levels}
\small
\setlength{\tabcolsep}{2.6pt}
\resizebox{\linewidth}{!}{%
\begin{tabular}{l ccc ccc ccc}
\toprule
\multirow{2}{*}{Policy} & \multicolumn{3}{c}{\Lone} & \multicolumn{3}{c}{\Ltwo} & \multicolumn{3}{c}{\Lthree} \\
\cmidrule(lr){2-4}\cmidrule(lr){5-7}\cmidrule(lr){8-10}
 & Score & SR & Stop & Score & SR & Stop & Score & SR & Stop \\
\midrule
\multicolumn{10}{l}{\textit{VLA}} \\
\hkrow Rex-M1 Preview        & 24.5 & \textbf{12.6} & 46 & \textbf{6.2} & \textbf{1.2} & 69 & 1.5 & 0.0 & 74 \\
\hkrow Xiaomi-Robotics-1          & 21.3 & 9.1  & 41 & 4.9 & 0.0 & 52 & 1.8 & 0.0 & 64 \\
\hkrow $\pi_{0.5}$   & 19.4 & 9.7  & 55 & 1.9 & 0.0 & 76 & 1.3 & 0.0 & 79 \\
\hkrow KinRT         & 18.3 & 6.8  & 59 & 2.3 & 0.0 & 82 & 1.1 & 0.0 & 82 \\
\hkrow DM0.5         & 9.9  & 2.4  & 46 & 2.4 & 0.0 & 71 & 1.8 & 0.0 & 69 \\
\hkrow ME-Brain-1.0      & 11.0 & 2.6  & 67 & 1.6 & 0.0 & 79 & 0.8 & 0.0 & 81 \\
\hkrow GalaxeaVLA (G0.5)          & 6.6  & 0.9  & 54 & 1.6 & 0.0 & 60 & 0.9 & 0.0 & 62 \\
\hkrow X-VLA         & 3.8  & 0.3  & 26 & 0.7 & 0.0 & 35 & 0.6 & 0.0 & 23 \\
\multicolumn{10}{l}{\textit{WAM}} \\
\hkrow InternW0-$\Delta$      & \textbf{26.3} & 11.5 & 47 & 4.1 & 0.0 & 74 & \textbf{3.6} & 0.0 & 72 \\
\hkrow OpenWAM-$\alpha$ & 15.2 & 5.6 & 57 & 2.8 & 0.0 & 65 & 1.4 & 0.0 & 65 \\
\hkrow FLUX 3 Action & 14.8 & 5.0  & 59 & 3.1 & 0.0 & 75 & 1.4 & 0.0 & 73 \\
\bottomrule
\end{tabular}%
}
\end{table}
\fi
\begin{table*}[t]
\centering
\caption{\textbf{VLA/WAM policies on \Lone, per task.} Score averaged over 20 test seeds. The number of successful episodes out of 20 is in parentheses when it is not zero. Bold: best per task.}
\label{tab:vla-l1-tasks}
\footnotesize
\setlength{\tabcolsep}{2.4pt}
\resizebox{\linewidth}{!}{%
\begin{tabular}{ll cccccccc ccc}
\toprule
 & & \multicolumn{8}{c}{VLA} & \multicolumn{3}{c}{WAM} \\
\cmidrule(lr){3-10}\cmidrule(lr){11-13}
ID & Task & \shortstack{Rex-M1\\Preview} & \shortstack{Xiaomi-\\Robotics-1} & $\pi_{0.5}$ & KinRT & DM0.5 & \shortstack{ME-Brain-\\1.0} & \shortstack{GalaxeaVLA\\(G0.5)} & X-VLA & InternW0-$\Delta$ & OpenWAM-$\alpha$ & \shortstack{FLUX 3\\Action} \\
\midrule
\hkrow P1 & Block building      & \textbf{84.9} (14) & 38.5 & 52.5 (6) & 49.6 (2) & 13.6 & 27.1 & 14.8 & 0.0 & 55.3 (4) & 29.2 & 53.3 (1) \\
\hkrow P2 & Shape sorter        & 39.1 (1) & 37.5 & 17.3 & 18.4 & 12.6 & 7.6 & 4.8 & 5.3 & 37.1 & \textbf{43.6} & 11.1 \\
\hkrow P3 & Snap-fit bricks     & 0.0 & 0.0 & 0.0 & 0.0 & 0.0 & 0.0 & 0.0 & 0.0 & 0.0 & 0.0 & 0.0 \\
\hkrow P4 & Interlocking puzzles & \textbf{29.6} (3) & 13.0 (1) & 18.7 (1) & 13.6 (2) & 8.7 & 12.9 (1) & 4.8 & 3.5 & 20.1 (1) & 26.7 (4) & 13.5 \\
\midrule
\hkrow D1 & Water pouring       & 54.6 (8) & \textbf{63.0} (11) & 15.8 (1) & 37.2 (3) & 12.9 (1) & 2.5 & 4.5 & 0.6 & 56.2 (6) & 5.8 & 3.1 \\
\hkrow D2 & Pick from moving cart & 40.6 (1) & \textbf{42.6} (2) & 40.8 (1) & 37.8 (1) & 24.3 & 22.5 & 11.7 & 23.3 & 21.5 & 20.7 & 18.8 \\
\hkrow D3 & Tilting maze        & 1.0 & 0.0 & 1.8 & 1.8 & 7.8 & 1.5 & 1.0 & 1.8 & \textbf{11.2} & 4.6 & 1.8 \\
\hkrow D4 & Rotating serving table & 0.0 & \textbf{8.5} (1) & 6.2 (1) & 3.7 & 0.0 & 0.0 & 0.0 & 0.0 & 0.0 & 0.0 & 0.0 \\
\midrule
\hkrow S1 & Xiangqi             & 9.2 & 9.1 & 22.3 (4) & 6.2 (1) & 1.2 & 1.9 & 0.6 & 2.5 & 3.0 & 4.4 & \textbf{39.0} (7) \\
\hkrow S2 & Brush calligraphy   & \textbf{15.7} & 8.9 & 3.9 & 7.3 & 0.0 & 0.0 & 0.0 & 0.0 & 2.2 & 12.8 & 7.8 \\
\hkrow S3 & Shelf sorting       & 1.1 & 1.1 & 4.4 & 1.1 & 1.1 & 0.0 & \textbf{6.1} & 0.7 & 1.1 & 2.2 & 0.0 \\
\hkrow S4 & Order picking       & \textbf{39.4} (5) & 38.1 (2) & 10.6 & 15.7 (1) & 16.2 (1) & 24.4 (1) & 1.9 & 3.8 & 34.4 (3) & 21.7 (3) & 38.7 (4) \\
\midrule
\hkrow M1 & Defect inspection   & 2.5 & 3.5 & 2.9 & 7.1 & 3.8 & 0.0 & 3.5 & 0.6 & \textbf{7.5} & 4.4 & 0.0 \\
\hkrow M2 & Shell game          & \textbf{35.0} (7) & 19.6 (4) & 0.0 & 1.2 & 18.8 (3) & 16.2 (3) & 12.5 (2) & 0.0 & 30.0 (6) & 20.0 (4) & 16.2 (3) \\
\midrule
\hkrow T1 & Sweep into bin      & 17.5 & 7.7 & 17.1 & 10.8 & 3.2 & 0.0 & 1.0 & 0.0 & \textbf{19.9} & 0.0 & 0.0 \\
\hkrow T2 & Tea making          & 0.0 & 6.8 (1) & 21.1 (1) & 21.0 (1) & 13.0 (1) & 18.5 (1) & 18.9 & 8.8 & \textbf{77.2} (11) & 22.5 (3) & 15.8 (2) \\
\hkrow T3 & Bimanual handover   & 46.5 (4) & 64.5 (9) & \textbf{93.6} (18) & 78.1 (12) & 30.2 (2) & 51.4 (3) & 26.3 (1) & 14.0 (1) & 70.6 (8) & 40.2 (5) & 33.0 \\
\midrule
\hkrow \multicolumn{2}{l}{Mean Score} & 24.5 & 21.3 & 19.4 & 18.3 & 9.9 & 11.0 & 6.6 & 3.8 & \textbf{26.3} & 15.2 & 14.8 \\
\hkrow \multicolumn{2}{l}{Successes / 340} & \textbf{43} & 31 & 33 & 23 & 8 & 9 & 3 & 1 & 39 & 19 & 17 \\
\bottomrule
\end{tabular}%
}
\end{table*}

\begin{table*}[t]
\centering
\caption{\textbf{VLA/WAM policies.} Params: size of the policy network in billions. Action: joint or end-effector (EE) targets. History: what the policy sees besides the current frame. Steps $\times$ batch: fine-tuning on the 850 \Lone demonstrations. Time: median inference time per action chunk on one RTX~4090. Wait: share of simulated time at \Lone that the robot spends waiting for inference under wall-clock alignment.}
\label{tab:vla-models}
\small
\setlength{\tabcolsep}{5pt}
\begin{tabular}{l l c c l c c c}
\toprule
Policy & Class & Params (B) & Action & History & Steps $\times$ batch & Time (s) & Wait (\%) \\
\midrule
\hkrow Rex-M1 Preview~\cite{xiaomi2026robotics1}      & VLA & 5.5 & EE    & 20 frames, 20\,s & 34k $\times$ 64 & 0.45 & 35 \\
\hkrow Xiaomi-Robotics-1~\cite{xiaomi2026robotics1}        & VLA & 5.5 & EE    & none & 34k $\times$ 64  & 0.29 & 20 \\
\hkrow $\pi_{0.5}$~\cite{pi05}   & VLA & $\approx$3.3 & joint & none & 20k $\times$ 256 & 0.09 & 6 \\
\hkrow KinRT~\cite{yang2026kinrt}       & VLA & 4.3 & joint & none & 32k $\times$ 128 & 0.15 & 8 \\
\hkrow DM0.5~\cite{dexmal2026dm05}       & VLA & 5.8 & joint & 20 frames, 20\,s & 8k $\times$ 256 & 1.08 & 52 \\
\hkrow ME-Brain-1.0~\cite{he2026mebrain}    & VLA & 4.3 & joint & 20 frames, 20\,s & 20k $\times$ 128 & 0.95 & 50 \\
\hkrow GalaxeaVLA (G0.5)~\cite{liu2026g0}        & VLA & 3.4 & joint & none & 20k $\times$ 256 & 0.51 & 35 \\
\hkrow X-VLA~\cite{zheng2025xvla}         & VLA & 0.9 & EE    & none & 20k $\times$ 256 & 0.14 & 12 \\
\midrule
\hkrow InternW0-$\Delta$~\cite{miao2026internw0delta}      & WAM & 6.2 & joint & first frame + 1 frame (1.3\,s back) & 12k $\times$ 256 & 0.78 & 38 \\
\hkrow OpenWAM-$\alpha$~\cite{wang2026openwam}& WAM & 12.4 & EE & none & 16k $\times$ 128 & 0.96 & 43 \\
\hkrow FLUX 3 Action~\cite{bfl2026flux3action}& WAM & 6.9 & joint & none & 16.5k $\times$ 128 & 2.11 & 62 \\
\bottomrule
\end{tabular}
\end{table*}

\ifarxiv\else\begin{table}[t]
\centering
\caption{\textbf{VLA/WAM policies by level.} Score and SR (\%) averaged over the 17 tasks of each level, and the share of episodes that end with a protective stop (Stop, \%). \Lone: checkpoint trained on the 50 \Lone demonstrations per task, 20 seeds per task. \Ltwo, \Lthree: the same checkpoint fine-tuned further on the 5 \Ltwo demonstrations per task, 10 seeds per task. No \Lthree data is used.}
\label{tab:vla-levels}
\small
\setlength{\tabcolsep}{2.6pt}
\resizebox{\linewidth}{!}{%
\begin{tabular}{l ccc ccc ccc}
\toprule
\multirow{2}{*}{Policy} & \multicolumn{3}{c}{\Lone} & \multicolumn{3}{c}{\Ltwo} & \multicolumn{3}{c}{\Lthree} \\
\cmidrule(lr){2-4}\cmidrule(lr){5-7}\cmidrule(lr){8-10}
 & Score & SR & Stop & Score & SR & Stop & Score & SR & Stop \\
\midrule
\multicolumn{10}{l}{\textit{VLA}} \\
\hkrow Rex-M1 Preview        & 24.5 & \textbf{12.6} & 46 & \textbf{6.2} & \textbf{1.2} & 69 & 1.5 & 0.0 & 74 \\
\hkrow Xiaomi-Robotics-1          & 21.3 & 9.1  & 41 & 4.9 & 0.0 & 52 & 1.8 & 0.0 & 64 \\
\hkrow $\pi_{0.5}$   & 19.4 & 9.7  & 55 & 1.9 & 0.0 & 76 & 1.3 & 0.0 & 79 \\
\hkrow KinRT         & 18.3 & 6.8  & 59 & 2.3 & 0.0 & 82 & 1.1 & 0.0 & 82 \\
\hkrow DM0.5         & 9.9  & 2.4  & 46 & 2.4 & 0.0 & 71 & 1.8 & 0.0 & 69 \\
\hkrow ME-Brain-1.0      & 11.0 & 2.6  & 67 & 1.6 & 0.0 & 79 & 0.8 & 0.0 & 81 \\
\hkrow GalaxeaVLA (G0.5)          & 6.6  & 0.9  & 54 & 1.6 & 0.0 & 60 & 0.9 & 0.0 & 62 \\
\hkrow X-VLA         & 3.8  & 0.3  & 26 & 0.7 & 0.0 & 35 & 0.6 & 0.0 & 23 \\
\multicolumn{10}{l}{\textit{WAM}} \\
\hkrow InternW0-$\Delta$      & \textbf{26.3} & 11.5 & 47 & 4.1 & 0.0 & 74 & \textbf{3.6} & 0.0 & 72 \\
\hkrow OpenWAM-$\alpha$ & 15.2 & 5.6 & 57 & 2.8 & 0.0 & 65 & 1.4 & 0.0 & 65 \\
\hkrow FLUX 3 Action & 14.8 & 5.0  & 59 & 3.1 & 0.0 & 75 & 1.4 & 0.0 & 73 \\
\bottomrule
\end{tabular}%
}
\end{table}
\fi
\begin{figure}[t]%
\centering
\includegraphics[width=\linewidth]{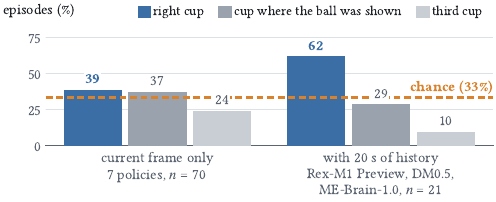}
\vspace{-2mm}
\caption{\textbf{Which cup the VLA/WAM policies go to} in the \Lone shell game (M2) when the cup with the ball is moved.
$n$: episodes in which the policy lifts or presses a cup. Policies that see only the current frame pick almost at chance. Rex-M1 Preview, DM0.5 and ME-Brain-1.0 also receive 20 frames from the last 20\,s.}
\label{fig:e4-choice}
\vspace{-2mm}
\end{figure}

\paragraph{\hk{Policies and training.}}
\hk{\Cref{tab:vla-models} lists the VLA/WAM policies.
Each starts from its released pre-trained weights, and one model is trained for all 17 task families.
All policies receive the three RGB cameras at $640\times360$ and the proprioceptive state, and are controlled at 25\,Hz.
Stage 1 uses the 850 L1 demonstrations (50 per L1 task, 1.06\,M frames) with the recipe of the authors of each model, and \cref{tab:vla-models} gives steps and batch size.
Stage 2 continues from the stage-1 checkpoint on the 85 L2 demonstrations (5 per L2 task, 0.21\,M frames) for about 0.83\,M samples, or four passes, at half the stage-1 learning rate and with the stage-1 normalization statistics.
The L1 demonstrations are not replayed in stage 2, and no L3 data is used at any point.
The demonstrations are recorded from the code policies on the train split (seeds from 0, at most 114), and all tests use the test split (seeds from 1000).}
Rex-M1 Preview has no paper. It is fine-tuned by Futian Lab and VisIncept from Xiaomi-Robotics-1~\cite{xiaomi2026robotics1}, and we cite that report for it.
Its weights are at \url{https://modelscope.cn/models/gzx2019/Rex-M1-preview} and its training code at \url{https://github.com/XPolicyLab/XPolicyLab/tree/main/policy/Rex_M1_preview}.

\paragraph{\hk{Evaluation.}}
\hk{The stage-1 checkpoint is tested on L1 with 20 seeds per task (340 episodes), the stage-2 checkpoint on L2 and L3 with 10 seeds per task each (170 episodes per level).
Each episode runs the policy on one RTX~4090 under wall-clock alignment, and the policy executes its chunks as in the deployment code of its authors.
For three policies we changed how many steps of a chunk are executed before the next call, because the default left the arm waiting between short chunks: InternW0-$\Delta$ executes its whole 32-step chunk (10 by default), Rex-M1 Preview 22 steps (15) and GalaxeaVLA (G0.5) 24 steps (16).
On L1 this changes the Score from 8.8 to 26.3, from 20.9 to 24.5 and from 5.8 to 6.6.
An episode whose simulation failed for infrastructure reasons is re-run, and policy failures of any kind count as failures.}

\paragraph{\hk{Results by level and by task.}}
\hk{\Cref{tab:vla-levels} gives Score, SR and the share of protective stops per level, and \cref{tab:vla-l1-tasks} the L1 Score per task.
On L1 the ranking differs from task to task: each of seven VLA/WAM policies is the best on at least one task, and taking the best VLA/WAM policy for every task gives a mean Score of 36.3, against 26.3 for the best single policy.
On L2 and L3 much of the remaining Score comes from picking from the moving cart (D2), where every VLA/WAM policy keeps 10 to 18 points.}
\hk{On L1 the time limit is not what stops VLA/WAM policies: successful episodes of the five best VLA/WAM policies take a median of 25--42\% of the limit, and 6 of their 169 successes finish in the last fifth of it.}
\Cref{fig:e4-choice} shows the choices behind the shell-game result of \cref{sec:analysis}.

\paragraph{\hk{RS-Real and RS-Shadow.}}
\hk{For \cref{tab:simreal}, $\pi_{0.5}$ and InternW0-$\Delta$ are trained again from their released weights rather than from their RS-Exam checkpoints.
They use 200 successful code-policy episodes per RS-Shadow task, recorded on the train split with randomized initial object poses (1,800 episodes, 3.15\,M frames at 25\,Hz, images at $640\times360$).
Both follow their stage-1 recipe for 15k steps at batch size 256, about 1.2 passes over the data, and the gripper opening is normalized by 100\,mm instead of the 70\,mm used on RS-Exam.
$\pi_{0.5}$ executes 25 steps of each 50-step chunk and InternW0-$\Delta$ its whole 32-step chunk, on the real workbench and in simulation alike.
Each policy runs once on each of the 45 test layouts (seeds 1000--1004 of every task) on both sides.}

\subsection{Qualitative Examples}
\label{sec:supp-examples}
\newlength{\exw}
\setlength{\exw}{0.1955\textwidth}
\newcommand{\exf}[2]{\begin{tikzpicture}[baseline=(im.south)]%
\node[inner sep=0pt,anchor=south west] (im) at (0,0) {\includegraphics[width=\exw]{fig/examples/frames/#1.jpg}};%
\node[anchor=north west,inner sep=1.2pt,fill=black,fill opacity=0.6,text opacity=1,text=white,font=\fontsize{5.5}{6}\selectfont] at (im.north west) {#2};%
\end{tikzpicture}}
\newcommand{\exrow}[7]{\par\noindent{\scriptsize #2}\par\vspace{0.6mm}\noindent
\exf{#1_0}{#3}\hfill\exf{#1_1}{#4}\hfill\exf{#1_2}{#5}\hfill\exf{#1_3}{#6}\hfill\exf{#1_4}{#7}\par\vspace{\ifarxiv 1.1mm\else 1.6mm\fi}}%
\newcommand{\exok}{\textcolor{green!45!black}{\textbf{success}}}
\newcommand{\exno}[1]{\textcolor{red!70!black}{\textbf{#1}}}

\begin{figure*}[p]
\exrow{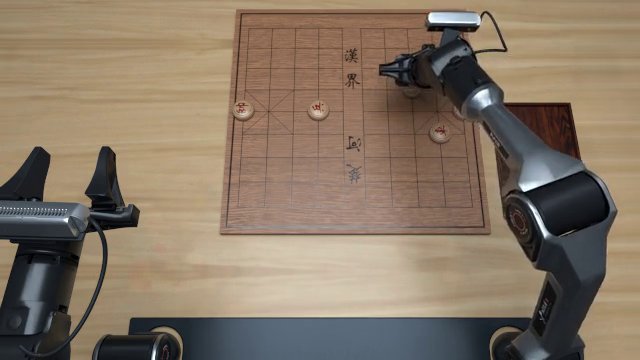}{\textbf{(a) S1-\Lthree{} Xiangqi}, Gemini-4-Hydrogen, \exok, Score 100. Clears a captured piece into the box, then finds the one checkmating move and plays it.}
  {0\,s}{13\,s, takes captured piece}{32\,s, into the box}{49\,s, grasps the mating piece}{58\,s, checkmate}
\exrow{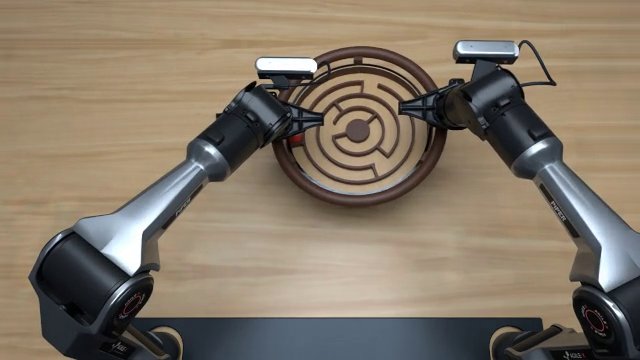}{\textbf{(b) D3-\Ltwo{} Tilting maze}, GPT-6.1-Terra, \exok, Score 100. Lifts the tray by its ring and tilts it with both hands until the ball rolls out of the exit.}
  {0\,s}{50\,s, tray lifted}{76\,s, both hands}{94\,s, ball on the path}{98\,s, ball out}
\exrow{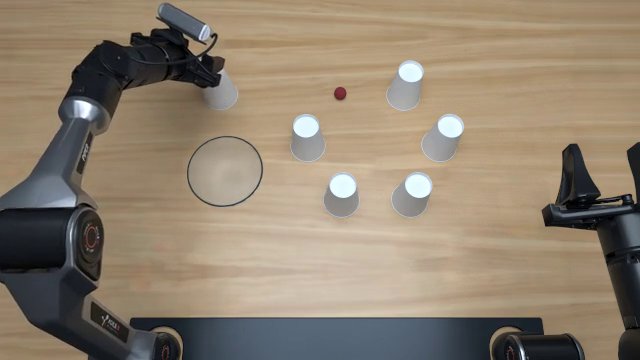}{\textbf{(c) M2-\Lthree{} Shell game}, GPT-6.1-Sol, \exok, Score 95. Six cups are swapped in pairs after the ball is shown. The first cup it lifts is the right one, and it puts the ball into the bowl.}
  {0\,s}{17\,s, cups swapping}{84\,s, right cup lifted}{135\,s, ball grasped}{152\,s, ball in bowl}
\exrow{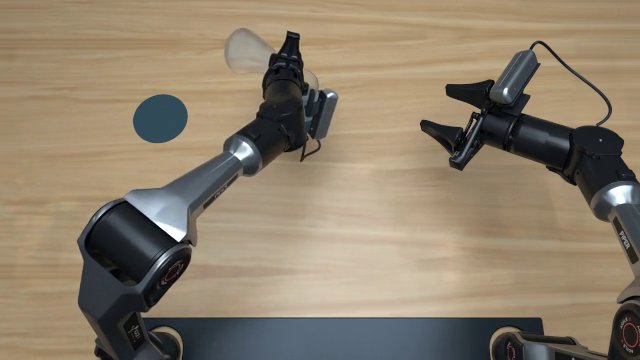}{\textbf{(d) D1-\Ltwo{} Water pouring}, GPT-6-Astra (ultrafast), \exok, Score 98.7. Pours 199\,mL for the 200\,mL mark and stands the flask back on its pad.}
  {0\,s}{22\,s, flask grasped}{107\,s, pouring starts}{125\,s, amount reached}{198\,s, flask back}
\exrow{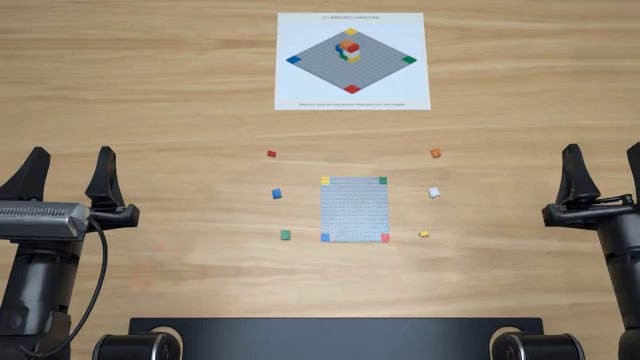}{\textbf{(e) P3-\Lthree{} Snap-fit bricks}, GPT-6-Astra (ultrafast), \exok, Score 98.4. Copies the six-brick tower of the photo card and presses every brick until it snaps onto the studs.}
  {0\,s}{80\,s, first brick snapped}{162\,s, second brick}{252\,s, pressing}{283\,s, all six snapped}
\exrow{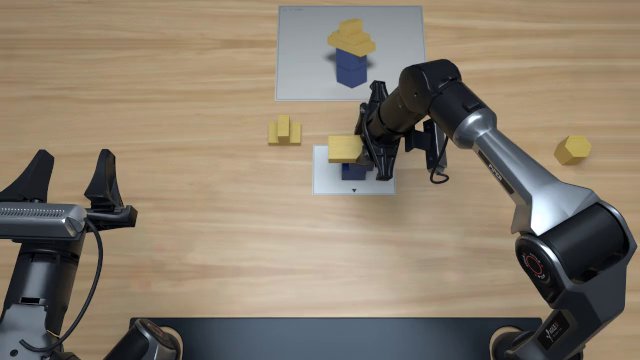}{\textbf{(f) P1-\Lone{} Block building}, Rex-M1 Preview (VLA), \exok, Score 100. Builds the house of the picture card block by block on the paper mat.}
  {0\,s}{14\,s, first block}{31\,s, second block}{60\,s, third block}{88\,s, roof, stands}
\exrow{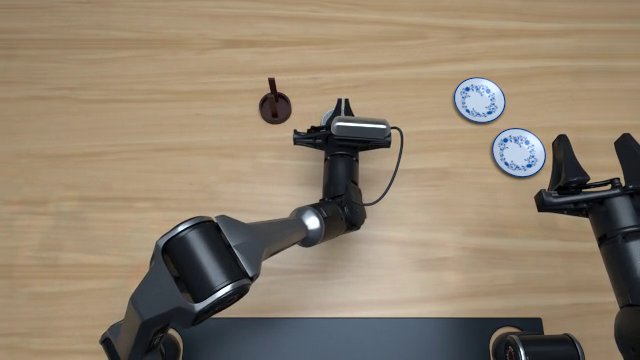}{\textbf{(g) T2-\Lone{} Tea making}, InternW0-$\Delta$ (WAM), \exok, Score 100. Holds the soft tea bag only by its tag, drops it into the cup and moves the cup onto the saucer named in the instruction.}
  {0\,s}{6\,s, tag grasped}{30\,s, bag in cup}{63\,s, cup grasped}{95\,s, on the saucer}
\caption{\textbf{Successful episodes} of VLM, VLA and WAM policies on the test split, top camera. Labels give simulated time and what has just happened. Time limits are in \cref{tab:supp-task-levels}.}
\label{fig:supp-success}
\end{figure*}

\ifarxiv\begin{figure*}[tp]\else\begin{figure*}[p]\fi%
\exrow{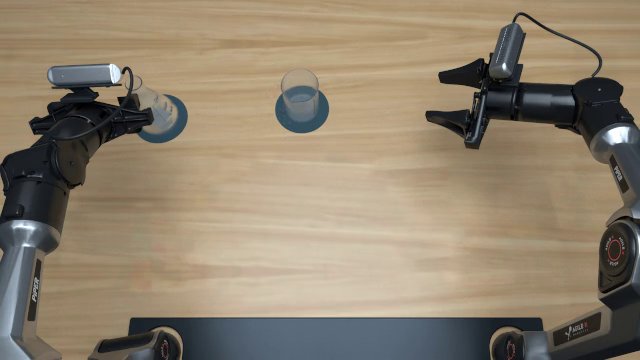}{\textbf{(a) D1-\Ltwo{} Water pouring}, GPT-6-Astra (typical), \exno{timeout}, Score 6.0. The scene of \cref{fig:supp-success}d at the typical speed. The policy waits for its model during 142 of the 230\,s and the time runs out before it starts to pour.}
  {0\,s}{34\,s, flask grasped}{82\,s, above the beaker}{153\,s, still waiting}{230\,s, time limit}
\exrow{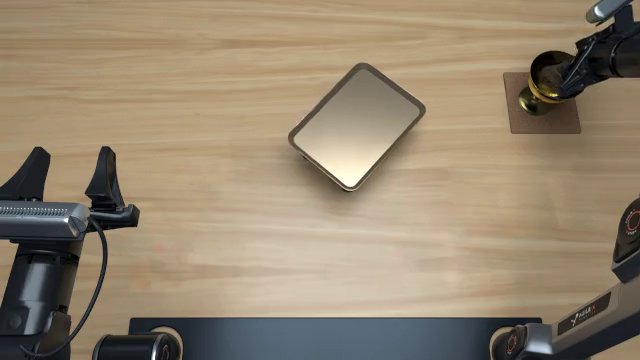}{\textbf{(b) D2-\Lone{} Pick from moving cart}, GPT-6-Astra (ultrafast), \exno{fails}, Score 48.3. Reaches every checkpoint and stands the goblet on the coaster, but its fingers first touch the goblet at 29\,mm/s relative to it, where \Lone{} allows 9\,mm/s, so $Q=0$.}
  {0\,s}{19\,s, approach}{39\,s, contact at 29\,mm/s}{43\,s, lifted}{90\,s, on the coaster}
\exrow{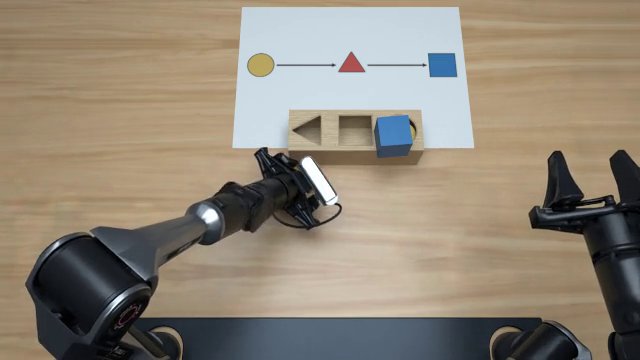}{\textbf{(c) P2-\Lone{} Shape sorter}, Rex-M1 Preview (VLA), \exno{protective stop}, Score 46.7. Inserts the circle, then pushes the square in before the triangle, against the drawn order, and keeps pressing the triangle against the sorter with up to 479\,N until a protective stop ends the episode.}
  {0\,s}{35\,s, circle inserted}{60\,s, both hands at the sorter}{80\,s, square in, pressing}{90\,s, protective stop}
\exrow{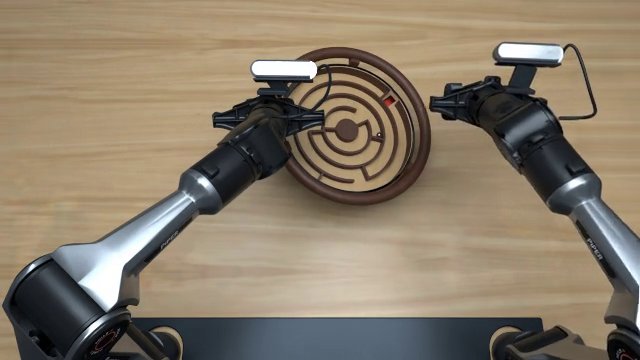}{\textbf{(d) D3-\Ltwo{} Tilting maze}, GPT-6-Astra (ultrafast), \exno{tray dropped}, Score 37.5. Lifts the tray with one hand and rolls the ball through four of the five sections of the path, then loses the tray, which falls onto the table.}
  {0\,s}{37\,s, tilting}{83\,s, ball moving}{99\,s, four sections done}{111\,s, tray falls}
\exrow{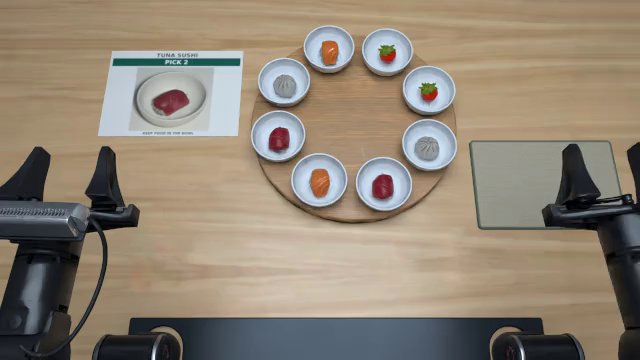}{\textbf{(e) D4-\Lone{} Rotating serving table}, GPT-6.1-Sol, \exno{food spilled}, Score 0. Reaches for a bowl on the turning table, and the bowl tips over and spills its food, which ends the episode.}
  {0\,s}{28\,s}{56\,s}{75\,s, gripping a bowl}{84\,s, bowl tips over}
\exrow{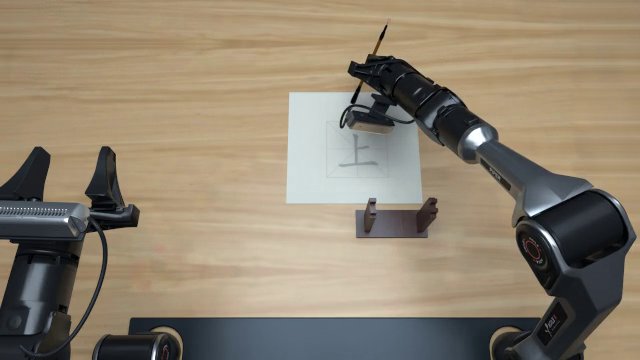}{\textbf{(f) S2-\Lone{} Brush calligraphy}, GPT-6-Astra (ultrafast), \exno{timeout}, Score 0. Takes the brush from its holder but never touches the paper with it, so no ink is laid in 90\,s.}
  {0\,s}{30\,s, at the holder}{50\,s, brush taken}{70\,s, above the paper}{90\,s, time limit}
\caption{\textbf{Failed episodes}, one per way of failing: running out of time while waiting for the model (a), a quality condition missed after all checkpoints (b), a protective stop (c), task failures that end the episode at once (d, e), and a timeout without any progress (f). Top camera, labels as in \cref{fig:supp-success}.}
\label{fig:supp-failure}
\end{figure*}

\Cref{fig:supp-success,fig:supp-failure} show episodes from the runs of \cref{tab:main}, chosen to cover the capability groups, the three policy classes and the ways an episode ends.
The two water-pouring episodes (\cref{fig:supp-success}d and \cref{fig:supp-failure}a) are the same scene with the same model at its ultrafast and typical speed.
The failed pick from the moving cart (\cref{fig:supp-failure}b) shows how D2 gives partial Score without success: every checkpoint is reached, but the first contact is too fast for the pass condition.

\subsection{An Agent Session}
\label{sec:supp-session}
\providecommand{\sesstt}{\ifarxiv\ttfamily\else\fontfamily{lmtt}\fi}
\lstdefinestyle{sesspy}{language=Python,
  basicstyle=\sesstt\fontsize{5.7}{6.9}\selectfont,
  keywordstyle=\color{RoyalBlue!80!black}\bfseries,
  commentstyle=\color{ForestGreen!85!black}\itshape,
  stringstyle=\color{BrickRed},
  emph={robo,mv,np,math}, emphstyle=\color{Plum!85!black},
  showstringspaces=false, columns=fixed, keepspaces=true, upquote=true,
  literate={-}{{-}}1}
\newtcblisting{sesscode}[2]{listing only, enhanced, colback=gray!4, colframe=gray!45, boxrule=0.4pt, arc=1.5pt,
  left=2pt, right=1pt, top=0.5pt, bottom=0.5pt, toptitle=0.8pt, bottomtitle=0.8pt,
  colbacktitle=gray!18, coltitle=black, fonttitle=\scriptsize,
  title={\textbf{#1}\quad #2}, listing options={style=sesspy}}
\newcommand{\sesscp}[2]{\textcolor{ForestGreen!85!black}{\ding{51}}~#1, #2}

\lstdefinestyle{sesspyt}{style=sesspy, basicstyle=\sesstt\fontsize{5.6}{6.7}\selectfont,
  breaklines=true, breakindent=1.5em, postbreak=\mbox{\textcolor{gray}{$\hookrightarrow$}\space},
  aboveskip=1pt, belowskip=1pt}
\lstdefinestyle{sessout}{basicstyle=\sesstt\fontsize{5.3}{6.2}\selectfont\color{black!70},
  backgroundcolor=\color{gray!9}, columns=fixed, keepspaces=true, upquote=true, showstringspaces=false,
  breaklines=false, aboveskip=2pt, belowskip=0pt, xleftmargin=1pt, framexleftmargin=1pt}
\tcbset{sessbase/.style={enhanced, colback=white, colframe=gray!50, boxrule=0.4pt, arc=1.5pt,
  left=2pt, right=2pt, top=1pt, bottom=1pt, toptitle=1pt, bottomtitle=1pt, colbacktitle=gray!16, coltitle=black,
  fonttitle=\footnotesize, before skip=3pt, after skip=3pt}}
\newtcolorbox{sessentry}[2]{sessbase, sidebyside, lefthand width=0.68\linewidth, sidebyside gap=4pt,
  segmentation style={draw=none},
  title={\textbf{#1}\hfill{\scriptsize\itshape\color{black!60}#2}}}
\newtcolorbox{sessentryn}[2]{sessbase, title={\textbf{#1}\hfill{\scriptsize\itshape\color{black!60}#2}}}
\newcommand{\sessimg}[2]{\includegraphics[width=\linewidth]{#1}\par\vspace{0.2mm}{\tiny\color{black!60}#2}\par\vspace{1mm}}
\newcommand{\sesssay}[1]{{\scriptsize\color{RoyalBlue!85!black}\textbf{Message:} \textit{``#1''}}\par}
\newcommand{\sessskip}[2]{\par\noindent{\scriptsize\color{black!55}$\vdots$\quad\textbf{#1.} Reasoning summaries: \textit{#2}}\par\vspace{1pt}}
\newcommand{\sesscheck}[2]{\par\vspace{1pt}\noindent\colorbox{ForestGreen!12}{\parbox{\dimexpr\linewidth-2\fboxsep}{\scriptsize\textcolor{ForestGreen!80!black}{\ding{51}}~\textbf{Checkpoint at #1\,s:} #2}}\par\vspace{2pt}}

\begin{figure*}[t]
\setlength{\exw}{0.2455\textwidth}
\noindent\exf{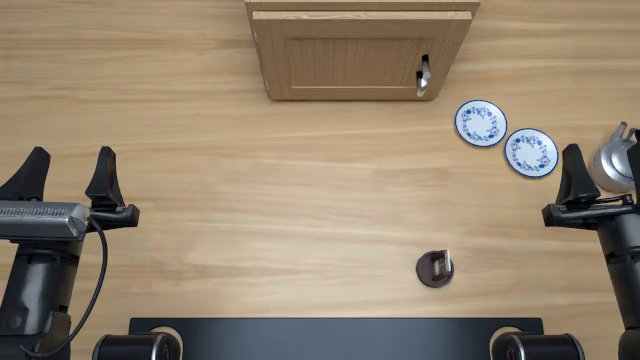}{0\,s}\hfill\exf{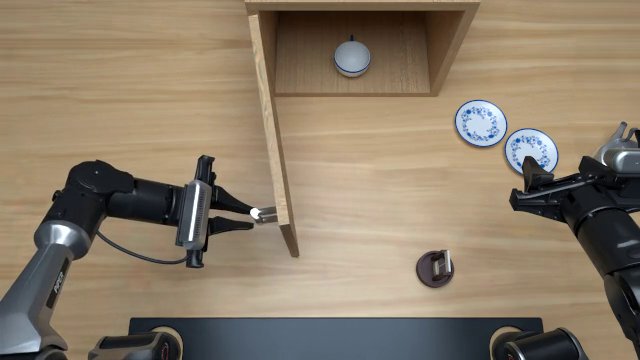}{103\,s, door open}\hfill\exf{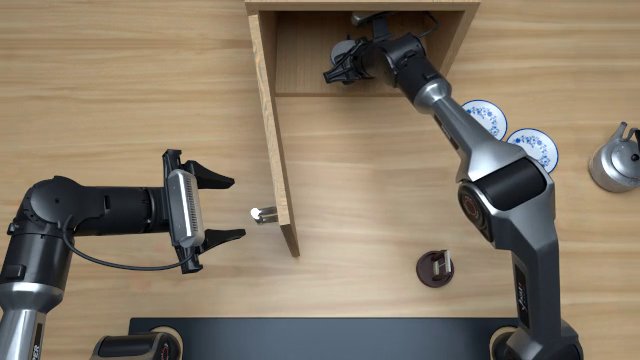}{156\,s, cup taken out}\hfill\exf{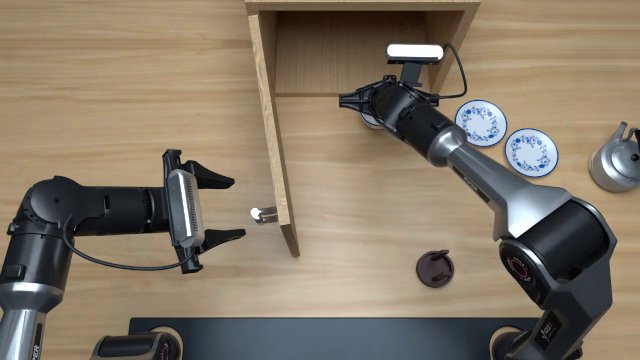}{336\,s, tea bag into the cup}\par\vspace{0.8mm}
\noindent\exf{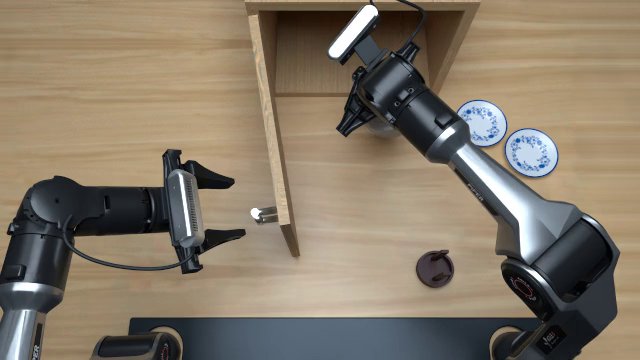}{432\,s, pouring}\hfill\exf{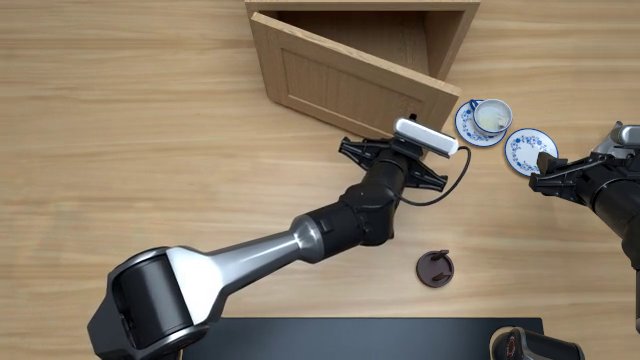}{566\,s, closing the door}\hfill\exf{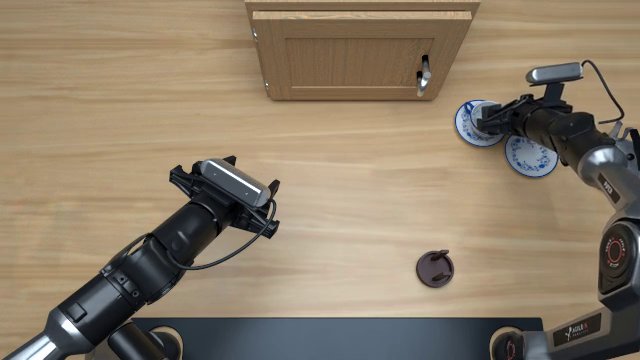}{642\,s, cup on the saucer}\hfill\exf{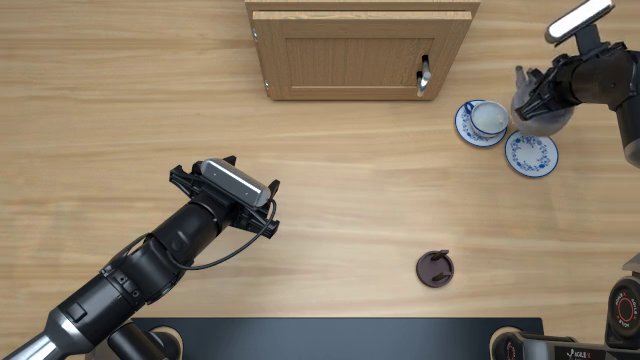}{701\,s, topped up, success}\par\vspace{1.5mm}
{\scriptsize
\setlength{\tabcolsep}{3.5pt}
\renewcommand{\arraystretch}{1.12}
\noindent\begin{tabularx}{\textwidth}{@{}l l >{\raggedright\arraybackslash}X >{\raggedright\arraybackslash}p{0.12\textwidth}@{}}
\toprule
\textbf{Cells} & \textbf{Time (s)} & \textbf{What the agent does} & \textbf{Checkpoint reached} \\
\midrule
1--2 & 0 & Reads the task, finds the door handle, kettle and saucer with \texttt{locate}, and back-projects pixels to the table. & \\
3--18 & 0--103 & Opens the door. Direct approaches are blocked, so it moves the handle along an arc about an estimated hinge in 10$^\circ$ steps and hands the door over to the left hand. & \sesscp{door open}{103} \\
19--38 & 103--258 & Takes the cup out of the cabinet. The first rim grasp slips (\textit{``The first cup grasp slipped, so I'm changing the approach''}), and it regrasps and sets the cup down. & \sesscp{cup out}{156} \\
39--47 & 258--355 & Grasps the tag from above at a pitch of 90$^\circ$, carries the bag over the cup, located in the wrist camera, and releases the tag. & \sesscp{bag in cup}{340} \\
48--59 & 355--467 & Grasps the kettle, models the spout as a rigid offset that turns with the hand, pours once at a roll of $-85^\circ$ and puts the kettle back. & \\
60--62 & 467--538 & Carries the cup to the saucer farther from the robot. & \\
63--71 & 538--612 & Closes the door with the left hand along the same arc. & \\
72--73 & 612--653 & Regrasps the cup and sets it down again on the saucer. & \sesscp{cup on saucer}{642} \\
74--79 & 653--701 & Checks the cup and the door handle in the top image, takes the kettle again and tops up in short tilts. & \sesscp{door closed, water}{701} \\
\bottomrule
\end{tabularx}}
\par\vspace{2mm}
\begin{tcbraster}[raster columns=3, raster equal height, raster column skip=5pt]
\begin{sesscode}{Cell 12, 29\,s}{open the door along an arc}
hinge=np.array([.397,.168])
handle0=np.array([.353,-.114])
for a in [10,20,30]:
  t=math.radians(-a)
  R=np.array([[math.cos(t),-math.sin(t)],
              [math.sin(t), math.cos(t)]])
  xy=hinge+R@(handle0-hinge)
  r=mv([*xy,.193],pitch=35,yaw=10-a,
       roll=0,speed=.018)
  if not r.reached: break
\end{sesscode}
\begin{sesscode}{Cell 47, 335\,s}{release the tea bag over the cup}
r=mv([.327,-.0496,.135],pitch=55,
     yaw=0,roll=0,speed=.012)
if r.reached:
  print(robo.set_gripper('right',
                         robo.OPEN))
  r=mv([.29,-.08,.21],pitch=55,yaw=0,
       roll=0,speed=.02)
  r=mv([.20,-.28,.25],pitch=45,yaw=0,
       roll=0,speed=.025)
\end{sesscode}
\begin{sesscode}{Cell 57, 430\,s}{keep the spout over the cup}
# Preserve a rigid geometric estimate of
# the spout while rolling the kettle.
def spout_delta(roll):
  d=np.array([.5,0,-math.sqrt(.75)])
  v=np.array([.05,0,-.02])
  a=math.radians(roll)
  return (v*math.cos(a)
          +np.cross(d,v)*math.sin(a)
          +d*np.dot(d,v)*(1-math.cos(a)))
a=-85; delta=spout_delta(a)
target=np.array([.359,-.05,.215])-delta
r=mv(target,pitch=60,yaw=0,roll=a,
     speed=.018)
\end{sesscode}
\end{tcbraster}
\vspace{-1mm}
\caption{\textbf{One agent session} of GPT-6-Astra (ultrafast) on tea making at \Lthree{} (T2-\Lthree), which succeeds after 701 of 770\,s with 64.7\,mL in the cup (Score 89.1).
The model writes 79 code cells with 420 primitive calls and 22.3k output tokens, of which 11.2k are reasoning.
Its responses are charged 146\,s of the episode on the token clock. In wall-clock time the session takes 3.3\,h.
Times are simulated seconds at the start of each cell. The code is copied from the session with line breaks and wider indentation, and some lines that only print or show images are left out.}
\label{fig:supp-session}
\end{figure*}

\Cref{fig:supp-session} follows one long episode of a VLM policy from the agent's own record: GPT-6-Astra (ultrafast) making tea at \Lthree, a task with six checkpoints over 770\,s.
The agent works in short cells of a few motions, and 78 of its 79 cells show it a camera image, which it looks at before it writes the next one.
When a motion is blocked it changes the approach instead of repeating it, as with the door, which it opens along an arc about the hinge it estimated, and the cup, which it regrasps after the first grasp slips.
It also builds small geometric models of its own, such as the spout of the kettle as an offset that turns with the hand.
\Cref{sec:supp-transcript} shows seven of its cells in full, with code, outputs and the images it looked at.

\ifarxiv\else\clearpage\fi
\section{Session Transcript}
\label{sec:supp-transcript}
This section shows the session of \cref{fig:supp-session} as the model saw and wrote it.
Each box is one code cell, with the simulated time at which the model was called, the reasoning summaries returned by the API, any message to the user, the code exactly as it ran, its printed output and the last camera image or crop it showed to the model.
Each printed result is rewritten as one short phrase, \eg ``move right: blocked, 0.272\,m short'', and at most four lines are kept.
Seven of the 79 cells are shown, the cells between them are listed with their first reasoning summaries, and green bars mark the checkpoints.
\par\smallskip
\sessskip{Cells 1--2, 0--0\,s, not shown}{Checking cabinet depth}
\begin{sessentry}{Cell 3 \quad 0\,s}{Approaching the door handle; Positioning for door handle}
\sesssay{I'll open the cabinet first, then prepare the tea before moving the cup to the farther saucer.}
\begin{lstlisting}[style=sesspyt]
def mv(p,arm='right',**kw):
 r=robo.move_to(p,arm=arm,**kw); print(r); return r
r=mv([.30,-.111,.205],pitch=20,yaw=0,roll=0,speed=.10)
if r.reached:
 r=mv([.351,-.111,.198],pitch=20,yaw=0,speed=.025)
 if r.reached: print(robo.set_gripper('right',robo.CLOSE))
robo.show('cam_head')
robo.show('cam_right_wrist')
\end{lstlisting}
\begin{lstlisting}[style=sessout]
move right: blocked, 0.272 m short
\end{lstlisting}
\tcblower
\sessimg{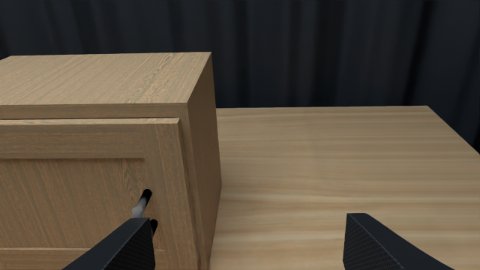}{right wrist}
\end{sessentry}
\sessskip{Cells 4--11, 0--23\,s, not shown}{Separating waypoint orientation; Lowering near x .2; Testing lower target pose; Trying pitch-45 orientation; \ldots}
\begin{sessentry}{Cell 12 \quad 29\,s}{Positioning near door handle}
\begin{lstlisting}[style=sesspyt]
hinge=np.array([.397,.168]); handle0=np.array([.353,-.114]);
for a in [10,20,30]:
 t=math.radians(-a); R=np.array([[math.cos(t),-math.sin(t)],[math.sin(t),math.cos(t)]])
 xy=hinge+R@(handle0-hinge)
 r=mv([*xy,.193],pitch=35,yaw=10-a,roll=0,speed=.018)
 if not r.reached: break
robo.show('cam_head')
print(robo.state().right)
\end{lstlisting}
\begin{lstlisting}[style=sessout]
move right: reached
move right: reached
move right: reached
tcp (0.218, -0.053, 0.193), gripper 0.20
\end{lstlisting}
\tcblower
\sessimg{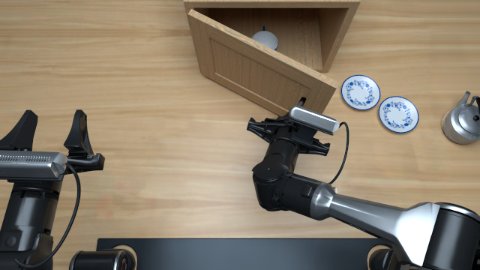}{head}
\end{sessentry}
\sessskip{Cells 13--26, 39--154\,s, not shown}{Preparing a left-hand takeover; Releasing right gripper; Preparing left gripper; Repositioning right-hand grip; \ldots}
\sesscheck{103.0}{door opened by at least 80$^\circ$}
\sesscheck{155.9}{cup taken out of the cabinet}
\begin{sessentry}{Cell 27 \quad 164\,s}{Adjusting for cup-rim grasp; Centering gripper above cup}
\sesssay{The cabinet is open. The first cup grasp slipped, so I'm changing the approach before lifting it out.}
\begin{lstlisting}[style=sesspyt]
print(robo.locate('the blue and white teacup'))
print(robo.set_gripper('right',robo.OPEN))
r=mv([.425,.002,.18],pitch=55,yaw=26,roll=0,speed=.025)
if r.reached:
 r=mv([.48,.002,.143],pitch=50,yaw=26,roll=0,speed=.018)
robo.show('cam_right_wrist')
\end{lstlisting}
\begin{lstlisting}[style=sessout]
not found
gripper right open: not holding
move right: blocked, 0.061 m short
\end{lstlisting}
\tcblower
\sessimg{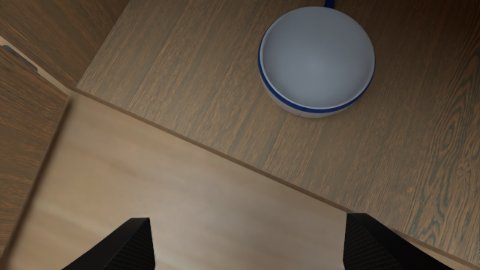}{right wrist}
\end{sessentry}
\sessskip{Cells 28--43, 169--292\,s, not shown}{Aligning cup-rim pinch; Aligning cup-side grasp; Adjusting the cup grasp; Setting up cup grasp; \ldots}
\begin{sessentry}{Cell 44 \quad 295\,s}{}
\begin{lstlisting}[style=sesspyt]
r=mv([.065,-.143,.15],pitch=85,yaw=0,roll=0,speed=.01)
if r.reached:
 r=mv([.041,-.143,.142],pitch=90,yaw=0,roll=0,speed=.01)
 if r.reached:
  print(robo.set_gripper('right',robo.CLOSE))
  r=mv([.041,-.143,.18],pitch=90,yaw=0,roll=0,speed=.01)
robo.show('cam_right_wrist')
robo.show('cam_head')
\end{lstlisting}
\begin{lstlisting}[style=sessout]
move right: reached
move right: reached
gripper right closed: not holding
move right: blocked, 0.013 m short
\end{lstlisting}
\tcblower
\sessimg{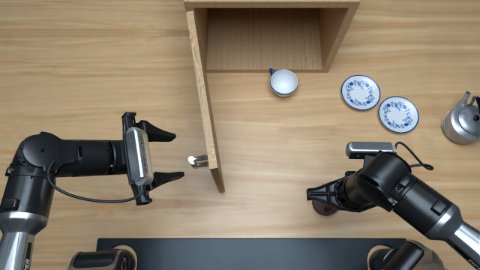}{head}
\end{sessentry}
\sessskip{Cells 45--46, 307--325\,s, not shown}{Preparing to lift tag; Locating cup rim}
\begin{sessentry}{Cell 47 \quad 335\,s}{Positioning bag over cup; Lowering bag over cup}
\begin{lstlisting}[style=sesspyt]
r=mv([.327,-.0496,.135],pitch=55,yaw=0,roll=0,speed=.012)
if r.reached:
 print(robo.set_gripper('right',robo.OPEN))
 r=mv([.29,-.08,.21],pitch=55,yaw=0,roll=0,speed=.02)
 r=mv([.20,-.28,.25],pitch=45,yaw=0,roll=0,speed=.025)
robo.show('cam_head')
display(Image.fromarray(robo.image('cam_head')).crop((348,88,405,140)).resize((456,416)))
print(robo.state().time_s)
\end{lstlisting}
\begin{lstlisting}[style=sessout]
move right: reached
gripper right open: not holding
move right: reached
move right: reached
... (1 more lines)
\end{lstlisting}
\tcblower
\sessimg{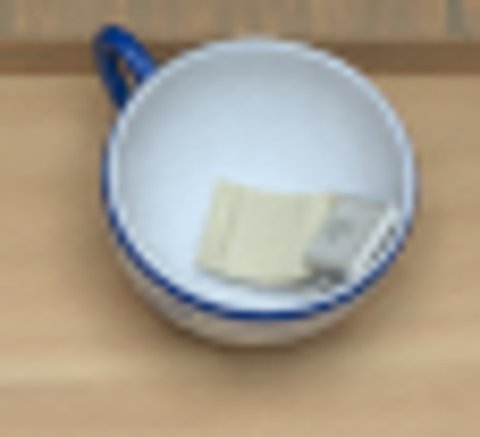}{crop shown by the agent}
\end{sessentry}
\sesscheck{340.4}{tea bag in the cup}
\sessskip{Cells 48--56, 355--422\,s, not shown}{Inspecting wrist for kettle; Positioning the kettle spout; Planning cup placement; Regrasping the kettle level; \ldots}
\sesssay{The cup is out, and the tea bag and tag are now released inside it. Next I'll position the kettle for a controlled pour.}
\begin{sessentry}{Cell 57 \quad 430\,s}{Adjusting kettle tilt; Refining kettle pose; Estimating kettle rotation}
\begin{lstlisting}[style=sesspyt]
# Preserve a rigid geometric estimate of the spout while rolling the kettle.
def spout_delta(roll):
 d=np.array([.5,0,-math.sqrt(.75)]); v=np.array([.05,0,-.02]); a=math.radians(roll)
 return v*math.cos(a)+np.cross(d,v)*math.sin(a)+d*np.dot(d,v)*(1-math.cos(a))
for a in [-50,-80,-100]: print(a,spout_delta(a))
a=-85; delta=spout_delta(a); target=np.array([.359,-.05,.215])-delta
r=mv(target,pitch=60,yaw=0,roll=a,speed=.018)
robo.show('cam_head')
robo.show('cam_right_wrist')
print(robo.state().time_s)
\end{lstlisting}
\begin{lstlisting}[style=sessout]
-50 [ 0.03969809  0.02551025 -0.02594781]
-80 [ 0.02616822  0.03279535 -0.03375928]
-100 [ 0.01615228  0.03279535 -0.03954199]
move right: reached
... (1 more lines)
\end{lstlisting}
\tcblower
\sessimg{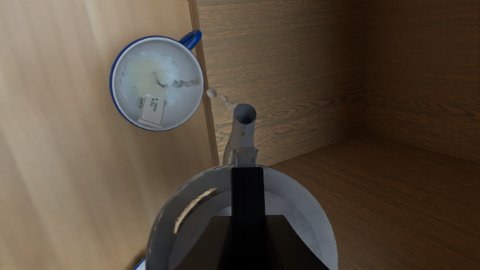}{right wrist}
\end{sessentry}
\sessskip{Cells 58--73, 438--633\,s, not shown}{Tilting kettle over cup; Setting kettle down; Positioning cup and saucer; Positioning cup-rim grasp; \ldots}
\sesscheck{641.8}{cup on the farther saucer}
\begin{sessentry}{Cell 74 \quad 653\,s}{Checking cup water level; Locating cup center}
\begin{lstlisting}[style=sesspyt]
print(robo.locate('the blue and white cup on saucer'))
print(robo.locate('the farther saucer beneath the cup'))
print(robo.state().time_s)
# Compare the cabinet's closed handle with its initial location.
for rc in [(75,423),(60,425),(89,422)]: print(rc,robo.back_project(*rc).xyz)
display(Image.fromarray(robo.image('cam_head')).crop((451,95,515,148)).resize((640,530)))
\end{lstlisting}
\begin{lstlisting}[style=sessout]
found at (0.344, -0.259, 0.040)
found at (0.338, -0.249, 0.026)
653.48
(75, 423) (0.3558, -0.1091, 0.2095)
... (2 more lines)
\end{lstlisting}
\tcblower
\sessimg{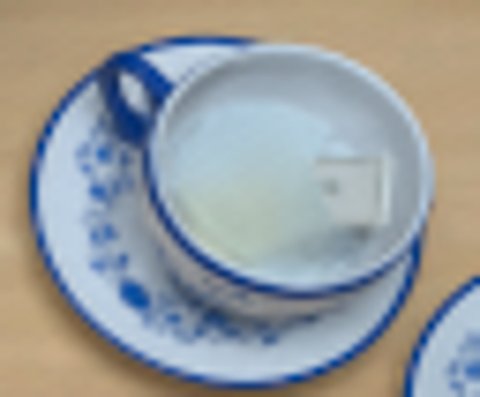}{crop shown by the agent}
\end{sessentry}
\sessskip{Cells 75--79, 653--699\,s, not shown}{Pouring water into cup; Lifting kettle for pouring; Pouring water; Positioning kettle over cup; \ldots}
\sesscheck{701.3}{door closed}
\sesscheck{701.3}{51--69\,mL of water in the cup}

\end{document}